\documentclass[11pt,letterpaper]{article}
\usepackage{fix-cm}
\usepackage[margin=1.04in,footskip=22pt]{geometry}
\usepackage{fontspec,amsmath,amssymb,graphicx,array,booktabs,xcolor,caption,ragged2e,needspace,placeins}
\usepackage[bookmarksopen,bookmarksopenlevel=1,bookmarksnumbered,unicode,hypertexnames=false]{hyperref}
\definecolor{ink}{HTML}{172D44}
\definecolor{refink}{HTML}{145E66}
\hypersetup{colorlinks=true,allcolors=refink,pdftitle={Gamification Is All You Need},pdfauthor={Bill X. Huang, Hui Xie, Jinxin Yao, Xinzhou Wang, Jianquan Wei}}
\newcommand{\entry}[2]{\par\noindent\hangindent=2.5em\hangafter=1\makebox[2.5em][l]{[#1]}#2\par}
\begin{document}

\clearpage\setcounter{section}{0}\setcounter{table}{0}\setcounter{figure}{0}\setcounter{equation}{0}
\pdfbookmark[0]{English}{en}
\begingroup
\renewcommand{\thefootnote}{\fnsymbol{footnote}}
\begin{center}
{\color{ink}\huge\bfseries Gamification Is All You Need\par}
\vspace{3pt}
{\normalsize Bill X. Huang\textsuperscript{1}\footnotemark, Hui Xie\textsuperscript{1}, Jinxin Yao\textsuperscript{2}, Xinzhou Wang\textsuperscript{3}, Jianquan Wei\textsuperscript{1}\par}
{\small \textsuperscript{1}~Daataa Robot Corp\quad \textsuperscript{2}~Lightstandard LTD\quad \textsuperscript{3}~Forge Robotics\par}
{\small December 2026\par}
\end{center}
\footnotetext{\raggedright \textbf{Corresponding author.} Bill X. Huang \mbox{\href{mailto:bill@daataarobot.com}{bill@daataarobot.com}}.\par\textbf{Author emails.} \mbox{Hui Xie \mbox{\href{mailto:xiehui@daataarobot.com}{xiehui@daataarobot.com}}}, \mbox{Jinxin Yao \mbox{\href{mailto:johnsonyao@icloud.com}{johnsonyao@icloud.com}}}, \mbox{Xinzhou Wang \mbox{\href{mailto:jovis.wang@robot-forge.com}{jovis.wang@robot-forge.com}}}, \mbox{Jianquan Wei \mbox{\href{mailto:weijianquan@daataarobot.com}{weijianquan@daataarobot.com}}}.}
\endgroup
{\small\noindent\textbf{Abstract.}\enspace We propose a cloud robotics architecture based on a persistent multiplayer world shared by human teachers and AI agents. HARIX Cloud Brain maintains the digital-twin world model. The super-agent plays the game as the robot apprentice and controls the robot's digital twin. The human teacher acts as mentor and can take over the same avatar to demonstrate or correct a motion. The cloud computing platform runs the world and configures groups of large models to work together. The Robot Connect Unit (RCU) maintains an onboard digital twin, checks requests and maps approved motions to reference trajectories for the physical robot. The Central Control Unit (CCU) runs the Body OS, which controls motion locally and can reject a request. Joint measurements and contact events flow back to correct the twin. This two-way synchronization closes the loop from play to physical motion and back. The architecture optimizes compute allocation by pooling simulation and model inference in the cloud and keeping fast feedback on the robot. Operators can review fleet actions and take over tasks, and demonstrations and execution records can be used to train skills. Safety governance uses access permissions, independent protection and verification before skill release. The evidence reported here comes from analysis and simulation.\par}
{\small\textbf{Keywords.}\enspace cloud robotics, gamification, digital imagination, real-to-sim, sim-to-real, reinforcement learning, digital twins, networked control\par}
\FloatBarrier\Needspace{7\baselineskip}\section{Introduction. Where does a robot think?}
On 1 June 2017, at ICRA in Singapore, Bill X. Huang presented an operating platform for cloud robots [\hyperlink{0ref124}{124}]. One question from that work still concerns us. How can people help a robot when its intelligence is distributed across the cloud, the network and the robot itself? Eleven days later, on 12 June, Ashish Vaswani and seven colleagues submitted ``\textit{Attention Is All You Need}'' to arXiv [\hyperlink{0ref11}{11}]. We chose our title, ``\textit{Gamification Is All You Need}'', in tribute to the way Vaswani and colleagues framed an architectural question.\par
The Google team introduced the Transformer, which used attention to connect positions in a sequence without recurrence or convolution. In 2017 the clearest evidence came from English--German and English--French translation [\hyperlink{0ref11}{11}, \hyperlink{0ref132}{132}]. The scale of the change to come was harder to see. The authors recall a mixed reception in peer review and a crowded poster session that December [\hyperlink{0ref133}{133}]. In 2018, GPT used the Transformer decoder for generative pretraining and BERT used the encoder for bidirectional language representations [\hyperlink{0ref134}{134}, \hyperlink{0ref135}{135}]. In 2020, GPT-3 scaled an autoregressive Transformer to 175 billion parameters and studied learning from examples in a prompt [\hyperlink{0ref136}{136}]. Through this work, an architecture introduced for sequence transduction became a foundation of modern large language models.\par
A teacher's demonstration can be rehearsed in simulation before the robot performs it. All three steps use one persistent world of the kind found in massively multiplayer games. When the teacher or apprentice takes over, they see the same scene and can check which actions have been sent and which outcomes are pending.\par
Imagine a robot carrying a cup toward a moving tray. A human mentor notices the tray slipping and takes over just as the robot is about to release the cup. The mentor needs to know whether release was proposed, authorized or already carried out. A photograph of the hand may look the same in all three cases. Replaying a command to settle the question could drop the cup.\par
We use the term ``gamification'' for our use of persistent object identity, state replication, client prediction and replay from networked games [\hyperlink{0ref122}{122}, \hyperlink{0ref88}{88}]. A robot server can revise its estimate of the cup's position as measurements arrive. Once the cup has fallen, the server must record the fall so that the next plan starts from what actually happened.\par
The client onboard the robot simulates the player's request and sends the checked motion reference to the body controller. Measurements of the resulting motion return to the shared world. For example, a player can compare release times in simulation while the gripper supports the cup.\par
The Transformer paper's title emphasizes the mechanism that connects positions in a sequence [\hyperlink{0ref11}{11}]. Our title makes a corresponding hypothesis. A shared world and a common interface for proposing and checking actions are enough for a person and an agent to take turns operating a robot on the same task. The onboard client can refuse an action, and the robot handles force control, balance and protective reflexes locally. Section 11.8 identifies the records needed at handoff.\par
\Needspace{6\baselineskip}\subsection{Contributions}
Sections 3--5 define the multiplayer architecture, the physical equalization bound and the RCU. The bound links a work-space tolerance to the age of the measurement when an action takes effect. Sections 6--8 describe how the system rehearses a decision, coordinates the three loops and recovers from failed attempts. Recovery is evaluated on the physical task, using the outcomes of earlier attempts to guide the next one.\par
Sections 9--10 map an open operating system to a concrete game engine, physics solver and robot runtime. Section 11 reports simulated evidence and explains control handoff. Sections 12--14 trace the engineering decisions, model server capacity and describe the Embodied Internet. Appendix A proves the ten propositions and a decision bound. B gives messages and fault traces, C fixes the vocabulary, and D gives the experimental manifest.\par
\Needspace{6\baselineskip}\subsection{Scope and evidence}
We analyze actions by their physical outcomes, such as whether the tray supports a cup after release. In Table 1, [Sim0] denotes earlier simulation summaries and [Sim1] denotes numerical experiments specified and run independently for this paper.\par
\begin{table}[!htb]\small\centering\setlength{\tabcolsep}{4pt}\renewcommand{\arraystretch}{1.18}\caption{Evidence used in this paper. Labels apply to the stated quantity only.}\vspace{4pt}\begin{tabular}{@{}>{\RaggedRight\arraybackslash}p{\dimexpr 0.2400\linewidth-1.92pt\relax}>{\RaggedRight\arraybackslash}p{\dimexpr 0.7600\linewidth-6.08pt\relax}@{}}\toprule
\bfseries Label & \bfseries Interpretation\\\midrule
Sim0 & Prior MuJoCo summaries. Original trajectories and scripts unavailable.\\\addlinespace[1.7pt]
Sim1 & Independent numerical experiment supplied with code and tables.\\\addlinespace[1.7pt]
H & Hardware with external validation. No result here carries this label.\\\addlinespace[1.7pt]
R / S / V & Research literature, standards, or vendor documentation, respectively.\\\addlinespace[1.7pt]
I & Internal implementation or design history, without independent audit.\\\addlinespace[1.7pt]
E / P / Pr & Engineering estimate, projection, or proposal, respectively.\\\addlinespace[1.7pt]
\bottomrule\end{tabular}\end{table}
\FloatBarrier\Needspace{13\baselineskip}\section{Background and related work}
\Needspace{6\baselineskip}\subsection{Onboard architectures}
Layered control, reference models of intelligent systems and three-layer robot architectures separate planning from fast feedback [\hyperlink{0ref1}{1}, \hyperlink{0ref2}{2}, \hyperlink{0ref3}{3}]. If the robot loses its connection while holding a cup, the local controller needs the measured load to maintain the grasp or carry out a fallback.\par
\Needspace{6\baselineskip}\subsection{Remote brains and cloud robotics}
Remote-brained robots separated computing from embodiment [\hyperlink{0ref26}{26}]. Cloud robotics extended the idea to shared data, computation, learning and human assistance [\hyperlink{0ref31}{31}]. Rapyuta and FogROS2 provide infrastructure for distributed applications [\hyperlink{0ref29}{29}, \hyperlink{0ref32}{32}], and FogROS2-PLR studies how reliably cloud computation meets a latency target [\hyperlink{0ref118}{118}]. We calculate a deadline from the permitted physical error and use fresh onboard observations to check requests that arrive on time.\par
Early remote brains [\hyperlink{0ref25}{25}], Kuffner's formulation of cloud robotics [\hyperlink{0ref27}{27}], RoboEarth [\hyperlink{0ref28}{28}] and networked cloud services [\hyperlink{0ref30}{30}] established how robots can share resources. We extend that sharing to task handoff by retaining the scene, the current goal and the actions whose results remain pending.\par
\Needspace{6\baselineskip}\subsection{Teleoperation under delay}
Intermittent supervision, bilateral feedback and predictive displays address latency in teleoperation [\hyperlink{0ref12}{12}, \hyperlink{0ref13}{13}, \hyperlink{0ref14}{14}, \hyperlink{0ref34}{34}]. A predictive display can show a smooth motion even when a poor contact model puts the point of contact in the wrong place. Model mediation [\hyperlink{0ref35}{35}] and dead-time compensation [\hyperlink{0ref36}{36}] support closing the local loop around current observations. At handoff, the incoming operator must establish whether the previous operator's last command has taken effect.\par
\Needspace{6\baselineskip}\subsection{Networked control and digital twins}
Model-mediated teleoperation uses local models [\hyperlink{0ref35}{35}]. Networked control includes delay and loss in feedback models [\hyperlink{0ref15}{15}]. Age of information measures the interval from sampling to use [\hyperlink{0ref119}{119}], and studies of twin synchronization use timing to assess network performance [\hyperlink{0ref120}{120}]. K-AoI connects age to Cartesian motion [\hyperlink{0ref121}{121}]. We also budget for error after the last correction and for model mismatch. For example, an unmodeled collision can put a predicted position outside tolerance even when the observation has just arrived.\par
Industrial twins [\hyperlink{0ref37}{37}, \hyperlink{0ref38}{38}] may outlive individual machines. A replacement delivery robot can look up its task by the same hotel room number, then use observations to update the positions of objects in that room.\par
\Needspace{6\baselineskip}\subsection{Simulators and game engines}
Gazebo and MuJoCo simulate mechanisms and dynamics [\hyperlink{0ref39}{39}, \hyperlink{0ref40}{40}]. GPU simulators and robot learning environments can simulate many trajectories in parallel [\hyperlink{0ref41}{41}, \hyperlink{0ref42}{42}, \hyperlink{0ref43}{43}, \hyperlink{0ref50}{50}, \hyperlink{0ref51}{51}]. AirSim, CARLA, Unity and Habitat integrate sensing, action and rendering in different simulation systems [\hyperlink{0ref44}{44}, \hyperlink{0ref45}{45}, \hyperlink{0ref46}{46}, \hyperlink{0ref47}{47}]. OpenUSD supports scene exchange, and learned appearance models support rendering [\hyperlink{0ref48}{48}, \hyperlink{0ref49}{49}]. Before a robot acts on an imported scene, the runtime must check scale, inertia, collision geometry and timing, and specify which process can commit live state.\par
\Needspace{6\baselineskip}\subsection{Transfer and continuous synchronization}
Domain randomization trains a policy across a range of possible scenes [\hyperlink{0ref4}{4}, \hyperlink{0ref5}{5}, \hyperlink{0ref6}{6}, \hyperlink{0ref7}{7}]. Identification and reconstruction narrow that range using current observations [\hyperlink{0ref52}{52}, \hyperlink{0ref53}{53}, \hyperlink{0ref54}{54}, \hyperlink{0ref55}{55}, \hyperlink{0ref56}{56}]. If someone moves the cup after training, a fresh observation can update its pose for the existing policy to use on its next action.\par
Real-is-Sim uses a dynamic twin in a behavior cloning pipeline [\hyperlink{0ref57}{57}]. ASAP learns a correction for humanoid simulation mismatch [\hyperlink{0ref87}{87}]. Both preclude treating online twins or real-to-sim repair alone as a claim of priority. Our focus is the decision to release an action from a particular replica, the evidence returned by the body and the cost of recovery when the decision fails.\par
\Needspace{6\baselineskip}\subsection{World models and action policies}
Dyna, learned world models, Dreamer and search with learned dynamics use simulated experience to choose actions [\hyperlink{0ref58}{58}, \hyperlink{0ref59}{59}, \hyperlink{0ref60}{60}, \hyperlink{0ref61}{61}, \hyperlink{0ref62}{62}, \hyperlink{0ref140}{140}]. Predictive embeddings and generative worlds propose future states [\hyperlink{0ref63}{63}, \hyperlink{0ref64}{64}, \hyperlink{0ref65}{65}, \hyperlink{0ref66}{66}, \hyperlink{0ref67}{67}, \hyperlink{0ref68}{68}]. RT-2, OpenVLA, Pi-0 and GR00T propose actions from multimodal inputs [\hyperlink{0ref69}{69}, \hyperlink{0ref70}{70}, \hyperlink{0ref71}{71}, \hyperlink{0ref72}{72}]. Joint prediction, multiple forecast branches and tactile representations can narrow the search [\hyperlink{0ref73}{73}, \hyperlink{0ref74}{74}, \hyperlink{0ref75}{75}, \hyperlink{0ref76}{76}]. Before acting on a branch, the onboard controller checks its assumptions against current contact and object position.\par
\Needspace{6\baselineskip}\subsection{Networked play and motor control}
Networked games use prediction, synchronization and reconciliation [\hyperlink{0ref8}{8}, \hyperlink{0ref9}{9}, \hyperlink{0ref10}{10}]. Work on rhythm generation, internal forward models and body representation [\hyperlink{0ref77}{77}, \hyperlink{0ref78}{78}, \hyperlink{0ref79}{79}, \hyperlink{0ref80}{80}, \hyperlink{0ref81}{81}, \hyperlink{0ref82}{82}, \hyperlink{0ref95}{95}] motivates a local predictor.\par
\Needspace{6\baselineskip}\subsection{Physical AI and humanoid research}
Onboard acceleration [\hyperlink{0ref83}{83}], robot foundation models [\hyperlink{0ref84}{84}] and synthetic video or trajectories [\hyperlink{0ref85}{85}, \hyperlink{0ref86}{86}] support local inference and the generation of candidate actions. If a demonstration video supplies an approach direction for a glass, the body controller must check the force limit at the rim before using that motion. Continuing along the demonstrated path with too much force can break the glass.\par
\FloatBarrier\Needspace{13\baselineskip}\section{The gamification thesis}
\Needspace{6\baselineskip}\subsection{Definition}
\Needspace{5\baselineskip}\par\smallskip\noindent\textbf{Definition 1. A gamified robot system}\par\nobreak
Write $\mathcal G=\langle W,\widehat W,C,B,P,S,A\rangle$. The workplace $W$ includes the physical robots. The persistent world $\widehat W$ contains an evolving estimate, a history and a set of uncommitted futures. $C$ denotes the clients on the robots, $B$ their local controllers, $P$ the authorized players, $S$ the synchronization protocols and $A$ independent checks. A conforming implementation satisfies six requirements within its declared domain.\par
G1. Identity persists across episodes, players and individual machines. G2. Measurements constrain factual state, while authorized players propose intentions. G3. Each relevant region has a timed accuracy contract. An expired estimate loses its authority to support action. G4. Human and software players can operate the same avatar through the same task semantics. G5. The live state can be forked for isolated, time-budgeted rehearsal. G6. Any effect on the body passes independent checks, including a local veto.\par
\Needspace{6\baselineskip}\subsection{The game architecture correspondence}
With rendering disabled, the game engine should still track objects, reconcile clocks, predict motion and hand over control. To check G4, transfer control and verify that the incoming player can use the same interface to continue operating the character.\par
\begin{table}[!htb]\fontsize{9.5}{11.4}\selectfont\centering\setlength{\tabcolsep}{4pt}\renewcommand{\arraystretch}{1.18}\caption{From multiplayer infrastructure to a physical service.}\vspace{4pt}\begin{tabular}{@{}>{\RaggedRight\arraybackslash}p{\dimexpr 0.2800\linewidth-4.48pt\relax}>{\RaggedRight\arraybackslash}p{\dimexpr 0.3200\linewidth-5.12pt\relax}>{\RaggedRight\arraybackslash}p{\dimexpr 0.4000\linewidth-6.40pt\relax}@{}}\toprule
\bfseries Game mechanism & \bfseries Robot counterpart & \bfseries What crosses the boundary\\\midrule
Server & Cloud brain & Task intent and scene version\\\addlinespace[1.7pt]
Client & RCU & Replica and local admission\\\addlinespace[1.7pt]
Avatar & Registered body & Geometry, joints and limits\\\addlinespace[1.7pt]
Player & Teacher or agent & Goal and control epoch\\\addlinespace[1.7pt]
Prediction & Onboard rollout & Bounded state estimate\\\addlinespace[1.7pt]
Reconciliation & Twin correction & Innovation and uncertainty\\\addlinespace[1.7pt]
Lag compensation & Timestamped replay & Measurement at source time\\\addlinespace[1.7pt]
Interest management & Attention volume & Resources near action or risk\\\addlinespace[1.7pt]
Tick & Update opportunity & A time budget, subject to loss\\\addlinespace[1.7pt]
Persistent shard & Site world & Continuity across shifts\\\addlinespace[1.7pt]
Spectator & Supervisor & Audit and escalation\\\addlinespace[1.7pt]
Server validation & Distributed assurance & Check limits and preconditions\\\addlinespace[1.7pt]
Save and restore & Fork and discard & Only simulated state rolls back\\\addlinespace[1.7pt]
Replay file & Episode ledger & Training, diagnosis and review\\\addlinespace[1.7pt]
\bottomrule\end{tabular}\end{table}
\Needspace{6\baselineskip}\subsection{Two directions of one loop}
Sensor observations correct the twin before it rehearses candidate motions and sends an approved request. A single measured episode can generate hundreds of rehearsal trajectories, so report physical completion by counting actual episodes. Pose correction updates the current estimate. When identification changes a friction parameter, the system updates the model version and rechecks branches based on the previous version.\par
\Needspace{6\baselineskip}\subsection{The human master and the robot apprentice}
The shared Player API supports demonstration, supervised execution, independent execution with standby help, takeover and fleet supervision. The mentor can correct a grasp or veto a release, and the apprentice records the changed condition, the intervention and the outcome. On transfer, the RCU advances the control epoch, which identifies the current owner's requests. It checks the effects of actions already sent before accepting a new request.\par
A teacher may ask the robot to place the cup on the tray and then change the grasp when the cup rotates. Record the original grasp, the replacement and the observation that prompted the correction. Also record whether the apprentice had access to that observation.\par
\begin{table}[!htb]\small\centering\setlength{\tabcolsep}{4pt}\renewcommand{\arraystretch}{1.18}\caption{Five modes of cooperation. Identity persists when the player changes.}\vspace{4pt}\begin{tabular}{@{}>{\RaggedRight\arraybackslash}p{\dimexpr 0.1400\linewidth-3.36pt\relax}>{\RaggedRight\arraybackslash}p{\dimexpr 0.2400\linewidth-5.76pt\relax}>{\RaggedRight\arraybackslash}p{\dimexpr 0.3300\linewidth-7.92pt\relax}>{\RaggedRight\arraybackslash}p{\dimexpr 0.2900\linewidth-6.96pt\relax}@{}}\toprule
\bfseries Mode & \bfseries Control & \bfseries Teacher & \bfseries Apprentice\\\midrule
M0 & Teacher & Demonstrates & Observes and proposes\\\addlinespace[1.7pt]
M1 & Agent & Supervises and vetoes & Explains and acts\\\addlinespace[1.7pt]
M2 & Agent & Responds on call & Requests help\\\addlinespace[1.7pt]
M3 & Teacher & Takes the same role & Transfers the log\\\addlinespace[1.7pt]
M4 & Many agents & Triages a fleet & Queues requests\\\addlinespace[1.7pt]
\bottomrule\end{tabular}\end{table}
\Needspace{6\baselineskip}\subsection{Where the next action is chosen}
\Needspace{5\baselineskip}\par\smallskip\noindent\textbf{Principle 1. Cloud-embodied control}\par\nobreak
The player sets a goal in the persistent world. The RCU checks each request against the robot's range of motion and the observed scene. The onboard controller decides whether to execute it and reports the physical outcome.\par
\begin{figure}[!htb]\centering\includegraphics[width=0.965\linewidth]{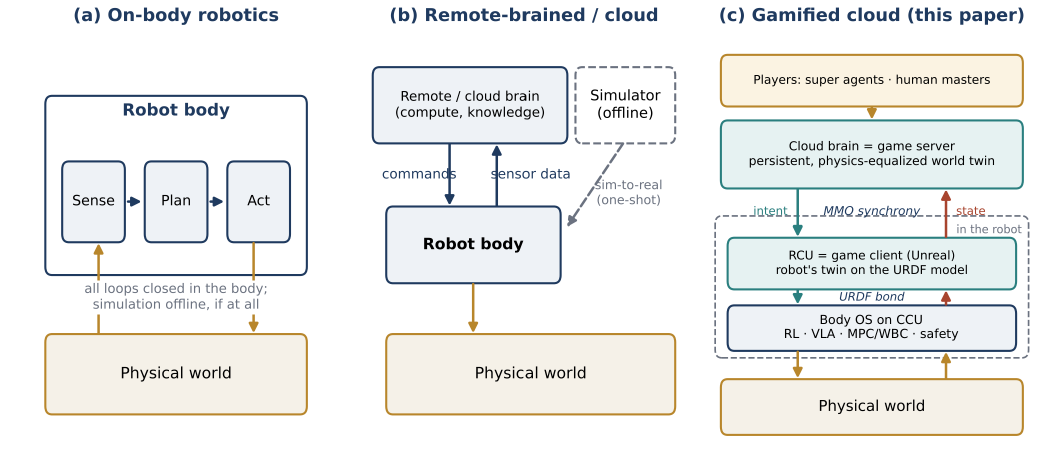}\caption{Three ways of organizing control. Solid connections indicate operational dependencies. The physical world closes each loop.}\end{figure}
\begin{table}[!htb]\small\centering\setlength{\tabcolsep}{4pt}\renewcommand{\arraystretch}{1.18}\caption{Typical configurations. Hybrids are possible.}\vspace{4pt}\begin{tabular}{@{}>{\RaggedRight\arraybackslash}p{\dimexpr 0.2200\linewidth-5.28pt\relax}>{\RaggedRight\arraybackslash}p{\dimexpr 0.2600\linewidth-6.24pt\relax}>{\RaggedRight\arraybackslash}p{\dimexpr 0.2500\linewidth-6.00pt\relax}>{\RaggedRight\arraybackslash}p{\dimexpr 0.2700\linewidth-6.48pt\relax}@{}}\toprule
\bfseries Architecture & \bfseries Decision locus & \bfseries Working model & \bfseries Exchanged information\\\midrule
Local & Body & Local state & Local observations\\\addlinespace[1.7pt]
Cloud tools & Body and service & Query-specific & Data and answers\\\addlinespace[1.7pt]
Teleoperation & Operator & Human estimate & Images and commands\\\addlinespace[1.7pt]
Model mediation & Operator with proxy & Contact model & Parameters and action\\\addlinespace[1.7pt]
Twin policy & Policy in simulator & Updated twin & State and targets\\\addlinespace[1.7pt]
Gamified & Interchangeable players & Persistent branches & Evidence, intent, outcome\\\addlinespace[1.7pt]
\bottomrule\end{tabular}\end{table}
\Needspace{6\baselineskip}\subsection{The control cycle}
\Needspace{5\baselineskip}\par\smallskip\noindent\textbf{Principle 2. Measure up, plan down}\par\nobreak
The robot reports contact events and measurement uncertainty. An incoming motion reference or skill specifies its bounds, completion conditions and cancellation rules. If someone moves the tray, the RCU can immediately revoke the release authorization and the onboard controller can adjust or stop the motion within its local limits.\par
\Needspace{5\baselineskip}\par\smallskip\noindent\textbf{Algorithm 1. One pass through a continuing task}\par\nobreak
1. Measure and time-align body, contact and scene observations. 2. Repair the live estimate and quarantine uncertain parameters. 3. Plan candidate skills from a versioned snapshot. 4. Allocate each function to a site whose age and control budgets it satisfies. 5. Rehearse in isolated branches. 6. Recheck identity, freshness and limits at dispatch and actuation. 7. Observe the independent postcondition and issue a terminal status or mark the effect unresolved. 8. On failure, re-establish recoverability before consuming another attempt. Return the record to training only under the declared data policy.\par
Steps overlap. A protective reflex can intervene during any step. When observation changes a precondition, the affected branch loses eligibility even if its simulation is still running.\par
\FloatBarrier\Needspace{13\baselineskip}\section{Physics equalization}
\Needspace{6\baselineskip}\subsection{Problem and error metric}
\Needspace{5\baselineskip}\par\smallskip\noindent\textbf{Definition 2. Equivalence for a particular output}\par\nobreak
A twin is physically equivalent for a function over an interval if the specified output stays within tolerance throughout that interval. In cup placement, the fingertip position relative to the tray can show whether the hand has reached the target. Before release, a separate contact and support check confirms that the tray holds the cup. Each output has its own unit and threshold. Errors can add across chained comparisons, so apply the tolerance to each pair of trajectories separately.\par
Let $x$ be the physical state and $\hat x$ its estimate propagated from measurement time $t_0$. Both systems receive the same time-indexed input $u$. Any difference in applied input must be included in the mismatch. Use a declared, scaled state norm so that angles, lengths and velocities are commensurate. Let $e_R$ denote physical output error in a common frame. For a task output $g_R$ use a Lipschitz factor $K_R>0$ and a nonnegative additive allowance $b_R$ for output calibration. Put $E=\|\hat x-x\|$.\par\nopagebreak[4]
\begin{equation}\dot x=f(x,u,w),\qquad \dot{\hat x}=\hat f(\hat x,u),\qquad e_R\le K_R E+b_R .\end{equation}
Assume an operating set containing both trajectories until the next event. On this set the nominal field is $L$-Lipschitz in state, $L\ge0$, the norm of $\hat f(x,u)-f(x,u,w)$ is at most $\mu$, and $E(t_0)\le e_0$. Bounds must cover the relevant inputs and modes. An endpoint fit to a trajectory does not establish these assumptions.\par
We call the three hypotheses A1 (regularity), A2 (uniform mismatch) and A3 (initial error). The map $\Pi_R$ selects the relevant coordinates of the scaled state, such as the three coordinates of the wrist position. Orthogonal projection under the corresponding Euclidean norm gives $K_R=1$, and with no additional calibration error $b_R=0$. If fingertip position is calculated from joint angles, use forward kinematics and a bound on its gain.\par
Compare mass and a fixed friction coefficient with their measured or reference values in the corresponding units. The dynamic mismatch bound $\mu$ includes uncertainty in these parameters. The error $e_R(t)$ measures the discrepancy in a task output such as fingertip position. If friction varies with position or contact mode, include that variation in the model and the mismatch bound.\par
\Needspace{6\baselineskip}\subsection{Propagation bound}
\Needspace{5\baselineskip}\par\smallskip\noindent\textbf{P1. Propagation bound}\par\nobreak
For $h\ge0$ within the stated domain, $E(t_0+h)\le B(h)$, where\par\nopagebreak[4]
\begin{equation}B(h)= e_0 e^{Lh}+\mu\int_0^h e^{Ls}\,ds .\end{equation}
Subtract the dynamics and apply the triangle inequality to obtain $D^+E\le LE+\mu$, using a one-sided limit at zero. Integrating the scalar comparison equation gives (2) for any interval on which A1--A3 hold [\hyperlink{0ref90}{90}]. The scalar error equation $\dot E=LE+\mu$ with $E(t_0)=e_0$ attains equality. The derivation integrates a differential inequality. In practice, if $L$ or $\mu$ is estimated by local linearization, choose a state neighborhood and time window in which the remainder stays within the stated error allowance.\par
\Needspace{6\baselineskip}\subsection{Definition 3. The equalization horizon}
Write $d_R=(\delta_R-b_R)/K_R$ for the state allowance. The certified horizon $H_R$ is the supremum of lengths for which the envelope stays within that allowance. If $d_R<e_0$, even the initial state is uncertified. Otherwise, for $L>0$ and $Le_0+\mu>0$,\par\nopagebreak[4]
\begin{equation}H_R=\frac{1}{L}\log\frac{L d_R+\mu}{L e_0+\mu}.\end{equation}
For $L=0$ and $\mu>0$, the answer is $(d_R-e_0)/\mu$. For $Le_0+\mu=0$ the envelope is constant. All horizons are capped by the interval of validity of the assumptions. When a collision changes the mode, terminate the certificate or propagate it through a validated reset bound. Treat an unobserved mode change as loss of the certificate.\par
For $\mu=0$ and $0<e_0<d_R$, the positive-growth horizon reduces to $\log(d_R/e_0)/L$. At $d_R=e_0$, a strictly growing bound gives a zero horizon. A constant or decreasing bound can carry the initial tolerance condition forward in time.\par
\Needspace{6\baselineskip}\subsection{Synchronization and placement}
\Needspace{5\baselineskip}\par\smallskip\noindent\textbf{P2. A sufficient placement test}\par\nobreak
Let $t_a$ denote the time the action first affects the plant, $t_m$ the measurement timestamp actually used, $\epsilon_c$ a bound on relative clock error, and $\ell$ the duration until mandatory revalidation or completion of the protected segment. Define $A^+=t_a-t_m+\epsilon_c$. For every required region, require\par\nopagebreak[4]
\begin{equation}A^+ +\ell\le H_R,\qquad K_R B(A^+ +\ell)+b_R\le\delta_R .\end{equation}
The bound in (2) is nondecreasing in age, so passing (4) at the end of the segment keeps the specified output within tolerance throughout the segment. The planner uses an upper bound on $t_a$, and the execution endpoint checks the age again before actuation. Replay retains the original measurement time $t_m$. Keep separate timestamps for the relevant sensors or use a conservative joint age. A loose bound can reject a motion that would stay within tolerance. Separate admission checks cover stability, collision avoidance and actuator limits.\par
For periodic updates at rate $f_s$, at most $m$ consecutive losses and bounded remaining delay $d_0$ including transport, computation, queuing, actuator response and clock uncertainty, an engineering envelope is $A^+\le d_0+(m+1)/f_s$. It assumes ordered use of the latest valid sample and bounded update gaps. Thus a sufficient rate under this budget is\par\nopagebreak[4]
\begin{equation}f_s\ge\frac{m+1}{H_R-d_0-\ell},\qquad H_R>d_0+\ell .\end{equation}
If transport, computation and actuation already exhaust the age budget, a higher update rate cannot satisfy (5). Shorten the segment, reduce path delay or keep the decision onboard. Delays can rise together, for example when queuing and computation both increase in a crowded scene. Measure the combined delay to estimate an end-to-end percentile.\par
Of the sites that meet the deadline, stability and local protection requirements, use the least expensive. If functions share a path of capacity $C$ with packet sizes $b_i$ and reserved rates $f_i$, they must satisfy $\sum_i b_i f_i\le C$. Bursts can still exceed the queueing allowance, so the scheduler checks delay after admission. Use hysteresis to avoid repeated moves when load fluctuates near a placement threshold.\par
\Needspace{5\baselineskip}\par\smallskip\noindent\textbf{Corollary 1. The price of a missed update}\par\nobreak
Use an illustrative scalar output measured in millimetres with $K_R=1$, $b_R=0$, $e_0=1$ mm and $\delta_R=3$ mm. The three parameter pairs in Table 5 represent distinct smooth regimes. In particular, the first row can describe rapid motion before contact only if its bounds hold. It does not model an impact reset.\par
\begin{table}[!htb]\small\centering\setlength{\tabcolsep}{4pt}\renewcommand{\arraystretch}{1.18}\caption{Illustrative placement with no loss. Entries use (3) and (5) at 30 Hz with 7 ms fixed overhead and zero segment length.}\vspace{4pt}\begin{tabular}{@{}>{\RaggedRight\arraybackslash}p{\dimexpr 0.3400\linewidth-10.88pt\relax}>{\RaggedRight\arraybackslash}p{\dimexpr 0.1400\linewidth-4.48pt\relax}>{\RaggedRight\arraybackslash}p{\dimexpr 0.2000\linewidth-6.40pt\relax}>{\RaggedRight\arraybackslash}p{\dimexpr 0.1400\linewidth-4.48pt\relax}>{\RaggedRight\arraybackslash}p{\dimexpr 0.1800\linewidth-5.76pt\relax}@{}}\toprule
\bfseries Regime & \bfseries L (1/s) & \bfseries Mismatch (mm/s) & \bfseries H (ms) & \bfseries Age test\\\midrule
Rapid approach & 300 & 50 & 3.328 & Fails\\\addlinespace[1.7pt]
Visual servo & 20 & 20 & 34.657 & Fails\\\addlinespace[1.7pt]
Slowly varying state & 2 & 5 & 225.993 & Passes\\\addlinespace[1.7pt]
\bottomrule\end{tabular}\end{table}
Allocate 4 ms to the path, 2 ms to processing including execution overhead and 1 ms to relative clock error. Rounding up to hundredths gives a minimum rate of 36.16 Hz for the middle row. At 30 Hz the envelope is 3.481 mm. At 40 Hz it is 2.793 mm, with only 2.657 ms left for the next segment. At 60 Hz the margin is approximately 10.991 ms. One lost update at 60 Hz uses the same age budget as 30 Hz without loss. The same hand may thus authorize approach, deny release and request a fresh view within one task.\par
\begin{figure}[!htb]\centering\includegraphics[width=0.965\linewidth]{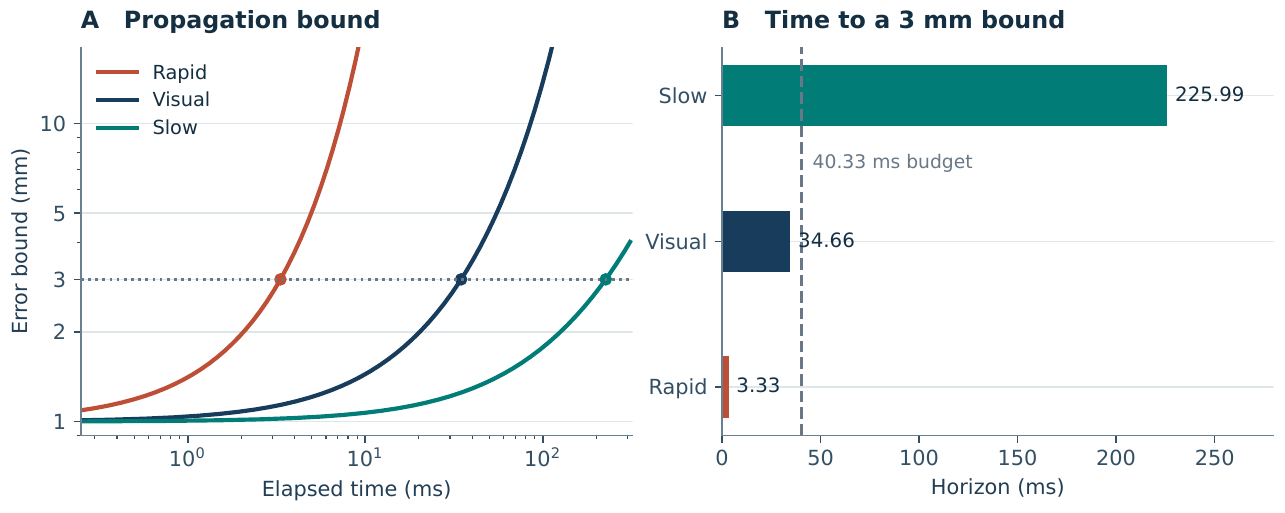}\caption{Error growth and admissible budgets for the three parameter pairs in Table 5. The curves plot analytical bounds.}\end{figure}
\Needspace{5\baselineskip}\par\smallskip\noindent\textbf{Corollary 2. A conditional three-way split}\par\nobreak
Consider four paths, including sampling overhead, with delays of 1 ms onboard, about 37 ms on site, 78 ms regionally and 213 ms under congestion [E]. Only the onboard path meets a 3.328 ms horizon. Even the on-site path misses a 34.657 ms horizon. All four fit within 225.993 ms at zero segment length. Shortening the path delay can make more sites eligible.\par
\Needspace{6\baselineskip}\subsection{Reflexive predictability}
\Needspace{5\baselineskip}\par\smallskip\noindent\textbf{P3. Local regulation can extend predictability}\par\nobreak
In a fixed Euclidean metric suppose $\langle a-b,\hat f(a,u)-\hat f(b,u)\rangle\le-\lambda\|a-b\|^2$ uniformly, $\lambda>0$. Differentiating $E^2/2$ and using the mismatch bound gives $D^+E\le-\lambda E+\mu$ [\hyperlink{0ref91}{91}]. Hence\par\nopagebreak[4]
\begin{equation}E(t_0+h)\le e_0 e^{-\lambda h}+\frac{\mu}{\lambda}(1-e^{-\lambda h}).\end{equation}
If both ends of the convex combination are at most $d_R$, the bound holds while the assumptions apply. A higher servo gain can amplify noise or saturate an actuator, increasing $\mu$, so estimate the actual contraction rate $\lambda$ in the chosen metric. The wrist loop constrains the wrist. A tray that moves independently needs its own observations.\par
The ratio of disturbance to contraction rate bounds long-run error. With a pose target, the onboard controller adjusts the actuator input using measured position error, so the twin must simulate that feedback. If the command specifies raw torque, the twin propagates the mechanism under the specified input. Recheck the error bound when contact resets, actuator saturation or material deformation change the dynamics.\par
\Needspace{6\baselineskip}\subsection{Layers of equivalence and latent twins}
Geometry, dynamics, contact, perception and semantics each require a separate check. For example, a correct mesh can be associated with the wrong cup. For a latent twin, let $z_t=E(o_t)$ and define surprise as $s_t=\|z_t-P(z_{t-1},u_{t-1})\|$. A high score can prioritize inspection of an object with a large prediction residual. To use the score for a tolerance in millimetres, first calibrate it against measured position errors.\par
\Needspace{5\baselineskip}\par\smallskip\noindent\textbf{P4. Calibrated residuals}\par\nobreak
Freeze a predictor, scoring rule and evaluation unit. Given $n$ nominal scores and a new one exchangeable with them, take the $j$-th smallest calibration score, $j=\lceil(n+1)(1-\alpha)\rceil$, or infinity if $j>n$. The probability that the new score strictly exceeds this quantile is at most $\alpha$. Its rank is uniform after randomized tie breaking, and strict exceedance is conservative with ties [\hyperlink{0ref93}{93}].\par
For a whole skill, use the maximum residual in each episode as the score. Calibration on individual frames covers the selected frames and can miss a violation in another frame of the same action. Under occlusion, use an independently observed physical quantity to check the forecast even if surprise is low. Recheck exchangeability after a model update before reusing the calibration.\par
\Needspace{6\baselineskip}\subsection{Twin repair as the learning half of real-to-sim}
Real-to-sim repair has two distinct jobs. State estimation reduces the initial residual $e_0$. System identification tries to reduce $\mu$ on a declared domain. For replay windows $W$, one possible fit minimizes the objective below, where $y_j$ are observations, $w_j$ are nonnegative weights and $\eta$ penalizes departure from a prior $\theta_0$.\par\nopagebreak[4]
\begin{equation}\mathcal L(\theta)=\sum_{j\in W} w_j\|g_R(\hat x_\theta(t_j))-y_j\|^2+\eta\|\theta-\theta_0\|^2 .\end{equation}
Split training and held-out data by complete episode. A shifting sensor offset can cause the fit to attribute error to friction or delay. Before interpreting a parameter, use independent calibration and inputs that can distinguish these effects. An obstacle absent from the model requires an update to the scene structure. Check the proposed dynamic mismatch bound on held-out episodes.\par
For example, if the observations can be explained only by adding a missing barrier, continuing to fit friction can pull a reasonable coefficient away from its measured value. Section 11 examines how calibration bias affects rehearsal.\par
\Needspace{6\baselineskip}\subsection{Two architectural principles}
\Needspace{5\baselineskip}\par\smallskip\noindent\textbf{Principle 3. A single integrator for each committed state}\par\nobreak
Give each state variable one logical integrator per live epoch. If two engines advance the same contact, pick the owner in advance. A second solver may challenge the result. It cannot silently add another impulse. The invariant concerns committed effects, so independent solvers remain welcome on speculative branches.\par
\Needspace{5\baselineskip}\par\smallskip\noindent\textbf{Principle 4. Mirror authority}\par\nobreak
We distinguish measured, estimated, predicted and intended values. The body owns the measurement record. The estimator can reject an outlier while keeping the original observation. The current task owner writes intent. A single logical writer per state variable and epoch commits estimates to the live branch. Multiple estimators and physics engines can propose updates or run in parallel branches. This discipline removes conflicting commits without assuming a unique correct simulator.\par
\Needspace{6\baselineskip}\subsection{From C-RAN to a moving hand}
At China Mobile Research Institute, the first author studied which radio access functions could be pooled across sites. The company's filing documents his role there and the start of CloudMinds operations in 2015 [\hyperlink{0ref123}{123}]. In a cloud radio access network (C-RAN), the transport path and the timing requirements of each function guide the placement [\hyperlink{0ref94}{94}]. Timing requirements can also change within one robot skill. A hand can wait for the cloud to supply a goal, then use local force measurements to adjust its grip at contact.\par
A lost packet in a C-RAN can usually be retransmitted [\hyperlink{0ref16}{16}, \hyperlink{0ref94}{94}]. If the robot is gripping a glass, it must withdraw an erroneous command before the glass breaks. The robot's deadline therefore includes the last time at which the motion can be stopped.\par
\FloatBarrier\Needspace{13\baselineskip}\section{The RCU and the reverse game loop}
\Needspace{6\baselineskip}\subsection{Three layers and two links}
Link A carries world updates and task intents between the cloud and the RCU. Link B connects the RCU to the Body OS at the robot's Central Control Unit (CCU). It carries task-level intents and status summaries. The fast onboard interface also carries checked motion references toward the CCU and measured joint state and contact back to the RCU. Appendix B gives the rates for each type of exchange.\par
Earlier records called the RCU a robot control unit. Here Robot Connect Unit means the cloud client on the robot. It maintains a local twin and checks incoming requests. The CCU handles physical motion control, including the local response when the cloud link drops. Section 7 describes the division in more detail.\par
\Needspace{6\baselineskip}\subsection{Game play in reverse}
In an online game, the player operates a client and the avatar lives on the server. Here the player acts through HARIX Cloud Brain, and the game client runs inside the physical robot. The RCU takes the player's intent and uses a skill controller to generate control inputs for the robot in the digital twin. The physics solver applies those inputs and computes a time-stamped sequence of target joint angles, with velocities where available. The RCU checks the candidate against fresh observations before sending a short reference segment over link B. The CCU checks the segment against the robot's limits and uses sensor feedback to track it. Joint measurements and contact events go back to the RCU to correct the twin before the next decision.\par
\begin{figure}[!htb]\centering\includegraphics[width=0.965\linewidth]{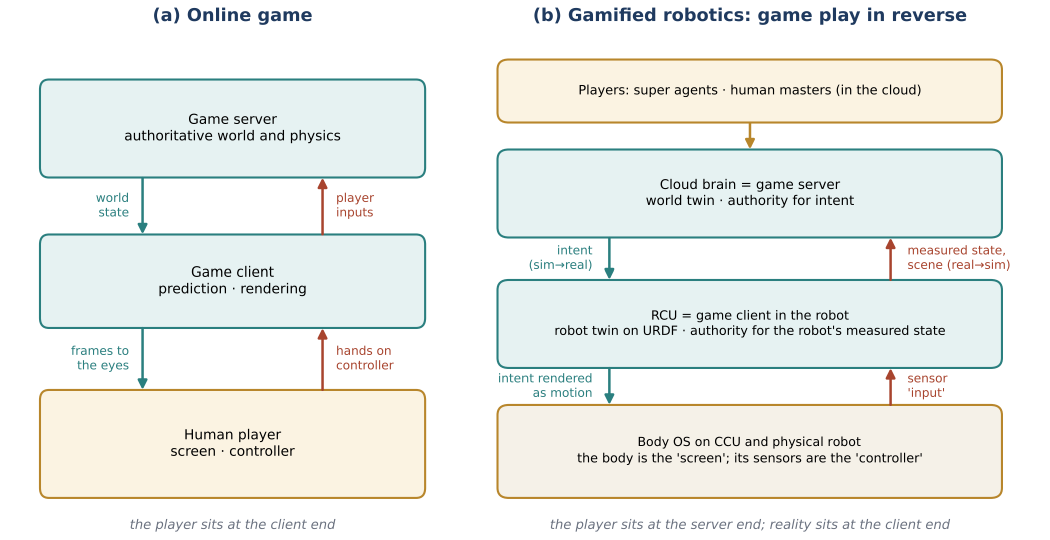}\caption{A change of authority. Predictions at either end may be revised. Measurements preserve their time of origin.}\end{figure}
\begin{table}[!htb]\fontsize{9.5}{11.4}\selectfont\centering\setlength{\tabcolsep}{4pt}\renewcommand{\arraystretch}{1.18}\caption{Same mechanisms, different consequences.}\vspace{4pt}\begin{tabular}{@{}>{\RaggedRight\arraybackslash}p{\dimexpr 0.2400\linewidth-3.84pt\relax}>{\RaggedRight\arraybackslash}p{\dimexpr 0.3400\linewidth-5.44pt\relax}>{\RaggedRight\arraybackslash}p{\dimexpr 0.4200\linewidth-6.72pt\relax}@{}}\toprule
\bfseries Feature & \bfseries Online play & \bfseries Physical avatar\\\midrule
Player & Usually at client & Acts through world service\\\addlinespace[1.7pt]
Rendering & Pixels and sound & Simulated joint targets for local execution\\\addlinespace[1.7pt]
Input & Controller & Sensors and contact events\\\addlinespace[1.7pt]
State authority & Server adjudicates & Evidence constrains estimate\\\addlinespace[1.7pt]
Intent & Player input & Versioned and checked request\\\addlinespace[1.7pt]
Prediction & Smooth display & Bridge a bounded interval\\\addlinespace[1.7pt]
Correction & Replay client & Assimilate observed state\\\addlinespace[1.7pt]
Skeleton & Animation rig & Geometry and joint contract\\\addlinespace[1.7pt]
Client report & May require validation & Needs calibration and provenance\\\addlinespace[1.7pt]
Failure & Visible jump & Loss of grip or invalid action\\\addlinespace[1.7pt]
\bottomrule\end{tabular}\end{table}
\Needspace{6\baselineskip}\subsection{Definition 4. The URDF bond}
The URDF bond consists of two time-indexed maps on the registered model. The upstream map writes measured joint states and contact events from the CCU into the RCU twin. The downstream map expresses the checked segment in the CCU's joint coordinates. Each message names its clock, frame, model and epoch. Actuator and contact behavior require separate calibration.\par
\Needspace{5\baselineskip}\par\smallskip\noindent\textbf{P5. A shared kinematic model}\par\nobreak
Lock the joint order, frames, units, zero offsets and model hash of the Unified Robot Description Format (URDF) on both endpoints of link B. Extrapolate measured joints at constant velocity over age $a$. If position error, velocity error and acceleration are bounded in the same joint norm by $\epsilon_q,\epsilon_v,\bar a$, and the induced forward-kinematics Jacobian norm on the connecting segment is at most $J$, then\par\nopagebreak[4]
\begin{equation}e_{\mathrm{bind}}\le J\left(\epsilon_q+\epsilon_v a+\tfrac12\bar a a^2\right).\end{equation}
Integrating the acceleration remainder twice and applying the Jacobian gives (8). The calculation requires acceleration and Jacobian bounds over the full extrapolation interval and the connecting joint segment, respectively. Choose the interval so the assumed motion mode remains valid. For per-joint bounds, use the joint infinity norm and its induced map into Cartesian distance. A Euclidean gain paired with per-coordinate bounds can miss a factor of up to $\sqrt n$ for $n$ joints. Compliance, frame calibration and contact deformation need separate allowances.\par
For an example of binding error, take $J=0.8$ m/rad, $\epsilon_q=0.2$ mrad, $\epsilon_v=5$ mrad/s and $\bar a=20$ rad/s$^{2}$. With these parameters, (8) bounds the error by 0.244 mm at 3 ms and 49.144 mm at 78 ms.\par
\Needspace{6\baselineskip}\subsection{Concurrent real-to-sim and sim-to-real coupling}
\Needspace{5\baselineskip}\par\smallskip\noindent\textbf{P6. Coupled replicas without delay}\par\nobreak
For a body $x_b$ and twin $x_t$ with a common nominal field $F$ and shared reference, let $e=x_t-x_b$. The gains $k_b,k_t$ pull the body toward the twin and the twin toward the body, respectively. Collect the differential disturbance in $w$, $\|w\|\le\mu$.\par\nopagebreak[4]
\begin{equation}\dot x_b=F(x_b)+k_b e+w,\qquad \dot x_t=F(x_t)-k_t e .\end{equation}
If $F$ has one-sided Lipschitz constant $\nu$ and $\rho=k_b+k_t-\nu>0$, subtraction and the inner product with $e$ give $D^+\|e\|\le-\rho\|e\|+\mu$. Thus (6) applies to $\|e\|$ with rate $\rho$. At a fixed mismatch bound, increasing the sum of the coupling gains tightens the bound on disagreement. If an obstacle blocks a door, the robot can correct the position in the twin using the measured position while maintaining the force on the physical door.\par
For a nominal field contracting at rate $\lambda$, adding both gains at $\lambda$ reduces the asymptotic disagreement bound from $\mu/\lambda$ to $\mu/(3\lambda)$. One gain gives $\mu/(2\lambda)$ under the same mismatch bound. Tracking of the task reference must be measured separately.\par
In an implementation of (9), the RCU uses measurements to correct the twin and the CCU tracks the trajectory derived from the task intent. To test coupling in the other direction, the RCU can propose a bounded correction to a later segment. The CCU checks the segment before issuing actuator commands. If the correction is late or contact has changed, the CCU uses local measurements to check whether the segment still applies. Sampling and actuator saturation change how the correction takes effect, so joint testing must check tracking stability under those conditions. Figure 5.4A compares the physical robot and its simulated counterpart in offline replay [I].\par
\begin{figure}[!htbp]\centering
\includegraphics[width=0.48\linewidth]{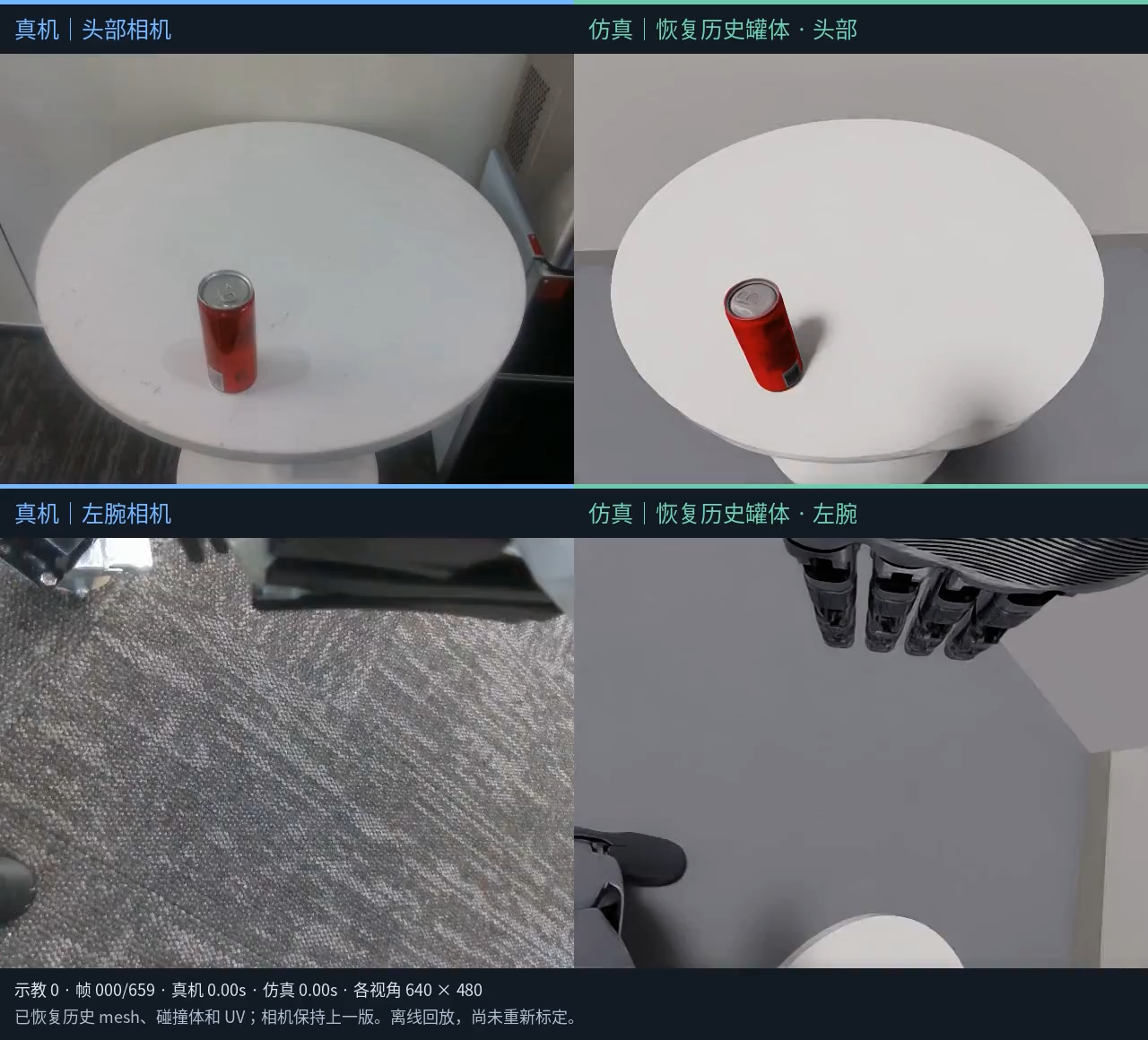}\hfill
\includegraphics[width=0.48\linewidth]{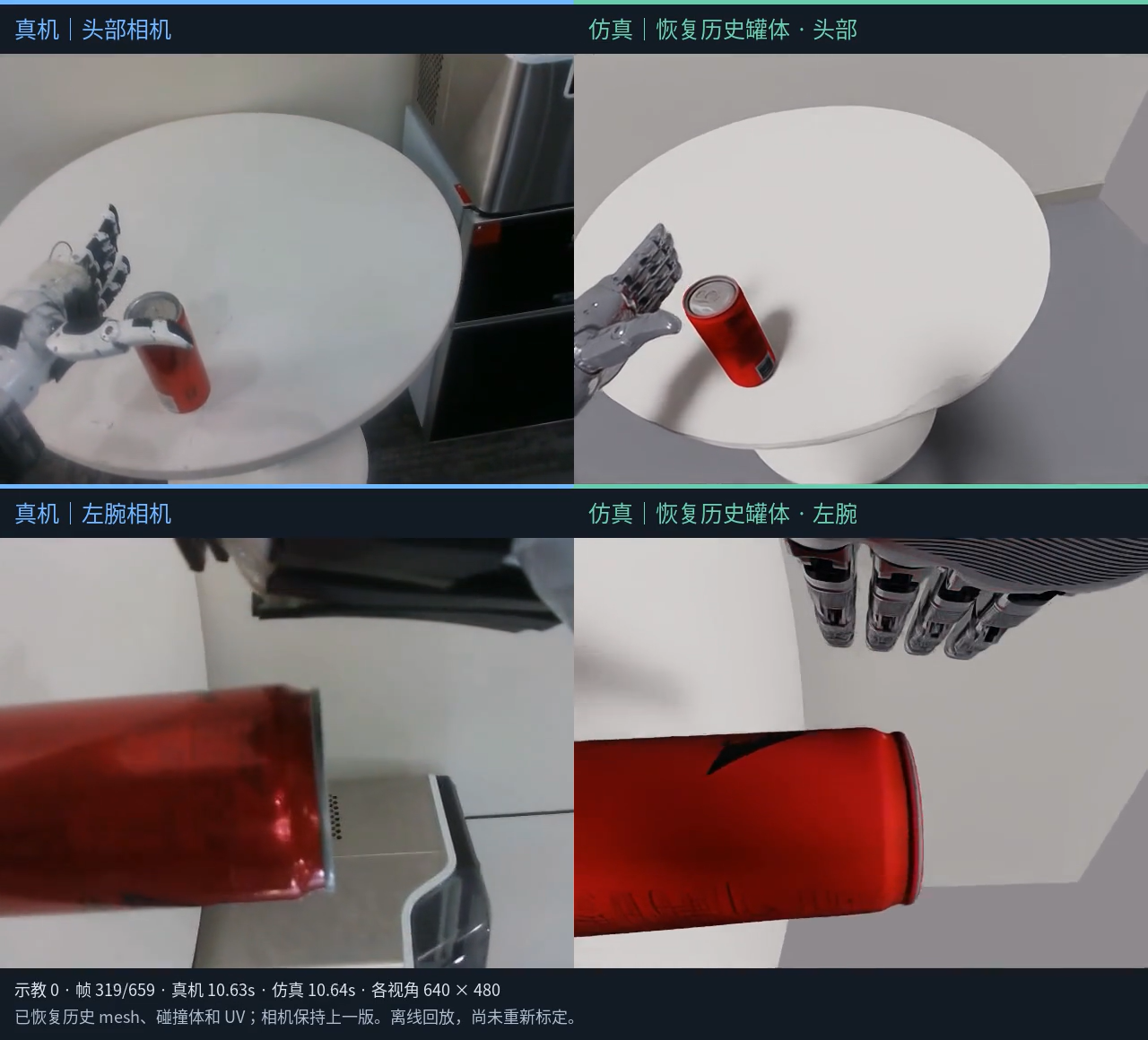}
\caption*{Fig. 5.4A. Physical robot and simulation during an offline replay of a can-handling demonstration [I]. The images show the start and the approach to the can. In each image, the physical robot is on the left and the simulation is on the right, with head views above left-wrist views. The cameras had yet to be recalibrated.}
\end{figure}
\Needspace{6\baselineskip}\subsection{Transporting intent and the cost of delayed state}
\Needspace{5\baselineskip}\par\smallskip\noindent\textbf{P7. What a shared trajectory cancels}\par\nobreak
An ideal follower of $r(t-\tau)$ lags a ramp $r(t)=vt$ by $v\tau$. For a general differentiable reference the lag norm is bounded by $\tau\sup\|\dot r\|$ over that interval. Even when both sides have the current reference, delayed cross-feedback can reintroduce nominal motion. For $i,j$ denoting opposite sides, $a,k>0$, consider\par\nopagebreak[4]
\begin{equation}\dot x_i=\dot r-a(x_i-r)+k[x_j(t-\tau)-x_i(t)]+w_i .\end{equation}
Set $z_i=x_i-r$, $c=(z_b+z_t)/2$ and $d=(z_t-z_b)/2$. Write $\bar w=(w_b+w_t)/2$, $\Delta w=(w_t-w_b)/2$. Adding and subtracting the two equations gives\par\nopagebreak[4]
\begin{equation}\dot c=-(a+k)c+kc(t-\tau)+k[r(t-\tau)-r(t)]+\bar w ,\end{equation}
\begin{equation}\dot d=-(a+k)d-kd(t-\tau)+\Delta w .\end{equation}
The synchronization monitor sees $2d$. The body tracking error is $c-d$. With zero disturbance and a ramp, $d=0$ and $c=-kv\tau/a$ are an exact steady solution. Both homogeneous modes are stable for each fixed finite delay. Indeed, a characteristic root with nonnegative real part would require $|s+a+k|=k|e^{-s\tau}|\le k$, contradicting $|s+a+k|\ge a+k$. This is a stable tracking failure. At $a=10$, $k=20$ per second, $v=400$ mm/s and $\tau=45$ ms, perfect agreement coexists with a 36 mm lag.\par
Replace the cross term in (10) by $k[z_j(t-\tau)-z_i(t)]$. The reference difference disappears from (11). For an estimated age $\hat\tau$ used in reconstructing the peer residual from raw state, the remaining forcing has magnitude at most $kV|\hat\tau-\tau|$ if $\|\dot r\|\le V$. With constant age error on a ramp the common lag magnitude becomes $k|v||\hat\tau-\tau|/a$. Sending a residual calculated at the source avoids that reconstruction when both endpoints share the reference epoch and version.\par
Direct feedback of the entire delayed error gives the scalar equation $\dot e=-ke(t-\tau)$. For positive delay it is asymptotically stable exactly when $0<k\tau<\pi/2$ [\hyperlink{0ref128}{128}]. The characteristic equation $s+ke^{-s\tau}=0$ first crosses the imaginary axis at $s=ik$ when $k\tau=\pi/2$. Here $k$ is the feedback gain of the scalar equation. Substituting the bandwidth of a sampled second-order controller would give a margin for the wrong model.\par
If current body-to-twin disagreement is bounded by $D$, the triangle inequality gives $|z_b|\le |c|+D/2$. For a disturbance-free steady ramp with common age error at most $\Delta$, the RCU can compare $k|v|\Delta/a+D/2$ with the tracking tolerance. With the gains above, reserving 1 mm of a 3 mm tolerance for half the disagreement leaves 2.5 ms for the time-alignment error.\par
\Needspace{6\baselineskip}\subsection{Delay isolation}
\Needspace{5\baselineskip}\par\smallskip\noindent\textbf{P8. The limit of delay isolation}\par\nobreak
Suppose the local subsystem with state $y$ is input-to-state stable with respect to an exogenous bounded signal $v$ [\hyperlink{0ref97}{97}]. A delayed copy satisfies the same norm estimate if its history is bounded. For delay $D\ge0$ the estimate takes the form\par\nopagebreak[4]
\begin{equation}\|y(t)\|\le\beta(\|y(0)\|,t)+\gamma\left(\sup_{-D\le s\le t}\|v(s)\|\right).\end{equation}
Here $\beta$ is a class $\mathcal{KL}$ function and $\gamma$ is of class $\mathcal K$. The estimate follows by bounding the shifted input on its enlarged domain. A cloud planner that continually reacts to $y$ closes another feedback loop. It needs its own stability or finite-gain analysis. A bounded command can still be obsolete.\par
\Needspace{6\baselineskip}\subsection{Execution dialogue}
Consider intent 42 in a cup placement task. The first attempt authorizes approach and an initial grasp. If the hand reaches the target and the load reading stays fixed, the system records the grasp as unconfirmed. The execution record stores the acknowledgment, trajectory status and load observation separately. A fresh observation may support a retry from a different approach. If the connection drops after release, the system must check whether the tray holds the cup before resuming.\par
The execution manager records receipt, progress and any unresolved physical effect. It distinguishes verified success, recoverable failure, escalation, terminal failure and timeout. If a task times out before the cup's location is known, recovery starts by verifying its location.\par
\Needspace{6\baselineskip}\subsection{Architectural implications}
The RCU compares the source timestamp, the reference schedule and the time at which the action takes effect. Keep all three in the execution record so that admission decisions can be replayed when investigating a timing fault.\par
\FloatBarrier\Needspace{7\baselineskip}\section{Digital rehearsal and digital imagination}
Digital imagination is the ability to start from measured state, simulate possible actions and use the results to revise the choices. The system keeps an observation log, updates its estimate as measurements arrive and forks rehearsal trajectories from that estimate. The RCU checks a selected action before passing it to the body.\par
\Needspace{6\baselineskip}\subsection{Rehearsing before an irreversible step}
For the moving tray, revision $v$ records the gripper load, cup pose, tray velocity and teacher's goal. The solver tests early release (A) and release after following the tray for another 80 ms (B) under a range of friction and timing errors. If neither timing keeps the cup supported, branch C lets the robot keep its grip and accounts for the cost of asking a person to clear the path.\par
At the end of a search, compare the objects and conditions used by the simulation with fresh measurements. A change to the tray's supporting surface invalidates the placement plan. Record the version and tolerance of each relevant object so that an unrelated update to the room does not force a new search.\par
The table reports physics simulation rates for four recorded scenes. The dexterous hand interacting with a single object ran at about 74 Hz [I]. Separate GPUs can rehearse candidate policies concurrently. Figure 6.1A shows a tabletop rehearsal. The original record omits the hardware, time step and solver settings.\par
\begin{table}[!htb]\small\centering\setlength{\tabcolsep}{6pt}\renewcommand{\arraystretch}{1.18}
\caption*{Physics simulation rates for look-ahead rehearsal [I].}
\begin{tabular}{@{}lr@{}}\toprule
\textbf{Scene} & \textbf{Physics simulation rate (Hz)}\\\midrule
Two-finger gripper, one object & 364\\
Two-finger gripper, multiple objects & 228\\
Dexterous hand, one object & 74\\
Dexterous hand, multiple objects & 49\\\bottomrule
\end{tabular}\end{table}
\begin{figure}[!htbp]\centering
\includegraphics[width=0.53\linewidth]{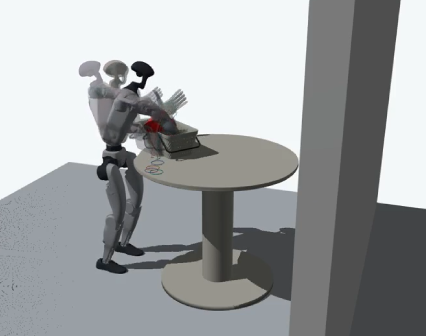}
\caption*{Fig. 6.1A. Look-ahead rehearsal of a tabletop manipulation task [I]. The overlaid robot poses show the simulated motion.}
\end{figure}
\FloatBarrier
\Needspace{6\baselineskip}\subsection{The twin as a training environment}
A failed grasp supplies a matched initial condition. Fork it before contact, hold scene identity fixed, change one decision and compare the resulting loss. A teacher can annotate why a superficially successful action was unacceptable, such as placing the cup beyond the recipient's reach. The learning record should distinguish a teacher preference, a simulated reward and a measured outcome.\par
For a short decision with context $g$, action $a$ and return $R$, update the sample mean as follows. For a long task, the return should include delayed damage, human intervention, time and energy. Keep all branches from a measured episode in the same partition so training and evaluation do not use the same physical experience [\hyperlink{0ref62}{62}, \hyperlink{0ref140}{140}].\par\nopagebreak[4]
\begin{equation}Q_{n+1}(g,a)=Q_n(g,a)+\frac{R_{n+1}-Q_n(g,a)}{n+1}.\end{equation}
A corrected observation can change the next command in the same execution. To assess improvement from training across episodes, score the new policy on held-out episodes using a fixed evaluator. Scoring it on an episode used for the update counts gains on that episode as gains on new tasks.\par
\Needspace{6\baselineskip}\subsection{Physical and latent imagination}
A latent predictor can propose that a drawer is locked, jammed or heavy. The physics model assigns different constraints and contact behavior to those cases. When the model cannot distinguish them, a small, reversible movement can measure initial resistance. Learned rollouts, model-based planning and model-free refinement have substantial prior art [\hyperlink{0ref58}{58}, \hyperlink{0ref59}{59}, \hyperlink{0ref60}{60}, \hyperlink{0ref61}{61}, \hyperlink{0ref142}{142}, \hyperlink{0ref143}{143}].\par
The system can associate the teacher's observation, a simulated opening and the next physical measurement with the same drawer. Update the drawer's state in the live world when the measured displacement confirms it is open.\par
\Needspace{6\baselineskip}\subsection{Propose, predict, verify, act}
A skill agent proposes actions, and a latent world model ranks them before the physics engine tests leading candidates over a range of friction, mass, contact and visibility conditions. Video predictors and vision-language-action policies can propose candidates [\hyperlink{0ref66}{66}, \hyperlink{0ref72}{72}]. Actions such as cup release require contact and load evidence from the body. If the observations leave several plausible choices, the system can ask the operator a question, as in KnowNo [\hyperlink{0ref106}{106}].\par
The simulator starts each candidate from the same time-stamped scene and finds the worst violation of each constraint over the recorded parameter set. Rank candidates that pass the constraint checks by expected utility. The long forecast guides planning, with authority limited to the next verified segment. For a reversible step, the system can skip cloud rehearsal if the body checks limits and measurement age before acting and verifies the outcome afterward.\par
A fast path proposes a familiar, bounded action in a calibrated regime. A slower path spends time separating plausible futures [\hyperlink{0ref98}{98}]. Both use the same local admission rule. For $K$ candidates, $M$ uncertainty cases, $P$ genuinely concurrent workers, a per-rollout upper time $b$ and bounded fixed overhead $c$, a sufficient schedulability check under balanced independent jobs is\par\nopagebreak[4]
\begin{equation}A_{\mathrm{fork}}^+ + c + \lceil KM/P\rceil b + \ell \le \min_{R} H_R .\end{equation}
Here $A_{\mathrm{fork}}^+$ is age at the fork and $c$ includes return and actuation. The simulated duration can be much longer than wall time. Beyond a certified horizon the forecast is useful for ranking or deciding what to measure. Its tail does not license execution. Section 11.9 times a 1.2 s simulation and tests precisely this distinction.\par
\Needspace{6\baselineskip}\subsection{Bounded imagination}
\Needspace{5\baselineskip}\par\smallskip\noindent\textbf{Principle 5. Rehearse broadly, commit a checked prefix}\par\nobreak
Let $\mathcal F$ be a common, independently admissible set of action prefixes. For each $a$ let $J(a)$ be expected physical return from the current history and $\widehat J(a)$ the simulated estimate. Assume a simultaneous bound $|J(a)-\widehat J(a)|\le\epsilon$ over this set. If $\hat a$ maximizes the estimate and $a^*$ maximizes the true return, then\par\nopagebreak[4]
\begin{equation}0\le J(a^*)-J(\hat a)\le 2\epsilon .\end{equation}
Against a feasible incumbent, a predicted gain exceeding $2\epsilon$ guarantees a positive gain under these assumptions. A pointwise interval for a single candidate will not do after selecting among thousands. If the bound is marginal at level $1-\alpha/K$ for each of $K$ predeclared candidates, a union bound suffices for simultaneous coverage. Adaptive candidates require fresh validation or an appropriate sequential guarantee. Appendix A.11 gives the proof and the limitation for threshold rewards.\par
If calibration error dominates the predicted differences among candidates, use the available time to recalibrate or make a new measurement before expanding the search.\par
\FloatBarrier\Needspace{7\baselineskip}\section{TRI-LOOP reference architecture}
TRI-LOOP numbers the control layers from the body up. L1 (Loop 1 Subsystem) is the Body OS on the CCU. It uses joint and contact feedback to control the robot. L2 (Loop 2 Subsystem) is the RCU. It checks the next motion segment against its local twin and measurements. L3 (Loop 3 Subsystem) is HARIX Cloud Brain. It revises the task plan using observed outcomes. Independent protection can inhibit motion at any point.\par
\begin{figure}[!htb]\centering\includegraphics[width=0.965\linewidth]{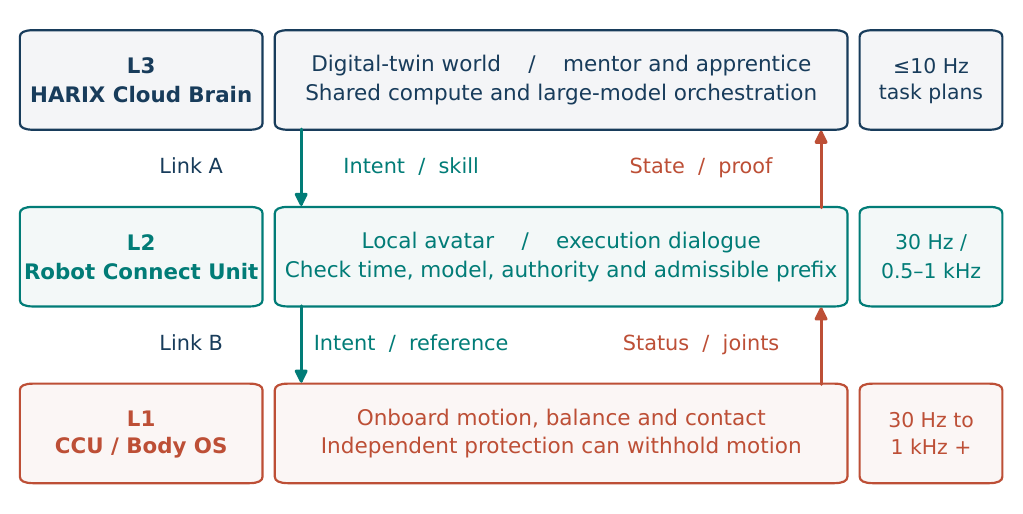}\caption{HARIX Cloud Brain (L3), the RCU (L2) and the Body OS on the CCU (L1) close three distinct loops. Independent protection can interrupt motion.}\end{figure}
\begin{table}[!htb]\small\centering\setlength{\tabcolsep}{4pt}\renewcommand{\arraystretch}{1.18}\caption{Reference placement and indicative rates [Pr]. Biological terms are analogies.}\vspace{4pt}\begin{tabular}{@{}>{\RaggedRight\arraybackslash}p{\dimexpr 0.1800\linewidth-4.32pt\relax}>{\RaggedRight\arraybackslash}p{\dimexpr 0.2200\linewidth-5.28pt\relax}>{\RaggedRight\arraybackslash}p{\dimexpr 0.2300\linewidth-5.52pt\relax}>{\RaggedRight\arraybackslash}p{\dimexpr 0.3700\linewidth-8.88pt\relax}@{}}\toprule
\bfseries Layer & \bfseries Location & \bfseries Schedule & \bfseries Returned information\\\midrule
L3 & Site or region & Up to 10 Hz for task decisions & Intent, policies and revisions\\\addlinespace[1.7pt]
L2 & RCU & 30 Hz and 500--1,000 Hz & Admission, residuals and execution status\\\addlinespace[1.7pt]
L1-V & Body accelerator & 30--200 Hz & Visuomotor and tactile decisions\\\addlinespace[1.7pt]
L1-C & CCU and local servo controllers & 0.2--1 kHz & Servo, balance and contact\\\addlinespace[1.7pt]
L1-S & Independent protection & 1 kHz or faster & Inhibit, hold or protective action\\\addlinespace[1.7pt]
\bottomrule\end{tabular}\end{table}
\Needspace{6\baselineskip}\subsection{L3. HARIX Cloud Brain}
HARIX Cloud Brain maintains a digital-twin world model that the next task can reuse. The model records each object's identity, reference frame, measurement time, uncertainty and source. A human teacher can demonstrate, correct or take over as the robot's mentor. The super-agent operates the same digital character as the apprentice. Both can inspect the scene, start a rehearsal branch and submit a task intent through the Player API.\par
The cloud platform runs the live world and provides model serving, simulation and training. It assigns large models to perception, planning and skill learning and can distribute rehearsals and training over GPUs to reserve compute for live operations. The robot handles controls that need fast feedback. A regional deployment must fit the task's latency budget and have permission to access the site data.\par
HARIX Cloud Brain makes routine task decisions at up to 10 Hz (at least 100 ms apart), with slower updates when the task permits. Observations and execution reports follow their own schedules. Human takeover and cancellation are event-driven. The RCU and onboard control loops handle motion corrections and protective responses that need to happen sooner.\par
A procedure compiler converts a service routine into skills and their execution order. For example, a robot clearing a room identifies an item, confirms it may be collected, collects it and checks the result. If the item may belong to a guest, the robot asks before touching it. A player can inspect the observation that raised the question, demonstrate an alternative or approve a different goal. The cloud separately records the rehearsal branch, decision and outcome.\par
\Needspace{6\baselineskip}\subsection{L2. The Robot Connect Unit}
At L2, the RCU receives world updates and task intents on link A, caches time-stamped state and checks requests against local observations. After checking the skill version and validity window, it sends short trajectory segments on onboard link B and reports progress or the reason for rejection. The RCU can include a 5G endpoint.\par
The RCU stores current object versions, the calibrated robot twin, the latest control epoch and a journal of actions with uncertain effects. During a cloud outage, the CCU may complete an unfinished segment whose authorization and local limits still hold.\par
\Needspace{6\baselineskip}\subsection{L1. Body OS and the CCU}
The Central Control Unit (CCU) is the robot's onboard main controller, or body domain controller. It runs the supervisory functions of the Body OS. Time-critical work can run on real-time cores or distributed joint controllers. The RCU sends short, time-stamped reference trajectories over link B. The CCU decides whether the body can execute each segment within local limits, then coordinates motion, balance and contact control. Joint measurements, contact events and execution status return over the same link. An onboard accelerator may run the local visuomotor policy.\par
If link B drops or a reference expires, the CCU may reject or interrupt the motion and carry out the task's fallback, such as supporting the load or making a controlled stop. Independent protection must be able to inhibit motion when either unit fails. If the units share hardware, measure control timing and verify that protection can intervene on time under overload and loss of communication.\par
For illustration, a continuous control-affine model with correctly observed state and a relative-degree-one safety function $h$ may filter the requested input using a barrier constraint [\hyperlink{0ref100}{100}]. With $\dot x=f(x)+g(x)u$ and $\gamma>0$, consider\par\nopagebreak[4]
\begin{equation}\min_{u\in U}\|u-u_{\mathrm{cmd}}\|^2,\qquad \nabla h(x)^\top(f(x)+g(x)u)\ge-\gamma h(x).\end{equation}
The filter applies when the initial state is admissible, the constraint is feasible and the controller can execute the solution. Position constraints expressed through torque often have higher relative degree and need a constraint for the actual dynamics. Validation must account for sampling, estimation error, actuator saturation and contact transitions. If loss of support would drop a load, the protective action must maintain that support. Industrial collaboration and personal care devices fall under different safety standards [\hyperlink{0ref101}{101}, \hyperlink{0ref102}{102}, \hyperlink{0ref111}{111}].\par
\Needspace{6\baselineskip}\subsection{Synchronization, interest management and time}
Link A prioritizes updates near hands, gaze targets, people and the predicted path of moving parts. Remote rooms can update at 1--5 Hz [Pr]. If a person approaches from a region updated less often, the system must expand the high-rate region or inhibit motion early enough for the robot to stop. Keep the measurement timestamp with precision synchronization [\hyperlink{0ref103}{103}] so the execution endpoint can calculate actual age.\par
A 2 kB command at 100 Hz consumes 1.6 Mbit/s, and 2.3 MB/s upstream consumes 18.4 Mbit/s in decimal units [E]. Headers, retransmission and bursts are extra. A radio-interface target [\hyperlink{0ref104}{104}] omits sensing, queues, world updates and actuator response. Link B instead timestamps joint states, contacts and short trajectory segments on the body clock.\par
\Needspace{6\baselineskip}\subsection{Deployment}
A site cloudlet [\hyperlink{0ref105}{105}] can host the live world, and a regional service can train or coordinate across sites. Example round trips are 2--8 ms on site and 30--80 ms regionally [E]. Include the sampling period when checking a placement deadline. A transfer to another site carries the execution journal and the model so the receiving site can check whether authority is still valid.\par
\Needspace{6\baselineskip}\subsection{Six nested processes within three loops}
Servo control and protective reflexes run locally. The RCU reconciles joint measurements, the visuomotor controller updates motion segments, and the online world synchronizes the worksite. Rehearsal compares candidate motions over milliseconds or seconds. Fleet learning evaluates candidate skills over hours or days. If joint measurements invalidate the conditions for a trajectory, the RCU should withdraw its authorization at once and report the measurements to the cloud.\par
For example, a teacher changes the destination from tray A to tray B during delivery. L3 updates the goal. L2 invalidates the release authorized for A and retains the grasp record. L1 maintains support until a new motion is feasible. The next load and pose observations update the same scene. This is one physical task crossing three loops, not three attempts.\par
\Needspace{6\baselineskip}\subsection{Assurance across the loops}
C1 checks physical invariants. C2 checks both twin residuals. C3 monitors calibrated surprise. C4 checks contact timing. C5 checks the task outcome independently of its proposer. C6 monitors links, validity and human intervention. Record shared sensors and power paths explicitly. Two models fed by one blinded camera can fail together. Loss-of-vision tests must verify a task-specific fallback with only the remaining channels.\par
\Needspace{6\baselineskip}\subsection{Degraded operation}
On loss of A, continue only a locally validated segment whose validity covers the remaining motion. A failed B, broken clock bound, infeasible stop or lost protective sensor invokes a task-specific local fallback. An unsupported load may require controlled support instead of immediate power removal. Test these responses under supervision before introducing people. A software safety monitor alone supplies no certification.\par
\begin{table}[!htb]\small\centering\setlength{\tabcolsep}{4pt}\renewcommand{\arraystretch}{1.18}\caption{Loss of authority under faults. Numerical thresholds require validation for the body and task.}\vspace{4pt}\begin{tabular}{@{}>{\RaggedRight\arraybackslash}p{\dimexpr 0.2500\linewidth-4.00pt\relax}>{\RaggedRight\arraybackslash}p{\dimexpr 0.2400\linewidth-3.84pt\relax}>{\RaggedRight\arraybackslash}p{\dimexpr 0.5100\linewidth-8.16pt\relax}@{}}\toprule
\bfseries Observation & \bfseries Mode & \bfseries Required behavior\\\midrule
A within budget & Full & Check time and limits on each dispatch\\\addlinespace[1.7pt]
A age rising & Conservative & Reduce commitments and reallocate work\\\addlinespace[1.7pt]
A interrupted & Local shadow & Only prevalidated segments until expiry\\\addlinespace[1.7pt]
A expired & Local fallback & Protect load and reconcile before restart\\\addlinespace[1.7pt]
B or RCU lost & Body only & Independent task-specific response\\\addlinespace[1.7pt]
Invariant at risk & Protection & Override other modes\\\addlinespace[1.7pt]
\bottomrule\end{tabular}\end{table}
\Needspace{6\baselineskip}\subsection{Outcome, retry and governed skill improvement}
A retry requires evidence of failure, a restorable state, a fresh admission decision and remaining time, energy and attempt budgets. Resolve any uncertain physical effect first. If the gripper closed without taking the load, confirm that the object is supported, then evaluate a different wrist orientation or direction of approach. Log the previous attempt, the change in pose or other condition, the skill version and the operator. Another observation may be sufficient to diagnose the failure before starting a new physical attempt.\par
Governed recursive self-improvement (RSI) uses fleet execution records to train and evaluate successive skill candidates. Preserve the evidence, generate a candidate, then test it on held-out sites and tasks. An authorized release process signs a passing candidate and deploys it to a limited group. The next evaluation uses the resulting execution records.\par
A candidate must pass a fixed regression suite and independent review before signed trial deployment. During the trial, verify rollback and record performance on unfamiliar objects. An independent process controls the completion criteria, rollback authority and protective kernel so that a candidate cannot improve its score by changing how completion is judged.\par
\FloatBarrier\Needspace{13\baselineskip}\section{Reliability is a property of the task loop}
\Needspace{6\baselineskip}\subsection{Why open sequences fail}
Consider 250 mandatory steps. For independent steps with success probability 0.99 each and no recovery, the probability of finishing the task is $0.99^{250}=0.08106$. The same product follows when each step has conditional success probability 0.99 given that all previous steps succeeded. An average measured across steps of different difficulty is insufficient to establish either assumption.\par
\Needspace{6\baselineskip}\subsection{Closed-loop completion}
\Needspace{5\baselineskip}\par\smallskip\noindent\textbf{P9. Completion under a finite recovery policy}\par\nobreak
Define the denominator as all eligible requests registered before execution. CR is the fraction with an independently verified outcome within budget, and AR the fraction completed without human intervention after registration. Timeouts, protective aborts and unresolved outcomes remain in the denominator. Thus $0\le {\mathrm{AR}}\le {\mathrm{CR}}\le1$. Their difference counts assisted successes. It omits failed interventions, so intervention frequency and minutes must be reported separately.\par
For a reached reversible step let $p$ be first-pass success, $r$ detection conditional on failure, $\pi_B$ failure of the autonomous recovery budget conditional on detection, and $c$ timely human rescue conditional on exhausted recovery. Assume all other steps that succeed can continue, undetected failure is terminal, and only exhaustion calls a human. For an irreversible step use success $p_I$. The conditional adverse contributions are\par\nopagebreak[4]
\begin{equation}q_A=(1-p)[1-r+r\pi_B],\qquad q_C=(1-p)[1-r+r\pi_B(1-c)] .\end{equation}
Let $I_j$ indicate that step $j$ is reached under the relevant policy. The expected adverse count is $\sum_j \Pr(I_j=1)q_j$ for the corresponding conditional rates. If all failures are covered by the listed events, the union bound gives, for either success definition and at most $N_R,N_I$ opportunities with uniform upper rates,\par\nopagebreak[4]
\begin{equation}P_{\mathrm{success}}\ge\max\{0,1-N_R q-N_I(1-p_I)\},\qquad q\in\{q_A,q_C\}.\end{equation}
The exposure weight $\Pr(I_j=1)$ accounts for whether the step is reached, so dependence between steps is allowed. An unweighted sum requires fixed exposure or an explicit counterfactual model. Include false vetoes, manual correction after apparent success and timeouts if they can end a task. For a model example, set $N_R=250$, $N_I=5$, $p=0.99$, $r=0.999$, $\pi_B=0.01$ and $p_I=0.9999$. The autonomous rate is bounded below by 97.2025\%. Raising the human recovery probability from $c=0.5$ to $c=1$ raises the completion bound from 98.45125\% to 99.7\%.\par
\Needspace{5\baselineskip}\par\smallskip\noindent\textbf{Corollary 3. Approaching full completion}\par\nobreak
With a fixed number of steps and an exhaustive list of failures, the completion bound approaches one as the probabilities of missed, unresolved and irreversible failures approach zero. Even if a teacher resolves every detected stall in time, missed and irreversible failures reduce completion. For the autonomous rate to approach one, the share of tasks that require human recovery must fall to zero. A queue of outstanding requests lowers the chance of timely human recovery.\par
\Needspace{6\baselineskip}\subsection{First, second and third attempts}
\Needspace{5\baselineskip}\par\smallskip\noindent\textbf{P10. A retry plateau and a general chain rule}\par\nobreak
Among detected failures suppose a fraction $\pi_\infty$ is permanently blocked under one policy. For the rest, independent recovery trials have success $s>0$. Conditioning on the two populations gives\par\nopagebreak[4]
\begin{equation}P_{\mathrm{rec}}(k)=(1-\pi_\infty)[1-(1-s)^k],\qquad \pi_B=1-P_{\mathrm{rec}}(k).\end{equation}
The limit is $1-\pi_\infty$. A finite ladder can fail for lack of time even if every case is eventually recoverable. Under a fixed adaptive policy define $p_i$ as the probability of success at slot $i$ given no earlier success, averaging over all histories still in that group. Count a stopped trajectory without success as unsuccessful in later slots. The chain rule then yields\par\nopagebreak[4]
\begin{equation}C_N=1-\prod_{i=1}^{N}(1-p_i).\end{equation}
\Needspace{5\baselineskip}\par\smallskip\noindent\textbf{Three independent operations on a recoverable step}\par\nobreak
Suppose a failed step can be fully reset and three independent trials with the same success probability $p$ are available. The probabilities of first succeeding on attempts one, two and three are $p$, $(1-p)p$ and $(1-p)^2p$. These events are mutually exclusive, so their probabilities add. In the same physical scene, the original obstruction, grasp bias or object pose can persist across attempts. Once the robot changes its wrist orientation or approach, estimate the next success rate from cases that reached that retry under the same recovery policy, as in (21). Keep attempts from the same scene together when estimating uncertainty.\par\nopagebreak[4]
\begin{equation}C_1=p,\qquad C_2=2p-p^2,\qquad C_3=3p-3p^2+p^3=1-(1-p)^3 .\end{equation}
\begin{equation}C_k-C_{k-1}=(1-p)^{k-1}p,\qquad {\mathbb E}N_{\le k}=\sum_{j=0}^{k-1}(1-p)^j .\end{equation}
\begin{table}[!htb]\small\centering\setlength{\tabcolsep}{4pt}\renewcommand{\arraystretch}{1.18}\caption*{Panel 8A. Independent opportunities, in percent [E]. The last column assumes 250 independent steps with three opportunities each.}\vspace{4pt}\begin{tabular}{@{}>{\RaggedRight\arraybackslash}p{\dimexpr 0.1700\linewidth-5.44pt\relax}>{\RaggedRight\arraybackslash}p{\dimexpr 0.1900\linewidth-6.08pt\relax}>{\RaggedRight\arraybackslash}p{\dimexpr 0.1900\linewidth-6.08pt\relax}>{\RaggedRight\arraybackslash}p{\dimexpr 0.1900\linewidth-6.08pt\relax}>{\RaggedRight\arraybackslash}p{\dimexpr 0.2600\linewidth-8.32pt\relax}@{}}\toprule
\bfseries Per try & \bfseries After 1 & \bfseries After 2 & \bfseries After 3 & \bfseries 250 steps\\\midrule
80 & 80 & 96 & 99.2 & 13.43\\\addlinespace[1.7pt]
90 & 90 & 99 & 99.9 & 77.87\\\addlinespace[1.7pt]
95 & 95 & 99.75 & 99.9875 & 96.92\\\addlinespace[1.7pt]
99 & 99 & 99.99 & 99.9999 & 99.975\\\addlinespace[1.7pt]
\bottomrule\end{tabular}\end{table}
For 8,000 operations at $p=0.95$, expect 7,600 first successes, then 380 of the 400 still pending, then 19 of the remaining 20. The last two attempts add 4.75 and 0.2375 percentage points, and one operation remains unresolved. The expected number of executions is 1.0525 per request. For a sequence of 250 independent steps, the completion probability is 0.000270\%, 53.48\% or 96.92\% with one, two or three trials per step, respectively.\par
A first-attempt success rate of 95\% gives 99.9875\% after three independent attempts with the same probability. The same first-attempt rate also fits a population with 4\% permanently blocked and per-attempt success $0.95/0.96$ in the rest. Three attempts then give about 95.9999\%. Estimate the conditional success rate from the cases that reached each retry, and record what changed in the pose, scene, skill or operator.\par
The table gives seven levels of intervention. If the conditional probability of remaining unresolved is 0.30 at every level and all unresolved tasks pass through the sequence, the final unresolved probability is $0.30^7=0.0002187$. To calculate exhaustion of autonomous recovery, multiply only through R5 because a person takes over at R6. Record the path taken when a level is skipped or the budget runs out.\par
\begin{table}[!htb]\fontsize{9.5}{11.4}\selectfont\centering\setlength{\tabcolsep}{4pt}\renewcommand{\arraystretch}{1.18}\caption{Recovery ladder. Costs are illustrative. Reversibility is assessed for each instance.}\vspace{4pt}\begin{tabular}{@{}>{\RaggedRight\arraybackslash}p{\dimexpr 0.1100\linewidth-2.64pt\relax}>{\RaggedRight\arraybackslash}p{\dimexpr 0.3400\linewidth-8.16pt\relax}>{\RaggedRight\arraybackslash}p{\dimexpr 0.2600\linewidth-6.24pt\relax}>{\RaggedRight\arraybackslash}p{\dimexpr 0.2900\linewidth-6.96pt\relax}@{}}\toprule
\bfseries Level & \bfseries Change & \bfseries Where & \bfseries Typical cost [E]\\\midrule
R0 & Repeat after reset & Body & Seconds\\\addlinespace[1.7pt]
R1 & Pose or timing & Body and RCU & Seconds\\\addlinespace[1.7pt]
R2 & Rehearsed alternative & World and RCU & Seconds to tens\\\addlinespace[1.7pt]
R3 & Skill or policy & World & Tens of seconds\\\addlinespace[1.7pt]
R4 & Task graph & Agent & Seconds to minutes\\\addlinespace[1.7pt]
R5 & Environment & World and site & Minutes\\\addlinespace[1.7pt]
R6 & Player takeover & Teacher & Queue plus work\\\addlinespace[1.7pt]
\bottomrule\end{tabular}\end{table}
\begin{figure}[!htb]\centering\includegraphics[width=0.965\linewidth]{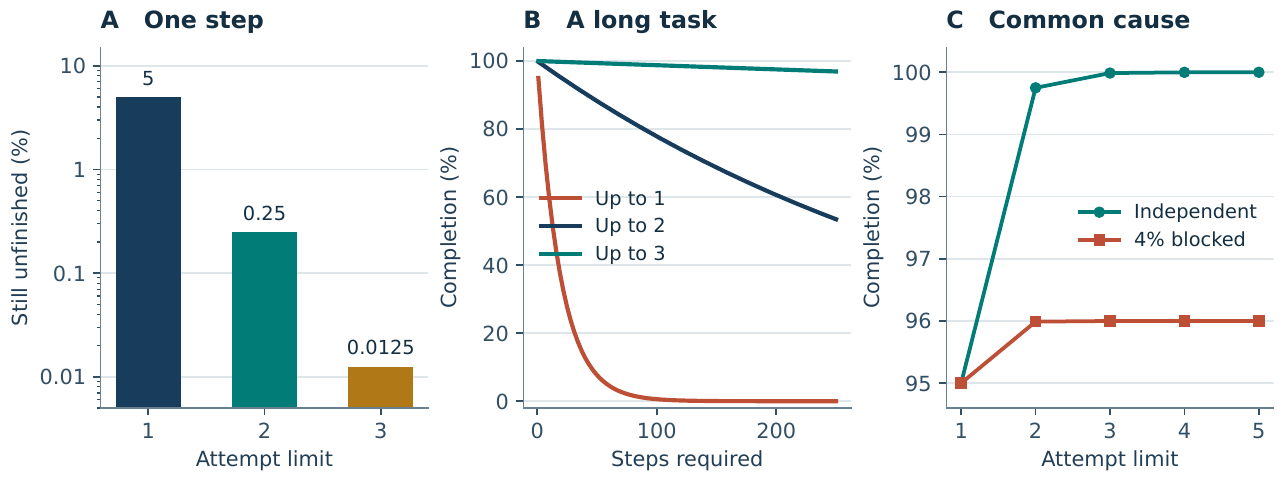}\caption{Independent opportunities, long tasks and a common-cause plateau. Panel C matches first-try success across the two populations.}\end{figure}
\Needspace{6\baselineskip}\subsection{Calibrated escalation}
If calibration leaves no action, or leaves several that current observations cannot distinguish, the system can ask the teacher a question or decline to act [\hyperlink{0ref92}{92}, \hyperlink{0ref93}{93}, \hyperlink{0ref106}{106}]. The body checks contact and load before accepting even the sole remaining candidate. Report failures, requests for help, refusals and waiting time by object group to reveal errors concentrated on uncommon objects.\par
\Needspace{6\baselineskip}\subsection{Two rates and their denominators}
In 100 requests, suppose 92 finish unaided, seven involve a mentor and five of those finish. One more ends without assistance. Then AR is 92\%, CR is 97\%, and intervention is 7\%. Use the 7\% intervention rate for staffing. Log each attempt, the first successful index, time at risk, reset cost, unresolved effects and physical side effects. Count the 100 physical requests in the denominator regardless of the number of simulated branches.\par
\FloatBarrier\Needspace{13\baselineskip}\section{Towards an open cloud robot operating system}
\Needspace{6\baselineskip}\subsection{Why an operating system, and why Android?}
Android's success rested less on its kernel than on its contracts: a hardware abstraction layer that let manufacturers ship different hardware, a stable framework that let developers write once, and a Compatibility Definition Document with a Compatibility Test Suite that made “compatible” a testable property rather than a marketing claim [\hyperlink{0ref107}{107}]. Humanoid robotics today resembles mobile computing before Android: vertically integrated stacks, skills that do not transfer between bodies, and no shared notion of conformance. ROS and ROS 2 [\hyperlink{0ref108}{108}, \hyperlink{0ref109}{109}] supply middleware and a large ecosystem, but they do not define a cloud brain, a twin, players, synchrony or safety conformance; they are the natural on-body transport inside the HAL and runtime layers proposed here. The author's HARIX OS and HARIX World [\hyperlink{0ref22}{22}] and earlier work on clustered cloud operating systems [I] are direct antecedents.\par
An operating system for gamified robots must serve three constituencies at once: makers of humanoid bodies, developers of skills and procedures, and providers of AI models — and it must let each evolve without breaking the others. The equalization theory supplies the principle by which its layers are cut: each layer boundary is a placement boundary of §4.\par
Android's compatibility definitions and tests provide a precedent for contracts across devices [\hyperlink{0ref107}{107}], and ROS and ROS 2 provide middleware between components [\hyperlink{0ref108}{108}, \hyperlink{0ref109}{109}]. The parcel handoff contract specifies the component that verifies delivery and the measurements it uses to establish that the recipient has taken the load.\par
\Needspace{6\baselineskip}\subsection{Eight layers and cross-layer services}
At L1, the Body OS comprises hardware abstraction, real-time motion with independent protection, and the visuomotor runtime. The CCU supervises these functions. The RCU client at L2 exchanges task messages, motion references and observations with L1 over link B. At L3, HARIX Cloud Brain hosts the world services, agents and application skills. Synchronization spans L3 and L2. Fleet services maintain logs, calibration, compatibility tests, registries, staged updates and rollback across layers.\par
\begin{figure}[!htb]\centering\includegraphics[width=0.965\linewidth]{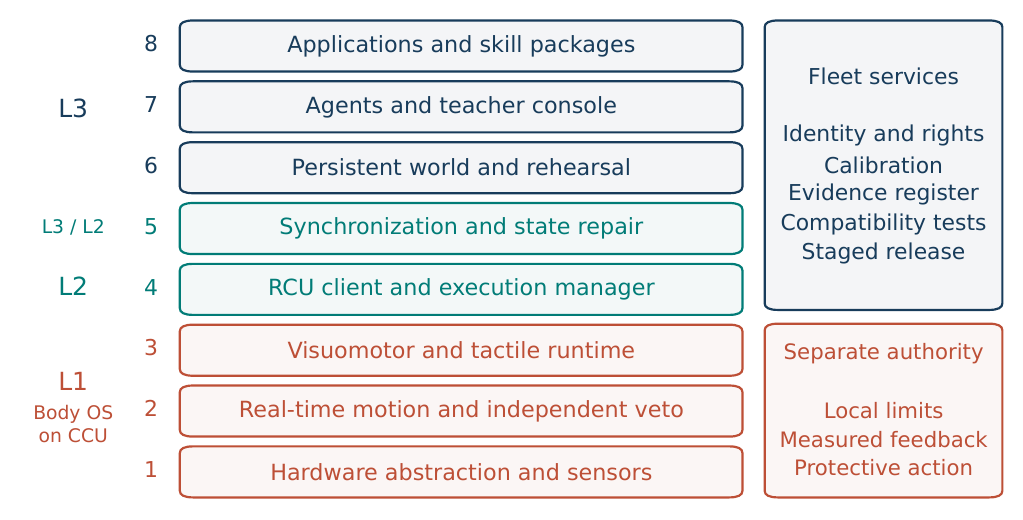}\caption{The software stack places the cloud services at L3, the RCU client at L2 and the Body OS on the CCU at L1. The synchronization layer spans L3 and L2.}\end{figure}
\Needspace{6\baselineskip}\subsection{Core interfaces}
Table 10 gives the minimum conformance tests for each interface. Appendix B specifies the messages exchanged by the cloud, the RCU and the CCU so the tests can run independently of the renderer.\par
\begin{table}[!htb]\fontsize{9.5}{11.4}\selectfont\centering\setlength{\tabcolsep}{4pt}\renewcommand{\arraystretch}{1.18}\caption{Core contracts and example conformance tests [Pr].}\vspace{4pt}\begin{tabular}{@{}>{\RaggedRight\arraybackslash}p{\dimexpr 0.2300\linewidth-3.68pt\relax}>{\RaggedRight\arraybackslash}p{\dimexpr 0.3900\linewidth-6.24pt\relax}>{\RaggedRight\arraybackslash}p{\dimexpr 0.3800\linewidth-6.08pt\relax}@{}}\toprule
\bfseries Boundary & \bfseries Contract & \bfseries Test\\\midrule
Robot HAL & Joint, sensor and power units & Inject jitter and wrong units\\\addlinespace[1.7pt]
Safety API & Independent inhibition & Remove vision and network\\\addlinespace[1.7pt]
Model bundle & Encoder, predictor and calibration & Reject mismatched versions\\\addlinespace[1.7pt]
Twin Sync & Evidence, intent, identity & Reorder, lose and repeat packets\\\addlinespace[1.7pt]
URDF bond & Timed motion and measured state & Mismatch joint order and hash\\\addlinespace[1.7pt]
Authority types & Measured, estimated, predicted, intended & Reject branch write to live state\\\addlinespace[1.7pt]
Player API & Observe, propose, rehearse, swap & Change player in flight\\\addlinespace[1.7pt]
Player Use & Authorized tool adapter & Reject expired scope and replay\\\addlinespace[1.7pt]
Decision API & Options and uncertainty & Check holdout coverage\\\addlinespace[1.7pt]
Skill bundle & Preconditions and predicates & Fail regression and roll back\\\addlinespace[1.7pt]
Fleet service & Consent, retention, lineage & Audit deletion and reuse\\\addlinespace[1.7pt]
\bottomrule\end{tabular}\end{table}
\Needspace{6\baselineskip}\subsection{Compatibility as observable behavior}
We propose seven suites. Test the protection kernel with failures upstream. Measure regional and binding error under declared conditions. Exchange players while preserving context and permissions. Replay recorded observations against a pinned version. Inject network damage and verify recovery. Interrupt an attempt between physical effect and reply. Finally, reject an unsigned or incompatible skill and verify rollback. Publish raw pass and refusal counts for every supported body, scene and software version.\par
\Needspace{6\baselineskip}\subsection{Openness, governance, security and privacy}
An open specification defines message semantics, version transitions, test vectors, reference traces and implementation rights. A particular implementation can use separately licensed components such as an engine or model [\hyperlink{0ref110}{110}, \hyperlink{0ref113}{113}]. Keep household logs for their declared purpose, obtain teaching consent separately from remote operation permission, and retain provenance and deletion requirements for derived data. Keep the authorization, release and local protection components independent of the proposing agent.\par
\FloatBarrier\Needspace{13\baselineskip}\section{Implementing the game world and its robot client}
\Needspace{6\baselineskip}\subsection{Unreal Engine 5.8 and Player Use}
The reference implementation runs the shared world on an Unreal Engine 5.8 server and keeps the local replica on the RCU. The scene graph displays committed poses, and a physics engine such as MuJoCo advances a rehearsal branch. Isaac Sim and Isaac Lab can also generate candidate trajectories. At import, check frames, mass, actuators, contact and timing so a visually similar model does not execute the motion differently.\par
The team's Player Use plugin connects the super-agent platform to the Player API through a Model Context Protocol (MCP) adapter. Agents can query the scene, rehearse, request skills and check execution status. The CCU issues physical joint commands. Unreal Engine 5.8's experimental MCP plugin serves the editor. A compatible implementation can substitute its own tools, simulator and renderer. A public schema, test vectors and version policy support conformance testing by other implementations.\par
Stage time-stamped observations, reconcile physical state at measurement time and replay known inputs to the snapshot time. Publish one immutable revision for replication, rendering and player queries. Route proposals to an admission queue. Schedule the joint-control loop independently of rendering so a slow frame leaves the servo period intact.\par
Unreal can use resimulation [\hyperlink{0ref88}{88}] to correct a scene after a delayed observation. Its editor tools [\hyperlink{0ref99}{99}] change the scene content. At runtime, a Model Context Protocol tool [\hyperlink{0ref89}{89}] can receive a request to rehearse placement. Player Use [I] sends the request to the Player API along with its scope, skill version and compute budget.\par
\Needspace{6\baselineskip}\subsection{MuJoCo and Newton as physics services}
For the experiments we instantiate MuJoCo [\hyperlink{0ref40}{40}, \hyperlink{0ref139}{139}]. A real-time world should expose its physics state through an explicit adapter. Export generalized position and velocity, contact identifiers, solver settings and initialization state. A second engine such as Newton [\hyperlink{0ref43}{43}] can run selected cases as a sensitivity study. If engines disagree at contact, record the disagreement before considering any switch of authority.\par
\Needspace{6\baselineskip}\subsection{Omniverse, Isaac Sim and Isaac Lab}
A reconstructed hotel room can be shared through a scene description for camera rendering and training [\hyperlink{0ref48}{48}, \hyperlink{0ref51}{51}, \hyperlink{0ref112}{112}]. After import, check rest pose, gravity drop, free swing, sliding distance and first contact. A discrepancy in any check warrants a separate physical model version.\par
\Needspace{6\baselineskip}\subsection{GR00T, Cosmos and Jetson Thor}
GR00T-class policies can propose short motions, and video world models can generate alternative future scenes. When perception and logging share onboard compute, queuing can delay actuation. On the target build, measure end-to-end age, missed deadlines and verified task outcomes together.\par
\begin{table}[!htb]\fontsize{9.5}{11.4}\selectfont\centering\setlength{\tabcolsep}{4pt}\renewcommand{\arraystretch}{1.18}\caption{Reference mapping. I denotes an internal design, Pr an integration proposal, and R or V a component source.}\vspace{4pt}\begin{tabular}{@{}>{\RaggedRight\arraybackslash}p{\dimexpr 0.2900\linewidth-4.64pt\relax}>{\RaggedRight\arraybackslash}p{\dimexpr 0.3800\linewidth-6.08pt\relax}>{\RaggedRight\arraybackslash}p{\dimexpr 0.3300\linewidth-5.28pt\relax}@{}}\toprule
\bfseries Function & \bfseries Candidate component & \bfseries Evidence or test\\\midrule
World and players & HARIX Cloud Brain, Unreal 5.8 & I, scene identity\\\addlinespace[1.7pt]
Agent tools & Player Use and MCP & I / Pr, authorization\\\addlinespace[1.7pt]
Editor automation & Unreal editor MCP & V, separate from motion\\\addlinespace[1.7pt]
Robot client & UE client on RCU & I, version alignment\\\addlinespace[1.7pt]
Replication & Networked physics & V / Pr, replay\\\addlinespace[1.7pt]
Live physics & MuJoCo & Sim1, local solver only\\\addlinespace[1.7pt]
Batch rehearsal & Warp, Newton, Isaac Lab & Pr, branch isolation\\\addlinespace[1.7pt]
Scene interchange & OpenUSD & V, import tests\\\addlinespace[1.7pt]
Sensor synthesis & Isaac Sim & V, calibration\\\addlinespace[1.7pt]
Model repair & Residual identification & R, holdout error\\\addlinespace[1.7pt]
Imagination & Cosmos and DreamGen & V / R, consistency\\\addlinespace[1.7pt]
Action & GR00T, V-JEPA, tactile head & R, action age\\\addlinespace[1.7pt]
Body compute & Jetson Thor class & V, thermal stress\\\addlinespace[1.7pt]
Recovery & Attempt manager & Pr, lost replies\\\addlinespace[1.7pt]
Skill lifecycle & Registry and rollback & Pr, regression\\\addlinespace[1.7pt]
Protection & Independent control & Pr, loss of input\\\addlinespace[1.7pt]
\bottomrule\end{tabular}\end{table}
\begin{figure}[!htb]\centering\includegraphics[width=0.965\linewidth]{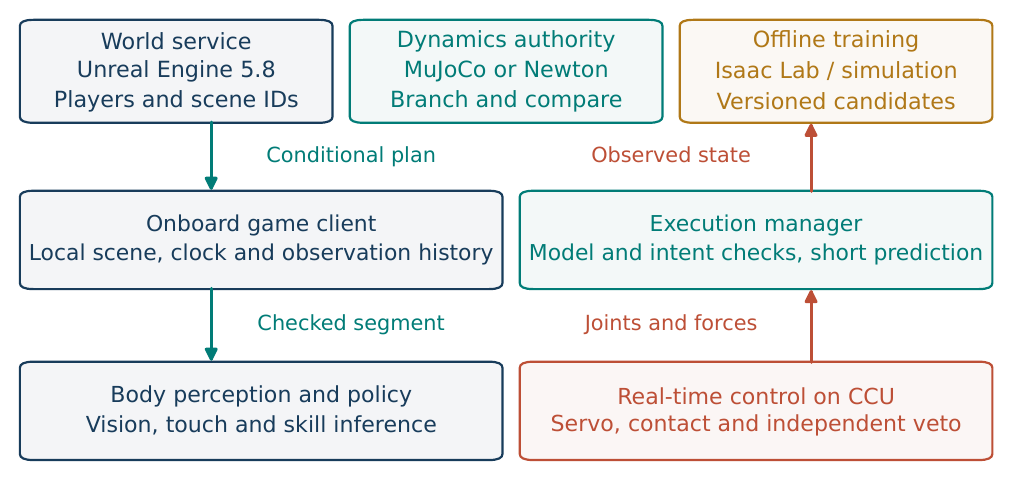}\caption{From scene data and simulated branches to an executable segment. Component placement is illustrative.}\end{figure}
\FloatBarrier\Needspace{7\baselineskip}\section{MuJoCo experiments and tests of the theory}
The earlier arm and drop results [Sim0] come from reported simulation summaries. For the paired experiments in this paper [Sim1], we used the reported dimensions and parameter ranges to build two simulated systems. Appendix D specifies the additional parameters, sampling and solver conventions.\par
\Needspace{6\baselineskip}\subsection{Protocol}
\begin{table}[!htb]\fontsize{9.5}{11.4}\selectfont\centering\setlength{\tabcolsep}{4pt}\renewcommand{\arraystretch}{1.18}\caption{Paired models at 1 kHz with implicitfast integration. Additional choices in Appendix D.}\vspace{4pt}\begin{tabular}{@{}>{\RaggedRight\arraybackslash}p{\dimexpr 0.2300\linewidth-3.68pt\relax}>{\RaggedRight\arraybackslash}p{\dimexpr 0.3900\linewidth-6.24pt\relax}>{\RaggedRight\arraybackslash}p{\dimexpr 0.3800\linewidth-6.08pt\relax}@{}}\toprule
\bfseries Item & \bfseries Nominal twin & \bfseries Perturbed simulator or sampling\\\midrule
Arm & 3 hinges. Links 0.30, 0.30, 0.20 m. Masses 2, 1.5, 0.8 kg & Mass factors 0.85--1.15. Independent joint friction 0.05--0.15 N m\\\addlinespace[1.7pt]
Damping & 0.30 N m s/rad & 0.15--0.45 and correlated torque noise\\\addlinespace[1.7pt]
Reference & 0.6 Hz with inverse dynamics & Same trajectory and gains\\\addlinespace[1.7pt]
PD setting & 0, 5, 10, 15, 25, 40, 60, 90 rad/s & Zero denotes torque only\\\addlinespace[1.7pt]
Cube & 50 mm side, 0.20 kg, friction 0.6, time constant 20 ms & 0.20--0.24 kg, friction 0.7--0.9, 6--12 ms, drop 0.12--0.25 m\\\addlinespace[1.7pt]
Reset noise & Arm 0.2 mrad, 5 mrad/s & Cube 0.5 mm, 5 mm/s, 0.3 degrees\\\addlinespace[1.7pt]
Windows & 20 arm trials with 21 windows each & 100 drops with 6 impact windows and one late window\\\addlinespace[1.7pt]
\bottomrule\end{tabular}\end{table}
Each correction copies a noisy observation to the twin. We then suspend corrections and measure the difference between the twin and disturbed trajectories over 1.5 s. We use Euclidean distance between end-effector positions for the arm and between cube centres for the drop. Arm settings share the same trials. The controller parameter $\omega$ sets the nominal PD gains.\par
\Needspace{6\baselineskip}\subsection{Empirical horizons and fitted envelopes}
Define the first violation $T=\inf\{t\ge0:e_R(t)>\delta_R\}$, taking infinity if the set is empty. An operational horizon at risk $\alpha$ is\par\nopagebreak[4]
\begin{equation}H_\alpha=\sup\{h\ge0:\Pr(T\le h)\le\alpha\}.\end{equation}
If risk is already over budget at time zero, reject the action. A concentration of first crossings at one time can push risk past the threshold in a single jump, so check cumulative risk directly at the proposed deadline. To keep 95\% of paths within tolerance throughout the segment, look at episodes with the smallest $T$. For example, suppose 6 of 100 episodes first cross at 2 ms and the other 94 at 100 ms. The empirical 95th percentile is 100 ms, but a 10 ms deadline already allows 6\% risk. Count an episode once it has crossed, even if it later recovers.\par
The reported contact summary labels 7 ms as the 95th percentile of first crossing time, and the associated plot uses pointwise error quantiles. Since the original trajectories are unavailable, we use the new first-crossing records for placement. The 420 arm windows come from 20 trials and the 600 contact windows from 100 drops, so resample independent trials or sites. A record with no crossing when observation ends at 1.5 s is right-censored. The sampling interval must be short enough to resolve a crossing.\par
\begin{table}[!htb]\fontsize{9.5}{11.4}\selectfont\centering\setlength{\tabcolsep}{4pt}\renewcommand{\arraystretch}{1.18}\caption{Earlier simulation [Sim0]. Horizons in ms for four tolerances in mm. Final column in mm.}\vspace{4pt}\begin{tabular}{@{}>{\RaggedRight\arraybackslash}p{\dimexpr 0.2000\linewidth-9.60pt\relax}>{\RaggedRight\arraybackslash}p{\dimexpr 0.1000\linewidth-4.80pt\relax}>{\RaggedRight\arraybackslash}p{\dimexpr 0.1200\linewidth-5.76pt\relax}>{\RaggedRight\arraybackslash}p{\dimexpr 0.1200\linewidth-5.76pt\relax}>{\RaggedRight\arraybackslash}p{\dimexpr 0.1200\linewidth-5.76pt\relax}>{\RaggedRight\arraybackslash}p{\dimexpr 0.1200\linewidth-5.76pt\relax}>{\RaggedRight\arraybackslash}p{\dimexpr 0.2200\linewidth-10.56pt\relax}@{}}\toprule
\bfseries Regime & \bfseries n & \bfseries 1 & \bfseries 3 & \bfseries 10 & \bfseries 30 & \bfseries At 1.5 s\\\midrule
Impact & 600 & 0 & 7 & 31 & 232 & 38.7\\\addlinespace[1.7pt]
Torque & 420 & 20 & 37 & 78 & 140 & 1,586\\\addlinespace[1.7pt]
Arm 5 & 420 & 20 & 37 & 79 & 174 & 144\\\addlinespace[1.7pt]
Arm 10 & 420 & 20 & 40 & 90 & 235 & 47.3\\\addlinespace[1.7pt]
Arm 15 & 420 & 22 & 43 & 106 & >1500 & 22.5\\\addlinespace[1.7pt]
Arm 25 & 420 & 22 & 46 & 230 & >1500 & 9.8\\\addlinespace[1.7pt]
Arm 40 & 420 & 26 & 65 & >1500 & >1500 & 3.9\\\addlinespace[1.7pt]
Arm 60 & 420 & 31 & >1500 & >1500 & >1500 & 1.9\\\addlinespace[1.7pt]
Arm 90 & 420 & >1500 & >1500 & >1500 & >1500 & 0.8\\\addlinespace[1.7pt]
Rest & 100 & 0 & >1500 & >1500 & >1500 & 1.2\\\addlinespace[1.7pt]
\bottomrule\end{tabular}\end{table}
\begin{table}[!htb]\fontsize{9.5}{11.4}\selectfont\centering\setlength{\tabcolsep}{4pt}\renewcommand{\arraystretch}{1.18}\caption*{Panel 11A. Rebuilt windows [Sim1]. Last passing grid time in ms, dash if already failing. 1500 is the observation limit.}\vspace{4pt}\begin{tabular}{@{}>{\RaggedRight\arraybackslash}p{\dimexpr 0.2000\linewidth-9.60pt\relax}>{\RaggedRight\arraybackslash}p{\dimexpr 0.1000\linewidth-4.80pt\relax}>{\RaggedRight\arraybackslash}p{\dimexpr 0.1200\linewidth-5.76pt\relax}>{\RaggedRight\arraybackslash}p{\dimexpr 0.1200\linewidth-5.76pt\relax}>{\RaggedRight\arraybackslash}p{\dimexpr 0.1200\linewidth-5.76pt\relax}>{\RaggedRight\arraybackslash}p{\dimexpr 0.1200\linewidth-5.76pt\relax}>{\RaggedRight\arraybackslash}p{\dimexpr 0.2200\linewidth-10.56pt\relax}@{}}\toprule
\bfseries Regime & \bfseries n & \bfseries 1 & \bfseries 3 & \bfseries 10 & \bfseries 30 & \bfseries At 1.5 s\\\midrule
Impact & 600 & -- & 6 & 22 & 217 & 36.962\\\addlinespace[1.7pt]
Torque & 420 & 13 & 29 & 66 & 218 & 78.985\\\addlinespace[1.7pt]
Arm 5 & 420 & 14 & 31 & 82 & 265 & 45.370\\\addlinespace[1.7pt]
Arm 10 & 420 & 14 & 32 & 90 & 381 & 31.871\\\addlinespace[1.7pt]
Arm 15 & 420 & 14 & 34 & 97 & 1217 & 22.750\\\addlinespace[1.7pt]
Arm 25 & 420 & 15 & 35 & 148 & 1500 & 12.107\\\addlinespace[1.7pt]
Arm 40 & 420 & 16 & 46 & 1500 & 1500 & 5.564\\\addlinespace[1.7pt]
Arm 60 & 420 & 20 & 84 & 1500 & 1500 & 2.646\\\addlinespace[1.7pt]
Arm 90 & 420 & 28 & 1500 & 1500 & 1500 & 1.245\\\addlinespace[1.7pt]
Rest & 100 & -- & 1500 & 1500 & 1500 & 1.252\\\addlinespace[1.7pt]
\bottomrule\end{tabular}\end{table}
In the reconstructed trials at 60 rad/s, the 95th percentile of endpoint error at 1.5 s was 2.646 mm, but 268 of the 420 windows had already crossed 3 mm. For a task that must keep the hand away from a cup throughout the approach, use those first crossings to set the release deadline.\par
\Needspace{6\baselineskip}\subsection{Reflexive predictability under perturbation}
The earlier torque fit gave a growth rate $L$ of 17.4 per second, mismatch of 48 mm per second and $R^2=0.98$. The fitted asymptotes at settings 10, 15, 25, 40, 60 and 90 were 50, 25, 10.4, 3.9, 1.9 and 0.81 mm [Sim0]. These coefficients describe the chosen fit interval. The reconstructed torque-only endpoint error differed by nearly twentyfold. At large errors, joint angle periodicity and finite arm length constrain the endpoint displacement that such a fit can predict.\par
\begin{figure}[!htb]\centering\includegraphics[width=0.965\linewidth]{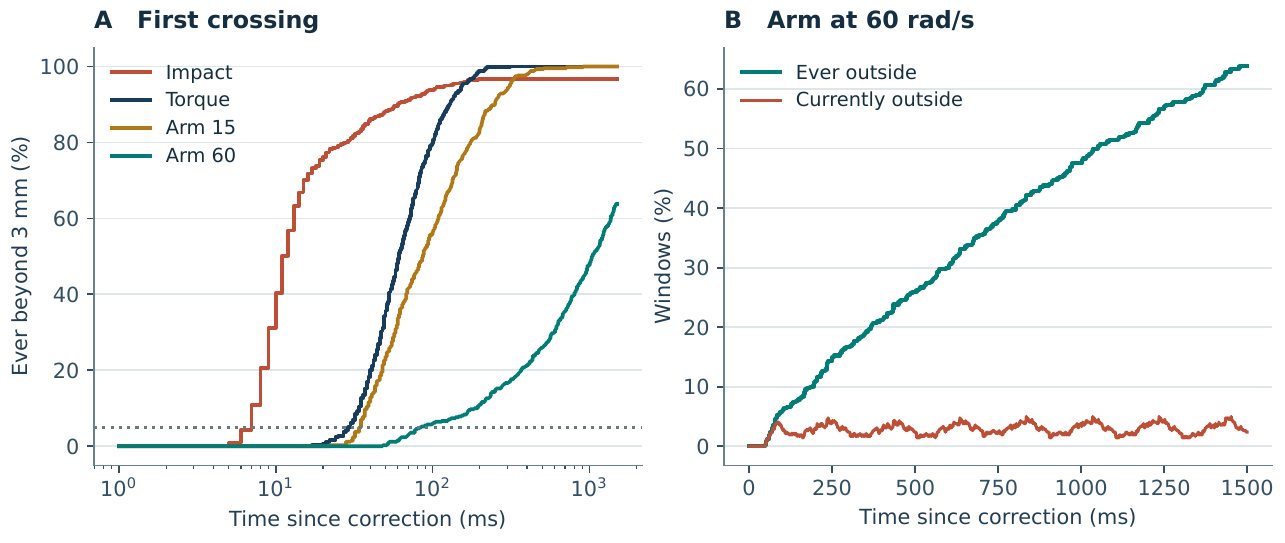}\caption{Reconstructed first crossings at 3 mm and the distinction between endpoint and path risk [Sim1]. The steps refer to correlated windows.}\end{figure}
\Needspace{6\baselineskip}\subsection{Placement using held-out risk}
Of 600 impact windows, 26 had crossed by 6 ms and 65 by 7 ms. For the arm at 15 rad/s, none of the 420 windows had crossed by 21 ms and 41 had crossed by 37 ms. The earlier crossings in the impact trials support using shorter deadlines at contact. These counts compare placement in the simulated regimes, with several windows sharing each drop and contact time identified after the run.\par
For a fixed gate and a preselected deadline, count violations by the end of the actual segment among accepted actions and report acceptance among all requests. Rarely acting can make conditional risk look favorable. If gate selection and testing share data, the result is optimistic. When a task contains many releases, allocate risk across them or measure the maximum over a full episode.\par
\Needspace{6\baselineskip}\subsection{Continuous correction}
Run the arm for 6.6 s at 15 rad/s. Apply an 80 ms downward push of 25 N starting at 3 s. Reconstruct the torque on the nominal path and inject it only on the disturbed side. For a 30 Hz observation arriving late, reset the twin at source time, then replay the known commands. The new regional delay is 23 ms, rounded up from the reported 22.5 ms. The local delay is 2 ms.\par
\begin{table}[!htb]\small\centering\setlength{\tabcolsep}{4pt}\renewcommand{\arraystretch}{1.18}\caption{Continuous correction. Entries are RMS / peak in mm and percentage of time within 3 mm. Sim1 averages trial statistics, with the worst peak separately.}\vspace{4pt}\begin{tabular}{@{}>{\RaggedRight\arraybackslash}p{\dimexpr 0.2400\linewidth-5.76pt\relax}>{\RaggedRight\arraybackslash}p{\dimexpr 0.2500\linewidth-6.00pt\relax}>{\RaggedRight\arraybackslash}p{\dimexpr 0.2400\linewidth-5.76pt\relax}>{\RaggedRight\arraybackslash}p{\dimexpr 0.2700\linewidth-6.48pt\relax}@{}}\toprule
\bfseries Method & \bfseries Sim0 & \bfseries Sim1 & \bfseries Worst peak, Sim1\\\midrule
No correction & 19.5 / 66.7 / 6.8\% & 14.72 / 66.51 / 20.54\% & 82.01\\\addlinespace[1.7pt]
Regional & 2.3 / 23.8 / 87.3\% & 2.52 / 27.58 / 88.21\% & 38.99\\\addlinespace[1.7pt]
Site & 0.92 / 10.2 / 99.2\% & 1.06 / 13.22 / 98.60\% & 19.64\\\addlinespace[1.7pt]
\bottomrule\end{tabular}\end{table}
\begin{figure}[!htb]\centering\includegraphics[width=0.965\linewidth]{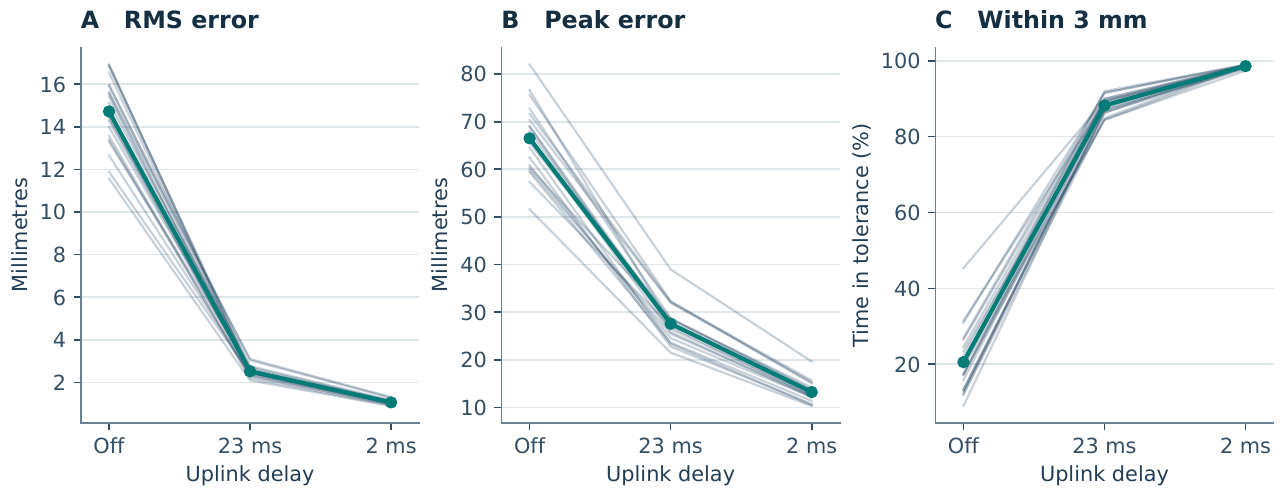}\caption{Each line links the same simulated arm in three correction modes [Sim1]. Time in tolerance is distinct from placing an object.}\end{figure}
\Needspace{6\baselineskip}\subsection{Bidirectional binding and delay}
The earlier trials compared a disturbance and a rigid obstruction at 1 ms. The obstruction was 60 mm above the lowest point of the intended path. The reconstruction uses a disturbed free arm. The tables give body-to-twin endpoint disagreement and body-to-reference tracking error as RMS distances in millimetres. For the three-link arm, the measurement covers the last 5.6 s.\par
\begin{table}[!htb]\small\centering\setlength{\tabcolsep}{4pt}\renewcommand{\arraystretch}{1.18}\caption{Coupling ablation at 25 rad/s and 1 ms. Values are agreement / tracking error.}\vspace{4pt}\begin{tabular}{@{}>{\RaggedRight\arraybackslash}p{\dimexpr 0.2800\linewidth-6.72pt\relax}>{\RaggedRight\arraybackslash}p{\dimexpr 0.2300\linewidth-5.52pt\relax}>{\RaggedRight\arraybackslash}p{\dimexpr 0.2400\linewidth-5.76pt\relax}>{\RaggedRight\arraybackslash}p{\dimexpr 0.2500\linewidth-6.00pt\relax}@{}}\toprule
\bfseries Direction & \bfseries Sim0 push & \bfseries Sim0 obstacle & \bfseries Sim1 push\\\midrule
Neither & 9.5 / 9.4 & 97.4 / 97.3 & 8.73 / 8.71\\\addlinespace[1.7pt]
Twin to body & 4.8 / 4.7 & 87.7 / 87.6 & 4.64 / 4.63\\\addlinespace[1.7pt]
Body to twin & 4.9 / 10.0 & 51.0 / 97.0 & 5.06 / 8.71\\\addlinespace[1.7pt]
Both, raw & 3.0 / 6.5 & 48.7 / 92.2 & 3.27 / 5.66\\\addlinespace[1.7pt]
\bottomrule\end{tabular}\end{table}
\begin{table}[!htb]\fontsize{9.5}{11.4}\selectfont\centering\setlength{\tabcolsep}{4pt}\renewcommand{\arraystretch}{1.18}\caption{Delay in ms versus RMS disagreement / tracking in mm. Upper six rows [Sim0], D denotes reported divergence. Lower four [Sim1]. Coupling scale in rad/s.}\vspace{4pt}\begin{tabular}{@{}>{\RaggedRight\arraybackslash}p{\dimexpr 0.1820\linewidth-8.74pt\relax}>{\RaggedRight\arraybackslash}p{\dimexpr 0.0580\linewidth-2.78pt\relax}>{\RaggedRight\arraybackslash}p{\dimexpr 0.1490\linewidth-7.15pt\relax}>{\RaggedRight\arraybackslash}p{\dimexpr 0.1490\linewidth-7.15pt\relax}>{\RaggedRight\arraybackslash}p{\dimexpr 0.1490\linewidth-7.15pt\relax}>{\RaggedRight\arraybackslash}p{\dimexpr 0.1490\linewidth-7.15pt\relax}>{\RaggedRight\arraybackslash}p{\dimexpr 0.1640\linewidth-7.87pt\relax}@{}}\toprule
\bfseries Coupling & \bfseries K & \bfseries 1 & \bfseries 3 & \bfseries 10 & \bfseries 22 & \bfseries 45\\\midrule
Follower & 25 & 8.8/18.5 & 11.2/26.0 & 19.3/52.4 & 34.6/98.9 & 60.9/175.5\\\addlinespace[1.7pt]
Shared & 25 & 3.0/6.4 & 3.1/8.1 & 3.1/16.7 & 3.2/32.0 & 3.8/62.5\\\addlinespace[1.7pt]
Aligned & 25 & 3.1/6.0 & 7.0/70.8 & D & D & D\\\addlinespace[1.7pt]
Follower & 60 & 2.3/22.4 & 4.8/55.2 & 12.7/151.8 & 20.7/247.2 & 27.2/315.2\\\addlinespace[1.7pt]
Shared & 60 & 0.73/9.3 & 0.84/25.0 & 0.89/75.4 & 1.04/145.6 & 2.05/227.2\\\addlinespace[1.7pt]
Aligned & 60 & D & D & D & D & D\\\addlinespace[1.7pt]
raw & 25 & 3.27/5.66 & 3.28/6.2 & 3.32/12.3 & 3.43/25.7 & 3.76/51.4\\\addlinespace[1.7pt]
resid & 25 & 3.27/5.74 & 3.28/5.69 & 3.33/5.52 & 3.43/5.27 & 3.78/4.94\\\addlinespace[1.7pt]
raw & 60 & 1.01/7.47 & 1.01/19.8 & 1.02/63.6 & 1.10/126 & 2.02/202\\\addlinespace[1.7pt]
resid & 60 & 1.01/4.38 & 1.01/4.14 & 1.03/3.53 & 1.11/2.98 & 2.04/2.69\\\addlinespace[1.7pt]
\bottomrule\end{tabular}\end{table}
Residual coupling subtracts the reference at each sample's time before computing feedback, which requires a common reference clock. The earlier delayed-error feedback used the delayed difference between the two states. At 45 ms with coupling set to 60, raw-state feedback gave about 2 mm of replica disagreement and about 202 mm RMS tracking error. Subtracting the nominal motion reduced RMS tracking error to 2.69 mm in the same smooth condition.\par
\begin{figure}[!htb]\centering\includegraphics[width=0.965\linewidth]{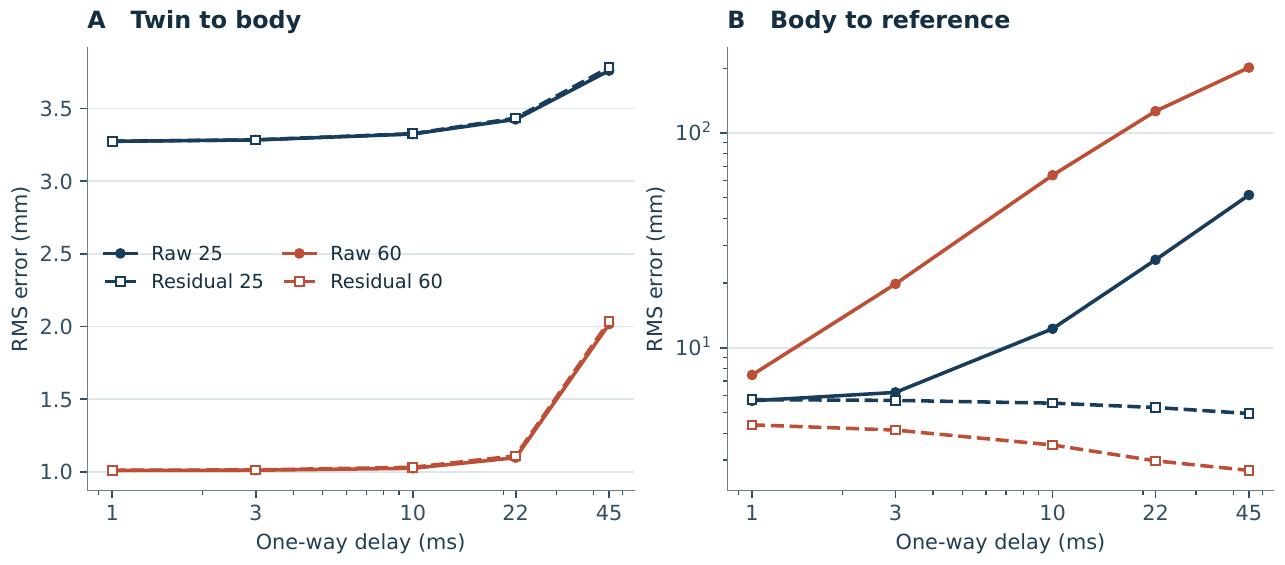}\caption{Three-link simulations with raw or reference-corrected coupling. The speed of agreement does not determine tracking accuracy.}\end{figure}
\Needspace{5\baselineskip}\par\smallskip\noindent\textbf{A two-link control experiment}\par\nobreak
We isolate the timing mechanism with a planar arm of lengths 0.30 and 0.25 m. Each replica is a double integrator per joint after ideal inverse dynamics cancellation. There is no actuator saturation, contact model, sensor noise or random input. Both replicas know the trajectory $r(t)=(0.45\sin(\pi t),0.95+0.32\cos(\pi t))$ in radians. With seconds as the time unit, the update law is\par\nopagebreak[4]
\begin{equation}\ddot q_i=\ddot r+\omega^2(r-q_i)+2\zeta\omega(\dot r-\dot q_i)+g_i(\kappa^2 C_i+2\zeta\kappa\dot C_i)+w_i .\end{equation}
Set $\omega=16$, $\kappa=18$ rad/s and $\zeta=0.8$. For raw coupling $C_i=q_j(t-\tau)-q_i(t)$. For residual coupling add $r(t)-r(t-\hat\tau)$ and the corresponding velocity correction. Here $\hat\tau$ denotes the assumed age, equal to $\tau$ unless varied. Masks $(g_b,g_t)$ are $(0,0)$ for uncoupled, $(0,1)$ for body to twin, $(1,0)$ for twin to body, and $(1,1)$ for both. Both unidirectional variants use raw state.\par
The body receives an acceleration disturbance $(10,-6)$ rad/s$^{2}$ on $[3,3.08)$ s in the pulse condition. The other condition has no disturbance. Initial histories follow the reference exactly. We integrate by explicit Euler for 8 s and score the last 6 s, excluding the right endpoint. Delays are 0, 1, 3, 10, 22 and 45 ms. Five modes, six delays, two pulse conditions and two steps (0.50 and 0.25 ms) yield 120 deterministic runs. These are sensitivity cases, not independent statistical replicates.\par
Let $P(q)$ be planar forward kinematics, with link two oriented at $q_1+q_2$. We measure disagreement as the RMS distance between $P(q_b)$ and $P(q_t)$, and tracking error as the RMS distance from the body endpoint to the reference $P(r)$.\par
At 45 ms the raw bidirectional controller reduces disagreement relative to the uncoupled case while increasing tracking error from 1.043 to 29.296 mm. The residual controller produces almost the same disagreement but only 0.543 mm tracking error. In the undisturbed raw case the replicas agree exactly while tracking error remains 29.139 mm. Symmetry removes differential error and leaves common error intact.\par
In 12 additional runs we fix the physical delay at 45 ms and vary the assumed age from 0 to 65 ms. An assumed 35 ms raises tracking RMS to 6.653 mm, and 55 ms raises it to 6.349 mm. Synchronization RMS stays between 0.3335 and 0.3337 mm to four decimals across the sweep. Over the 60 paired step refinements, maximum absolute changes were below 0.002 mm for synchronization RMS, 0.022 mm for tracking RMS and 0.031 mm for tracking peak. A refinement check cannot exclude model bias.\par
In the zero-delay pulse condition, coupling from the twin to the body alone gave 0.460 mm tracking error, below the 0.661 mm for raw bidirectional coupling. The residual method in this experiment used a smooth reference known ahead of time. If contact changes the reference, the residual must be recomputed on the updated trajectory clock.\par
\Needspace{6\baselineskip}\subsection{Scope of the simulation results}
The reconstruction retains the difference between timely and stale estimates. The torque-only endpoint errors differ by nearly twentyfold, so the fitted coefficients apply to their respective models. The reconstruction specifies the ranges of inertia, reference amplitude, integration method and friction settings so the calculation can be repeated on the same model.\par
\Needspace{6\baselineskip}\subsection{Human--AI control handoff}
A teacher and an AI apprentice can take turns operating the same robot avatar in HARIX Cloud Brain while the task is in progress. The apprentice can ask for help when its skill no longer fits the scene. The teacher can also take over on seeing a change the apprentice missed. They share a task record that carries the current goal, the latest observations with their timestamps and the status of actions already sent to the robot.\par
Suppose the tray shifts as the apprentice is about to release a cup. On receiving an authorized takeover request, the RCU advances the control epoch, the number it uses to identify requests from the current player. It keeps dispatched actions in the task record and marks unconfirmed effects as pending. A single frame cannot show whether release was still a proposal or had already been dispatched. The cup might even be on the tray if release succeeded and the acknowledgment was lost. The RCU must resolve pending effects before accepting a new motion request. A fresh measurement of the gripper load or the support under the cup can show what is holding it. During the transfer, the Body OS on the CCU continues local grip control and protection. Appendix B.2 describes how the RCU records and verifies an action's physical effect.\par
If the cup is still in the gripper, the teacher can wait for the tray to settle and move the cup over the new placement point by operating the twin. The teacher submits the motion through the shared Player API. The RCU checks the request against current observations and maps it to a short motion reference for the CCU to execute within local limits. Joint and contact measurements from the body update the twin so the next player can see where the cup actually ended up.\par
The teacher can then return control to the apprentice for the release. The RCU advances the epoch again and checks the release against the updated scene. The task record captures what prompted the intervention, what the apprentice could observe at the time, how the teacher corrected the placement and what the robot actually did. The correction and its measured outcome can be replayed to train the apprentice to pick a new placement point when the tray shifts.\par
\Needspace{6\baselineskip}\subsection{Digital imagination in a measured scene}
The task is to push a part into a receiving zone with one force pulse. Too much force sends the part beyond the allowed travel. We test whether a fresh observation improves force selection, whether the apprentice can learn to correct the resistance estimate and whether numerical rehearsal improves on an analytical method with the same physical information. One simulator supplies observations and scores the result. The apprentice chooses actions using a second, biased model [Sim1].\par
A 1 kg slider starts at rest. A pulse lasts 80 ms. Each of 33 candidate forces from 7 to 23 N in 0.5 N steps gets its own 1.2 s future. From the candidates predicted to stop within 390 mm we choose the one ending nearest the measured target. In the scoring world, completion requires a final speed below 10 mm/s, absolute error at most 15 mm and travel never exceeding 400 mm. The engine can discard 32 futures. It can issue one pulse.\par
The measured resistance is biased by context. In 320 independent training scenes a one-step reinforcement learner explores five corrections for each of four contexts using (14). It receives a completion reward, a distance penalty capped at one and a unit penalty for overtravel. It never observes the true resistance. Freezing the best mean correction gives 0.75, 0.875, 1.125 and 1.25. We then replay the same 200 new scenes for each policy. In a stress test we reverse the association of context with sensor bias, keeping the loads, targets and noise draws fixed.\par
\begin{table}[!htb]\small\centering\setlength{\tabcolsep}{4pt}\renewcommand{\arraystretch}{1.18}\caption*{Panel 11B. First-pulse completions out of 200. Last column counts travel violations after the shift. A dash denotes an untested cell.}\vspace{4pt}\begin{tabular}{@{}>{\RaggedRight\arraybackslash}p{\dimexpr 0.4900\linewidth-11.76pt\relax}>{\RaggedRight\arraybackslash}p{\dimexpr 0.1700\linewidth-4.08pt\relax}>{\RaggedRight\arraybackslash}p{\dimexpr 0.1700\linewidth-4.08pt\relax}>{\RaggedRight\arraybackslash}p{\dimexpr 0.1700\linewidth-4.08pt\relax}@{}}\toprule
\bfseries Decision rule & \bfseries Original & \bfseries Reversed & \bfseries Violations\\\midrule
Fixed target and resistance & 26 & 26 & 10\\\addlinespace[1.7pt]
New target, nominal resistance & 30 & 30 & 14\\\addlinespace[1.7pt]
New target, uncorrected proxy & 2 & 1 & 15\\\addlinespace[1.7pt]
Calibrated, inviscid inverse & 75 & 0 & 34\\\addlinespace[1.7pt]
Calibrated, 33 simulated futures & 184 & 0 & 40\\\addlinespace[1.7pt]
Calibrated, analytic grid with drag & 184 & -- & --\\\addlinespace[1.7pt]
\bottomrule\end{tabular}\end{table}
Compared with the inviscid proposal, damping-aware rehearsal succeeds in 111 cases where that proposal failed and fails in two cases where it succeeded. The paired gain is 54.5 percentage points (stratified bootstrap interval 47.5 to 61.5, conditional on this training run). The analytical solver that includes viscous drag chooses the same pulse as rehearsal in all 200 cases. Accounting for drag explains the gain for this set of cases.\par
After the association between context and sensor bias was reversed, every selected branch passed the simulated travel check, but 40 exceeded 400 mm in the scoring model. A supervisor using the same biased estimate could approve those actions as well. If this drift is detected, suspend the skill and obtain an independent measurement.\par
On one shared host, the median, 95th percentile and maximum elapsed times for selection were 39.53, 45.42 and 75.93 ms in 400 serial calls. With four workers on the 200 nominal scenes, the corresponding times were 13.37, 15.44 and 19.65 ms, with identical choices. At 10 Hz, the cloud decision period is 100 ms. Subtracting the four-worker 95th percentile of 15.44 ms and an estimated 7 ms of other work leaves 77.56 ms in that period. Computation alone exceeds the 3.33 ms contact budget, so contact feedback belongs on the robot.\par
\Needspace{6\baselineskip}\subsection{When the third attempt matters}
We add a simulated reset fixture. After a miss it can restore rest at the origin without changing the load, provided that the slider has stopped inside the travel limit. Otherwise the experiment terminates. If the last endpoint measurement is $x_i+\nu_i$, update the planning target by $y'_{i+1}=y'_i+\hat y-(x_i+\nu_i)$, starting with $y'_1=\hat y$. The scoring target stays fixed. This is feedback within a task. The trained table remains frozen.\par
\begin{table}[!htb]\small\centering\setlength{\tabcolsep}{4pt}\renewcommand{\arraystretch}{1.18}\caption*{Panel 11C. Same 200 nominal tasks, at most three executions per task [Sim1].}\vspace{4pt}\begin{tabular}{@{}>{\RaggedRight\arraybackslash}p{\dimexpr 0.1700\linewidth-5.44pt\relax}>{\RaggedRight\arraybackslash}p{\dimexpr 0.1900\linewidth-6.08pt\relax}>{\RaggedRight\arraybackslash}p{\dimexpr 0.2100\linewidth-6.72pt\relax}>{\RaggedRight\arraybackslash}p{\dimexpr 0.2000\linewidth-6.40pt\relax}>{\RaggedRight\arraybackslash}p{\dimexpr 0.2300\linewidth-7.36pt\relax}@{}}\toprule
\bfseries Attempt & \bfseries Reached & \bfseries New successes & \bfseries Conditional & \bfseries Cumulative\\\midrule
First & 200 & 184 & 92\% & 92\% \\\addlinespace[1.7pt]
Second & 16 & 14 & 87.5\% & 99\%\\\addlinespace[1.7pt]
Third & 2 & 2 & 2 of 2 & 200 of 200\\\addlinespace[1.7pt]
\bottomrule\end{tabular}\end{table}
In scene 75, indexed from zero, the target was 291.95 mm. The first push of 17.5 N stopped 15.98 mm short. Increasing the force to 18.5 N overshot by 18.41 mm. These two outcomes bracketed the target, so the third attempt used 18 N and overshot by only 0.98 mm. With the same deterministic reset, repeating the first force would give the same stopping position.\par
There were 218 executions, or 1.09 per request. An exhaustive sweep found at least one feasible action in every scene, and no trial aborted. The third round covers the two cases left after the first two rounds, so their successes count toward cumulative completion in the same cohort. Before the first physical attempt, the system must check whether recovery is possible if the action has an irreversible effect such as breaking a cup.\par
\Needspace{6\baselineskip}\subsection{What must be refreshed before acting?}
Revisit the 200 cases as paired replays. Between rehearsal and authorization, the receiving zone moves by 30 mm and resistance changes by 0.30 N. Cross the signs in four equal groups. We reconstruct the earlier readings by subtracting the signed changes from the target and from the resistance before applying the context bias. Noise is shared across versions. All policies are scored against precisely the original final scenes. This isolates an update decision without testing a network.\par
\begin{table}[!htb]\small\centering\setlength{\tabcolsep}{4pt}\renewcommand{\arraystretch}{1.18}\caption*{Panel 11D. Goal and drag updates [Sim1]. Columns two and three count successes by direction of change. Last column counts changes of pulse relative to the stale choice.}\vspace{4pt}\begin{tabular}{@{}>{\RaggedRight\arraybackslash}p{\dimexpr 0.3600\linewidth-11.52pt\relax}>{\RaggedRight\arraybackslash}p{\dimexpr 0.1400\linewidth-4.48pt\relax}>{\RaggedRight\arraybackslash}p{\dimexpr 0.1400\linewidth-4.48pt\relax}>{\RaggedRight\arraybackslash}p{\dimexpr 0.1700\linewidth-5.44pt\relax}>{\RaggedRight\arraybackslash}p{\dimexpr 0.1900\linewidth-6.08pt\relax}@{}}\toprule
\bfseries Update accepted & \bfseries Same sign & \bfseries Opposite & \bfseries Total & \bfseries Reselected\\\midrule
Neither & 0/100 & 73/100 & 73/200 & 0\\\addlinespace[1.7pt]
Goal only, rescore & 2/100 & 0/100 & 2/200 & 200\\\addlinespace[1.7pt]
Drag only, simulate & 6/100 & 3/100 & 9/200 & 200\\\addlinespace[1.7pt]
Both, simulate and rescore & 89/100 & 95/100 & 184/200 & 145\\\addlinespace[1.7pt]
\bottomrule\end{tabular}\end{table}
When the target moves farther away and resistance falls, the effect of the longer travel on required force can cancel the effect of lower resistance. All 73 successes under the stale plan occurred when the two effects acted in opposite directions. Refreshing one input leaves the other stale and can undo that cancellation. Refreshing both recovered 112 failures of the stale plan and lost one previous success.\par
The world server should record which data versions each trajectory and score use. A change in target alone can allow the same trajectory to be scored again. A measured change in resistance requires recomputing the trajectory. If the target and resistance cannot be reconciled before the deadline, the RCU can request a new observation or defer the push.\par
\FloatBarrier\Needspace{7\baselineskip}\section{A decade of practice}
Radio access networks use the link's delay budget to decide which functions can run centrally [\hyperlink{0ref16}{16}]. A cloud robot makes the placement decision using the time available before a physical consequence. For example, when the network is congested, the onboard controller holding a cup continues to support the load using local feedback.\par
In August 2016 at CCF-GAIR in Shenzhen, Huang described the body as an avatar connected to cloud cognition by a mobile network. The same talk proposed combining human assistance with machine learning and gathering data during operation [\hyperlink{0ref131}{131}]. These two ideas belong together. Once a person corrects the robot through the same representation the agent uses, the correction can become a labeled example of a decision the agent missed. The 2016 proposal left open which representation to share and which loop could tolerate delay.\par
In his June 2017 ICRA presentation, Huang described a cloud brain, the network connecting the robot to the cloud, human assistance and robot control units [\hyperlink{0ref124}{124}]. A patent family with priority in December 2018 lists Huang among the inventors and describes operation using cloud inference, stored actions and human operators [\hyperlink{0ref125}{125}].\par
The February 2019 XR-1 announcement brought compliant actuators, visual feedback and the HARIX cloud platform together in one robot system [\hyperlink{0ref18}{18}]. A 2020 Nature interview about the Wuhan field hospital described how robots and staff divided the work on site [\hyperlink{0ref20}{20}].\par
At the 2022 HARIX (Human Augmented Robotics Intelligence with eXtreme reality) developer conference, the team described HARIX OS, a digital world mapped to a site, and parallel worlds for training. The conference record pictured robots as game characters [\hyperlink{0ref22}{22}]. In our architecture, observations update the live branch, and separate branches can be rehearsed and discarded. A successful rehearsal can support a request to grasp. After execution, the load measurement confirms the physical result.\par
In 2023 the team demonstrated the bipedal XR4 and described its integration with RobotGPT [\hyperlink{0ref126}{126}]. A conference account published in January 2024 records Huang's late-2023 discussion of a standard cloud-network-body architecture for humanoids [\hyperlink{0ref130}{130}]. The July 2024 announcement proposed fleet learning [\hyperlink{0ref127}{127}]. Sharing a skill across a fleet requires a record of the robot model, joint configuration and model version used to generate its trajectories.\par
\begin{table}[!htb]\fontsize{9.5}{11.4}\selectfont\centering\setlength{\tabcolsep}{4pt}\renewcommand{\arraystretch}{1.18}\caption{Evolution of the design. Talks, product announcements, field accounts and internal notes serve different purposes.}\vspace{4pt}\begin{tabular}{@{}>{\RaggedRight\arraybackslash}p{\dimexpr 0.1500\linewidth-2.40pt\relax}>{\RaggedRight\arraybackslash}p{\dimexpr 0.4000\linewidth-6.40pt\relax}>{\RaggedRight\arraybackslash}p{\dimexpr 0.4500\linewidth-7.20pt\relax}@{}}\toprule
\bfseries Period & \bfseries Record & \bfseries Question carried forward\\\midrule
2009--11 & C-RAN research and white paper [16] & Where is the cut when transport has a deadline?\\\addlinespace[1.7pt]
2015--17 & CloudMinds, cloud brain, network and early RCU [17,124,131] & Which decisions must survive a disconnection?\\\addlinespace[1.7pt]
2019.02 & XR-1, compliant actuation and vision [18] & How should a remote goal meet local force control?\\\addlinespace[1.7pt]
2019.04 & XR toolkit, HARIX, fleet and human operation [19,33] & What can a developer or operator consistently address?\\\addlinespace[1.7pt]
2020.03 & Wuchang field hospital, shared maps [20,21] & How does the team keep an operating map current?\\\addlinespace[1.7pt]
2022--24 & HARIX World, XR4 and fleet learning [22,126,127,130] & Can teaching and execution use the same world?\\\addlinespace[1.7pt]
2025 & Multiplayer OS and two-level VLA shadow design [137,138] [I] & Can the agent test several actions alongside the live robot?\\\addlinespace[1.7pt]
2026 & NannyBot v8 and TRI-LOOP [23,24] [I] & How are branch selection, physical execution and learning separated?\\\addlinespace[1.7pt]
\bottomrule\end{tabular}\end{table}
Robot service at the Wuchang field hospital began on March 6 and paused four days later as cases declined [\hyperlink{0ref20}{20}]. The ward illustrates how a shared map can be updated. A nurse can mark where a cart should go, and the approaching robot updates its measured position on the same map.\par
A July 2025 design used HARIX OS in a persistent multiplayer world [\hyperlink{0ref137}{137}]. An August manuscript connected a UE5 twin to a two-level vision-language-action model to try alternate actions while the robot was operating [\hyperlink{0ref138}{138}]. The 2026 design places the client on the RCU and connects agents through Player Use. The team also reported a synchronization prototype on a wheeled robot [I].\par
A persistent world gives an incoming operator or replacement robot the same site and unfinished task. If its measurements exceed the age budget in Section 4, the system should update the relevant state before acting.\par
\FloatBarrier\Needspace{13\baselineskip}\section{The convergence of games and robotics}
\Needspace{6\baselineskip}\subsection{Shared game worlds for robotics}
A character is a named participant with state, permitted actions and a history. It may be a visitor, a software employee, a human apprentice in training or a physical service robot. In a hotel, all four can refer to one lift, one room and one outstanding delivery. The digital employee can reserve the lift. The robot at the doors can invalidate the assumption that the doors are open.\par
\Needspace{6\baselineskip}\subsection{Consequences for platforms and teaching}
Training, remote access and live operation can share the site's geometry, compute and world server. A teacher's correction can use the same record format as the apprentice's proposal, with the teacher identified as the source. For live operation, update object positions from measurements so the data used at action admission fits the age budget.\par
\Needspace{6\baselineskip}\subsection{Scenario analysis of server capacity}
Suppose a character takes $c_g=0.25$ ms per update (sensitivity range 0.1 to 0.5 ms). Allow 70\% of each period for that work. With $m$ cores, parallel fraction $p$ and update rate $f$, the ideal thread limit follows Amdahl [\hyperlink{0ref141}{141}]. A second limit counts the total processor seconds available when physics and game work share the machine.\par\nopagebreak[4]
\begin{equation}S_m=(1-p+p/m)^{-1},\quad N\le\min\left\{\left\lfloor\frac{0.7S_m}{fc_g}\right\rfloor,\left\lfloor\frac{m}{w+fc_g}\right\rfloor\right\}.\end{equation}
Use seconds in (26). The earlier model reported 26 and 45 microseconds per 2 ms MuJoCo step on one virtual CPU for G1 without and with hands [Sim0]. At 500 Hz with one 2 s rehearsal every 2 s, the G1 with hands consumes $w=0.045$ core per robot. This calculation assumes fully packed useful work. Networking, locks, memory traffic and bursts of concurrent rehearsal will reduce capacity.\par
\begin{table}[!htb]\fontsize{9.5}{11.4}\selectfont\centering\setlength{\tabcolsep}{4pt}\renewcommand{\arraystretch}{1.18}\caption{32 cores with 30 Hz world updates. Last columns model 100 robots with a 60 Hz cap and 4 ms fixed delay. Exceedances are historical 3 mm samples for torque / arm 15 [Sim0].}\vspace{4pt}\begin{tabular}{@{}>{\RaggedRight\arraybackslash}p{\dimexpr 0.1800\linewidth-7.20pt\relax}>{\RaggedRight\arraybackslash}p{\dimexpr 0.1400\linewidth-5.60pt\relax}>{\RaggedRight\arraybackslash}p{\dimexpr 0.1500\linewidth-6.00pt\relax}>{\RaggedRight\arraybackslash}p{\dimexpr 0.1500\linewidth-6.00pt\relax}>{\RaggedRight\arraybackslash}p{\dimexpr 0.1700\linewidth-6.80pt\relax}>{\RaggedRight\arraybackslash}p{\dimexpr 0.2100\linewidth-8.40pt\relax}@{}}\toprule
\bfseries Parallel p & \bfseries Speedup & \bfseries Thread & \bfseries Shared & \bfseries Hz / ms & \bfseries Exceedance\\\midrule
0 & 1.000 & 93 & 93 & 28 / 40 & 7.1\% / 3.6\%\\\addlinespace[1.7pt]
0.80 & 4.444 & 414 & 414 & 60 / 21 & 0.2\% / 0\%\\\addlinespace[1.7pt]
0.90 & 7.805 & 728 & 609 & 60 / 21 & 0.2\% / 0\%\\\addlinespace[1.7pt]
0.95 & 12.549 & 1171 & 609 & 60 / 21 & 0.2\% / 0\%\\\addlinespace[1.7pt]
\bottomrule\end{tabular}\end{table}
On the 32-core shared host, the last row's thread-only ceiling is 1,171 characters. Counting physics work lowers it to 609. Improvements in game scheduling can increase the number of online characters. Contact control stays onboard because 464 of the 600 reconstructed impact windows crossed 3 mm by 21 ms. The earlier arm percentages in the last column count exceedances at a sampling time.\par
\begin{figure}[!htb]\centering\includegraphics[width=0.965\linewidth]{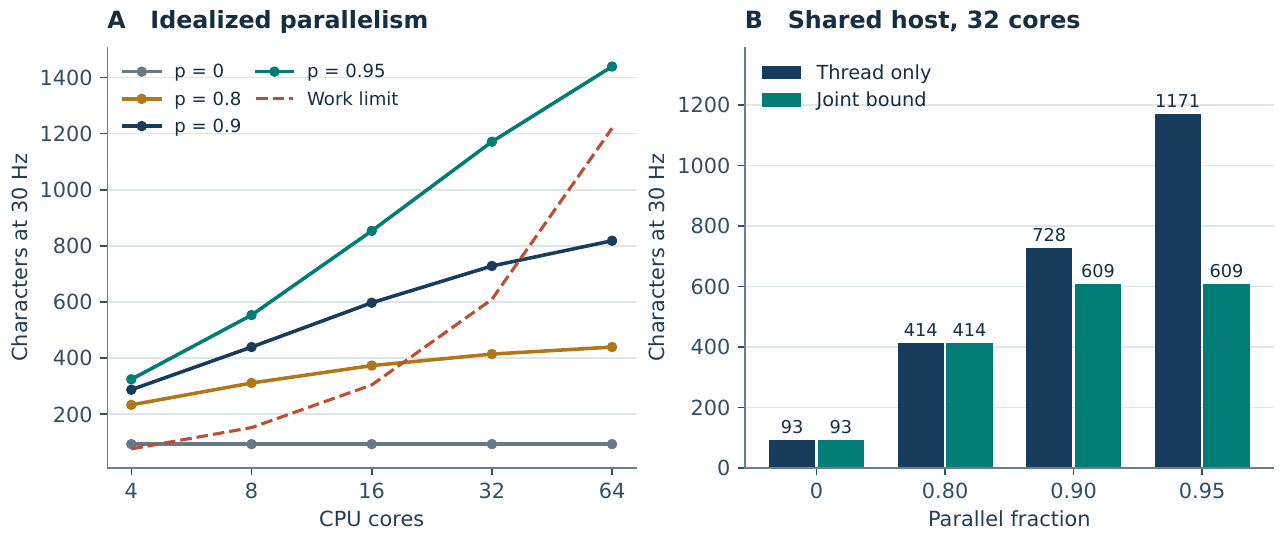}\caption{Ideal thread scaling and the joint work ceiling. At 32 cores an additional parallel thread cannot supply the missing processor time.}\end{figure}
\Needspace{12\baselineskip}\subsection{Embodied AI model levels and deployment}
Figure~\hyperlink{en-model-maturity}{13.4A} lists embodied AI model levels from L5 to L1 and shows where each model primarily runs in TRI-LOOP. The levels describe skill transfer and learning after deployment [\hyperlink{0ref145}{145}]. In Sections~7.1--7.3, L3, L2 and L1 label the control tiers occupied by the cloud brain, the RCU and the CCU.
\par
The proposed cloud--network--device architecture places L4 and L5 models in the cloud brain, which maintains the shared world model, plans tasks and trains models from fleet records. The network carries task intents and takeover requests to the robot and returns timestamped observations and execution results. On the robot, the RCU checks each request against fresh measurements. The Body OS on the CCU handles real-time motion, and independent protection can intervene locally.\par
To test L3 zero-shot transfer, evaluate the model on scenes held out of training before fine-tuning for those scenes. Test reuse on a different robot body separately. Simulation can supply training cases, and physical measurements can calibrate the simulation and verify outcomes.\par
When the teacher corrects the placement point in Section~11.8, the CCU sends measurements to the RCU for the task record. The cloud brain can use field records to train the next version, illustrating the data loop at L3. At L4 the model learns from new runs after deployment and must retain verified skills. Section~7.9 gives the checks for release and rollback.\par
\begin{figure}[!htb]
\centering
\begin{minipage}{0.985\linewidth}
\centering
\fontsize{9.5}{11.4}\selectfont
\setlength{\tabcolsep}{4.5pt}
\setlength{\fboxsep}{3pt}
\renewcommand{\arraystretch}{1.08}
\newcommand{\maturitylevel}[3]{%
  \colorbox{#1}{\parbox[t]{\dimexpr\linewidth-2\fboxsep\relax}{%
    \raggedright\textcolor{ink}{\textbf{#2}}\newline #3\strut}}}
\begin{tabular}{@{}>{\raggedright\arraybackslash}p{\dimexpr .183\linewidth-7.2pt\relax}
  >{\raggedright\arraybackslash}p{\dimexpr .221\linewidth-7.2pt\relax}
  >{\raggedright\arraybackslash}p{\dimexpr .174\linewidth-7.2pt\relax}
  >{\raggedright\arraybackslash}p{\dimexpr .211\linewidth-7.2pt\relax}
  >{\raggedright\arraybackslash}p{\dimexpr .211\linewidth-7.2pt\relax}@{}}
\textbf{Model level} & \textbf{Primary deployment} & \textbf{Model design} & \textbf{Generalization} & \textbf{Learning after deployment}\\
\midrule
\maturitylevel{orange!13!white}{L5}{Emergent intelligence} & \textbf{Cloud brain} & Learns physical regularities & Applies learned relations to unfamiliar tasks & Ongoing self-improvement (research goal)\\[2pt]
\maturitylevel{orange!13!white}{L4}{Adaptive intelligence} & \textbf{Cloud brain} & Incremental learning & Adapts to new conditions & Learns from new runs after deployment\\[2pt]
\maturitylevel{refink!11!white}{L3}{General intelligence} & Cloud brain and RCU & Unified or hierarchical end-to-end model & Zero-shot transfer across scenes. Cross-body tests. & Multisite field data feed training\\[2pt]
\maturitylevel{refink!11!white}{Early L3}{Entry to general intelligence} & Cloud brain and RCU & Initial unified model & Zero-shot transfer in some new scenes & Selected field runs feed training\\[2pt]
\maturitylevel{refink!11!white}{Late L2}{Transition to L3} & RCU with cloud support & Moving toward a unified model & In-domain transfer. Initial cross-body tests. & Fast adaptation on small datasets\\[2pt]
\maturitylevel{ink!8!white}{L2}{Scenario intelligence} & RCU and CCU & Learned action policy & Related tasks in one domain & Short fine-tuning on a small dataset\\[2pt]
\maturitylevel{ink!8!white}{L1}{Single-task intelligence} & Body OS on CCU & Task-specific model and rules & One task in a fixed scene & The deployed model stays fixed\\[2pt]
\bottomrule
\end{tabular}
\end{minipage}
\hypertarget{en-model-maturity}{}\caption*{Fig.~13.4A. Capability levels and proposed deployment of embodied AI models. Levels adapted from the industry-report excerpt [\hyperlink{0ref145}{145}].}
\end{figure}

\FloatBarrier\Needspace{13\baselineskip}\section{The Embodied Internet}
The \textit{White Paper on Deterministic Network Architecture for Cloud Robots}, jointly prepared by Purple Mountain Laboratories, Jiangsu Future Networks Group, Dataa Robotics (Jinan) and Shandong Mars Robotics, proposes a deterministic network between the cloud brain and the body [\hyperlink{0ref144}{144}, Sections~1.6 and 5--6]. Link A is a concrete use case. The HARIX Cloud Brain sends task intents to the RCU and receives observations and execution status. Section~4 derives the time from measurement to actuation permitted by the task tolerance. After accounting for sensing, computation and actuation, the remaining time is the transport budget. The network can reserve resources for these messages, set bounds on delay and jitter, and monitor each flow against those bounds. Fast motion control and independent protection close on the robot.\par
The same cloud--network--device split can support automated driving. Vehicles report their status over the network so a fleet center can dispatch them, suggest a detour or arrange for a qualified remote driver to take control where permitted. The vehicle handles time-critical sensing, steering and braking. If the link fails during automated operation, the vehicle carries out its local fallback.\par
NHTSA cites SAE Level~4 as performance of the entire dynamic driving task and its fallback within a defined operating domain, and Level~5 as performance without that domain restriction [\hyperlink{0ref146}{146}, note~52]. California's driverless deployment rules require a link that carries vehicle location and status and enables remote operations support as applicable. Manufacturers must describe how the vehicle copes with link degradation or loss. The rules distinguish remote assistance, such as providing route guidance, from remote driving, in which a person directly performs driving functions [\hyperlink{0ref147}{147}].\par
We call the next generation of the internet built around robot operations the \textit{Embodied Internet}. People, humanoid robots and digital humans work on shared tasks in the same online sites. For example, a digital human can assign a delivery to a humanoid robot that reports its progress from the site. If the route is blocked, a person can take over using the same task record. Human-facing applications such as browsing and communication continue as complementary services.\par
As the number of connected robots grows and fleets remain online for longer, Section~1.1 of the white paper projects that the overall scale of the internet could reach 10,000 times its current size [\hyperlink{0ref144}{144}]. Fleets continuously exchange observations, task intents and results during operation, making those exchanges a major source of demand for deterministic networking.\par
\FloatBarrier\Needspace{7\baselineskip}\section{Conclusion}
HARIX Cloud Brain gives the teacher and apprentice a shared digital-twin world. A player taking over can see the task goal, dispatched actions and measured results. The cloud pools compute for scenes, rehearsal and training, with fast feedback on the robot. The RCU checks a simulated trajectory against current observations and passes it to the CCU running the Body OS for admission. Measured outcomes close the task. Authorized demonstrations and failures can be used for training. The operator can trace action approvals, skill versions and execution results, and skill releases undergo verification and support rollback.\par
The delay example shows how fully synchronized copies can both lag the motion reference. In simulated transfers, modeling viscous drag let the first push account for differences between conditions. Unfinished tasks were recovered using endpoint feedback and reset.\par
\section*{Data, software and disclosures}
The ancillary archive contains seven experiment and audit scripts, the numerical outputs and a separate plotting script. It contains neither patient data nor robot logs. Earlier simulation summaries are included for comparison. We do not have their original trajectories. The authors are involved in the engineering program discussed here. Internal designs and manufacturer accounts provide context. Generative AI assisted drafting, translation, mathematical review and experimental programming. Responsibility for the work rests with its authors.\par
\section*{Acknowledgments}
We thank the engineering teams of CloudMinds and Dataa Robotics and the staff of the Wuchang field hospital in Wuhan. We also thank Hong Ding, Tim Luo, Manyun Zhang, Tom Zhang, Jenna Liu, Diana Cao, Sinclair Wang, Crystal Gao and Dong Chen for their support.\par
\clearpage\pdfbookmark[1]{Appendix A. Proofs and domains of validity}{app0399}\section*{Appendix A. Proofs and domains of validity}
\Needspace{5\baselineskip}\par\smallskip\noindent\textbf{A.1 Error propagation and tightness}\par\nobreak
Work on a common time interval before either trajectory leaves the stated domain. Put $\Delta=x-\hat x$. Add and subtract $\hat f(x,u)$ in $\dot\Delta$. For nonzero $\Delta$, taking the inner product with $\Delta/\|\Delta\|$ bounds the derivative of the norm by $\mu+L\|\Delta\|$. At zero, the upper right derivative of the norm is bounded by the norm of the right derivative, hence by $\mu$. For absolutely continuous paths the differential inequality almost everywhere suffices. Integrating after multiplication by $e^{-Lh}$ gives (2).\par
In one dimension take $\dot{\hat x}=L\hat x$, $\dot x=Lx+\mu$ and $\Delta(0)=e_0\ge0$. The comparison is exact. With $L=0$ the bound is $e_0+\mu h$. If both the initial error and forcing vanish, zero is invariant. When $K_R=0$ the test reduces directly to $b_R\le\delta_R$. A reset with Lipschitz constant $M$ and mismatch $\eta$ requires a new bound $E^+\le M E^-+\eta$. Unmatched event times require a separate hybrid analysis.\par
\Needspace{5\baselineskip}\par\smallskip\noindent\textbf{A.2 From an envelope to placement}\par\nobreak
For any $s\in[0,\ell]$, prediction age is at most $A^++s$. Since $B'(h)=LB(h)+\mu\ge0$, composition with the output bound gives (4). Solving at equality gives (3). A newly generated forecast still depends on its original observation. With at most $m$ missed periods, that observation can age by $(m+1)/f_s$ before the next valid sample. Substitution yields (5). If the denominator is nonpositive, no finite rate suffices for that worst-case budget. A constant trajectory with zero actual error shows why rejection by a loose envelope need not imply failure.\par
\Needspace{5\baselineskip}\par\smallskip\noindent\textbf{A.3 Contraction}\par\nobreak
Under the one-sided inequality the same decomposition gives $\frac12(d/dt)E^2\le-\lambda E^2+\mu E$. Divide away from zero and use A.1 at zero. Multiplying by $e^{\lambda h}$ and integrating proves (6). Write $r=\mu/\lambda$. When $e_0\le d_R<r$ the first boundary is $\lambda^{-1}\log[(r-e_0)/(r-d_R)]$. For $r\le d_R$ and admissible initial error there is no finite crossing within this model. The conclusion applies to the regulated subsystem only.\par
\Needspace{5\baselineskip}\par\smallskip\noindent\textbf{A.4 Finite-sample calibration}\par\nobreak
Rank the new score among all $n+1$ scores, adding independent continuous random tie breakers. Exchangeability puts mass $1/(n+1)$ at each rank. Strict exceedance of the original calibration threshold implies rank greater than $j$, with probability at most $(n+1-j)/(n+1)\le\alpha$ for $j\le n$. For $j=n+1$ exceedance is impossible. The result is marginal. Treating overlapping windows as exchangeable trials, searching many scores on the calibration set or shifting the sensor distribution may invalidate it.\par
\Needspace{5\baselineskip}\par\smallskip\noindent\textbf{A.5 Kinematic binding}\par\nobreak
Write $q(a)=q(0)+a\dot q(0)+\int_0^a(a-s)\ddot q(s)\,ds$. The norm of the last term is at most $\bar a a^2/2$. Subtract the measured extrapolation, apply the triangle inequality and integrate the forward Jacobian along the segment from the extrapolated to the actual coordinate. This yields (8). A mismatch in frames creates an additive term even at zero age. A wrapped joint must be lifted to a common chart first.\par
\Needspace{5\baselineskip}\par\smallskip\noindent\textbf{A.6 Two directions of correction}\par\nobreak
Equation (9) gives $\dot e=F(x_t)-F(x_b)-(k_b+k_t)e-w$. Its inner product with $e$ yields $\frac12(d/dt)\|e\|^2\le-\rho\|e\|^2+\mu\|e\|$. Replace the contraction rate in A.3 by $\rho$. At fixed total gain, the upper bound on disagreement is the same for every split. To evaluate task tracking, specify where the disturbance enters, which side can be corrected and how tracking error is measured.\par
\Needspace{5\baselineskip}\par\smallskip\noindent\textbf{A.7 Delay, common motion and tracking}\par\nobreak
Integrating $\dot r$ from $t-\tau$ to $t$ proves the follower bound. Substituting $x_i=z_i+r$ in (10) leaves the same forcing $k[r(t-\tau)-r(t)]$ on each side. Projection onto the sum and difference gives (11) and (12). The characteristic equations are $s+a+k=\pm k e^{-s\tau}$. Choose $\eta>0$ so small that $a+k-\eta>k e^{\eta\tau}$. By modulus comparison no root lies in $\Re s\ge-\eta$. For these constant-delay retarded equations this implies exponential stability [\hyperlink{0ref96}{96}].\par
For a ramp the forcing is $-kv\tau$, the balance condition is $ac=-kv\tau$ and the steady difference is zero. Exact residual transmission removes that forcing. With reference speed bounded by $V$, reconstruction from an estimated age leaves forcing bounded by $kV|\hat\tau-\tau|$. Direct feedback of the entire delayed error $\dot e=-g e(t-\tau)$ has a different characteristic equation, $s+g e^{-s\tau}=0$, with a purely imaginary root $s=ig$ at $g\tau=\pi/2$.\par
\Needspace{5\baselineskip}\par\smallskip\noindent\textbf{A.8 Exogenous delay and feedback}\par\nobreak
For a measurable delay $0\le d(t)\le D$, the range of $s-d(s)$ for $0\le s\le t$ is contained in $[-D,t]$. Apply the local input-to-state bound with the supremum on this larger interval. For essential suprema assume constant delay or a sampling map that preserves null sets under preimage. A bounded command history includes its prehistory. If the remote source closes a feedback path, this argument supplies only the inner estimate. For instance $\dot y=-y+v$ is stable for bounded external inputs, yet $v=2y$ gives an unstable interconnection.\par
\Needspace{5\baselineskip}\par\smallskip\noindent\textbf{A.9 Counting failure on a task graph}\par\nobreak
At a reached step, a missed failure has probability $(1-p)(1-r)$ and a detected failure that exhausts recovery has probability $(1-p)r\pi_B$. A teacher can resolve the detected, exhausted case with probability $c$, giving (18). Let $F_j$ mean that step $j$ is reached and an adverse event occurs. If the list is exhaustive, the task failure indicator is bounded by the sum of the $F_j$ indicators. Using $\Pr(F_j)=\Pr(I_j=1)\Pr(F_j\mid I_j=1)$ gives (19). Truncate negative bounds at zero. An unbounded random number of opportunities requires a summable exposure bound.\par
\Needspace{5\baselineskip}\par\smallskip\noindent\textbf{A.10 Independent attempts, dependence and stopping}\par\nobreak
Let $S_i$ mean no success through opportunity $i$, with $S_0$ certain. Define $p_i$ as the probability of authorization, execution and success within $S_{i-1}$. Multiplying $\Pr(S_i)=\Pr(S_{i-1})(1-p_i)$ gives (21). Once a risk set has zero probability, subsequent factors are immaterial. If $a_i$ is the fraction that attempt the action and $s_i$ is their success rate, use $p_i=a_i s_i$ to account for stopped cases.\par
With independent equal-probability resets and guaranteed eligibility, the tail sum for the count of attempts is (23). For the stalled mixture, condition first on membership. Its failure probability is $\pi_\infty+(1-\pi_\infty)(1-s)^k$, proving (20). More generally if the latent success chance is $P$ and attempts are conditionally independent, Jensen gives $\mathbb E[(1-P)^k]\ge(1-\mathbb E P)^k$ for integer $k\ge1$. Substitution of a fleet mean can overstate recovery even when each robot gets independent resets.\par
\Needspace{5\baselineskip}\par\smallskip\noindent\textbf{A.11 When an imagined improvement survives execution}\par\nobreak
On the common feasible set, insert and subtract the two predicted values. Optimality of the selected prediction makes the middle term nonpositive. The two remaining errors are bounded by $\epsilon$, proving (16). If search loses at most $\xi$ in predicted value, add $\xi$ to that bound. With individual error radii a sufficient switch test against incumbent $a_0$ is\par\nopagebreak[4]
\begin{equation}\widehat J(\hat a)-\epsilon_{\hat a}>\widehat J(a_0)+\epsilon_{a_0}.\end{equation}
Under matched uncertainty samples, accept the continuous outcome $Y$ when $Y\le d$. If $|Y-\hat Y|\le r$ outside a set of probability $\beta$, the acceptance decisions differ only there or where $|\hat Y-d|\le r$. Their success probabilities therefore differ by at most $\beta+\Pr(|\hat Y-d|\le r)$. Even a small error can change the decision for a predicted placement on the edge of the tray. Distribution shift in Section 11.9 changes the conditions for the error bound.\par
\clearpage\pdfbookmark[1]{Appendix B. Twin Sync Protocol and URDF Bond}{app0427}\section*{Appendix B. Twin Sync Protocol and URDF Bond}
Link A connects the cloud to the RCU. Link B connects the RCU to the Body OS through the CCU. The common message header carries schema and units, tenant, robot, task, attempt, parent attempt, source, ownership epoch, sequence, measurement time and clock uncertainty, expiry, model identifiers, payload digest and authentication as applicable. Missing identifiers must be resolved before acting. Rates are design targets [Pr]. Routine cloud task decisions are capped at 10 Hz. Human takeover and cancellation are handled on arrival.\par
Link B distinguishes task-level exchange from fast onboard synchronization. The white paper's I5 interface specifies 1--30 Hz for task-level intents and 1--10 Hz for body status summaries [\hyperlink{0ref144}{144}, Section~6.7, Table~6-7]. The reference design here uses 1--10 Hz in each direction for active task-level exchange, consistent with the L3 decision limit. Periodic intent frames retain the same intent ID and expiry until the decision changes. Time synchronization runs continuously and safety arbitration is event-driven. For the local RCU twin, the fast interface targets 500--1,000 Hz in each direction (a 1--2 ms period). The CCU checks each motion reference and issues the actuator commands.\par
\begin{table}[!htb]\fontsize{9.5}{11.4}\selectfont\centering\setlength{\tabcolsep}{4pt}\renewcommand{\arraystretch}{1.18}\caption*{Table B1a. Link A. Up means toward the cloud. Down means toward the RCU.}\vspace{4pt}\begin{tabular}{@{}>{\RaggedRight\arraybackslash}p{\dimexpr 0.3000\linewidth-4.80pt\relax}>{\RaggedRight\arraybackslash}p{\dimexpr 0.2000\linewidth-3.20pt\relax}>{\RaggedRight\arraybackslash}p{\dimexpr 0.5000\linewidth-8.00pt\relax}@{}}\toprule
\bfseries Message & \bfseries Path and rate & \bfseries Payload and decision\\\midrule
StateDelta & Up, 30 Hz or 1--5 Hz & PTP time, joint position, velocity and torque summaries, tracked poses, covariance and contact. Slow outside the attention volume.\\\addlinespace[1.7pt]
LatentState & Up, 30 Hz & Encoder version, compressed state, residual and surprise score.\\\addlinespace[1.7pt]
SceneUpdate / Keyframe & Up, event, at most 1 Hz & Permitted RGB-D and tactile excerpts for repair and provenance.\\\addlinespace[1.7pt]
Intent & Down, event & Player, intent and skill versions, arguments, measured guards, result predicate, deadline, budgets, idempotency key, nonce and signature.\\\addlinespace[1.7pt]
ExecStatus & Up, event and at least 1 Hz during work & Intent, attempt index, skill version, progress, ETA, terminal state, proof reference, failure code, recovery level and question.\\\addlinespace[1.7pt]
ExecDirective & Down, event & Current and new attempts, confirm, revise, cancel, retry, escalate or answer, diagnosis, level, issuer, validity and signature.\\\addlinespace[1.7pt]
Ack / Reject & Up, event & Receipt or refusal with intent, status and cause. Never infer a physical result.\\\addlinespace[1.7pt]
Escalate / Swap & Both, event & Requested player, snapshot, pending effect and new epoch.\\\addlinespace[1.7pt]
\bottomrule\end{tabular}\end{table}
\begin{table}[!htb]\fontsize{9.5}{11.4}\selectfont\centering\setlength{\tabcolsep}{4pt}\renewcommand{\arraystretch}{1.18}\caption*{Table B1b. Link B task messages, onboard synchronization and diagnostics.}\vspace{4pt}\begin{tabular}{@{}>{\RaggedRight\arraybackslash}p{\dimexpr 0.3000\linewidth-4.80pt\relax}>{\RaggedRight\arraybackslash}p{\dimexpr 0.2000\linewidth-3.20pt\relax}>{\RaggedRight\arraybackslash}p{\dimexpr 0.5000\linewidth-8.00pt\relax}@{}}\toprule
\bfseries Message & \bfseries Path and rate & \bfseries Payload and decision\\\midrule
Intent (task level) & RCU to CCU (B), 1--10 Hz & Active task, goals, constraints and current scene context.\\\addlinespace[1.7pt]
ExecStatus (summary) & CCU to RCU (B), 1--10 Hz & Pose summary, task progress, battery and health.\\\addlinespace[1.7pt]
TrajectorySegment & RCU to CCU (B), 500--1,000 Hz & URDF hash, timed reference positions and velocities, optional feedforward torque and coupling parameters. The CCU checks local limits.\\\addlinespace[1.7pt]
JointState & CCU to RCU (B), 500--1,000 Hz & Measured positions, velocities, torques, contact events and protection state.\\\addlinespace[1.7pt]
SceneObs & B to RCU, 30--60 Hz & Local encoded state, tracked objects and people in the attention volume.\\\addlinespace[1.7pt]
LinkHealth & A/B both, 10 Hz & Round trip, losses, cycle jitter, clock offset and binding error.\\\addlinespace[1.7pt]
SkillPackage & A/B to body on release & Signed package and hash, model and runtime ranges, preconditions, predicates, evidence, canary scope and rollback pointer.\\\addlinespace[1.7pt]
ValidationEvidence & A, verifier to cloud or RCU & Per candidate, frozen split, hash, gains, regression, forgetting, transfer, safety, verdict and verifier signature.\\\addlinespace[1.7pt]
RollbackDirective & A/B to body, event & Scope, installed and target hashes, cause, window, signature and audit record.\\\addlinespace[1.7pt]
\bottomrule\end{tabular}\end{table}
\Needspace{5\baselineskip}\par\smallskip\noindent\textbf{B.2 Delivery, action and proof}\par\nobreak
Player Use maps an authorized tool request to Intent or ExecDirective on link A. The RCU holds the credentials for downward dispatch on B. It registers an identifier for the physical effect before dispatch over link B. A replay with the same key and payload retrieves the recorded status. A different payload under the same key is a conflict. A handoff advances the control epoch, invalidates earlier requests and retains pending effects. Before accepting a new proposal, the RCU reconciles those effects, refreshes preconditions and checks the remaining budget.\par
A failure between release and recording can leave the cup on the tray after the connection returns. Keep the action marked as unresolved until physical evidence or a human inspection establishes the outcome. The terminal states are verified success, safely retryable failure, escalation required, irreversible stop and timeout. An approved retry gets a new attempt ID linked to the previous attempt.\par
\Needspace{5\baselineskip}\par\smallskip\noindent\textbf{B.3 Executable finite check}\par\nobreak
The audit script enumerates $7^6=117649$ six-event traces drawn from requests in two control epochs, handoff, receipt, loss, proof and rehearsal. In the single-effect model, it checks that requests use the current epoch, that dispatch occurs at most once and that completion requires proof for a pending effect.\par
\clearpage\pdfbookmark[1]{Appendix C. Operational vocabulary}{app0436}\section*{Appendix C. Operational vocabulary}
\begin{table}[!htb]\fontsize{9.5}{11.4}\selectfont\centering\setlength{\tabcolsep}{4pt}\renewcommand{\arraystretch}{1.18}\caption*{Glossary C1. World and player.}\vspace{4pt}\begin{tabular}{@{}>{\RaggedRight\arraybackslash}p{\dimexpr 0.3500\linewidth-2.80pt\relax}>{\RaggedRight\arraybackslash}p{\dimexpr 0.6500\linewidth-5.20pt\relax}@{}}\toprule
\bfseries Term & \bfseries Operational meaning\\\midrule
Attention volume & Region refreshed at full rate because of an action, gaze or person.\\\addlinespace[1.7pt]
Body OS & Local software runtime supervised by the CCU for perception, motion and reflexes, with independent protection.\\\addlinespace[1.7pt]
CCU (Central Control Unit) & L1 onboard main or body domain controller. Terminates link B at the body, tracks accepted references and owns local motion control.\\\addlinespace[1.7pt]
HARIX Cloud Brain & L3 cloud platform for the digital-twin world model, mentor and apprentice roles, rehearsal, training and orchestration of large models.\\\addlinespace[1.7pt]
Equalization error and horizon & Output discrepancy and the time over which it stays within a declared tolerance under given assumptions.\\\addlinespace[1.7pt]
Execution dialogue & Requests, questions, decisions and verified terminal reports during a skill.\\\addlinespace[1.7pt]
Game client & Onboard participant that maintains the local character and checks requests.\\\addlinespace[1.7pt]
Game play in reverse & Server-side player, physical client and measured state correcting the world.\\\addlinespace[1.7pt]
Human master & Authorized teacher who demonstrates, intervenes or judges through the player interface.\\\addlinespace[1.7pt]
Links A and B & Cloud to RCU, and RCU to the Body OS through the CCU. Each link has its own time budget.\\\addlinespace[1.7pt]
Measure up, plan down & Report observations with provenance. Send conditional, time-limited plans.\\\addlinespace[1.7pt]
Mirror authority & Physical observations constrain facts. Authorized players set goals.\\\addlinespace[1.7pt]
Player & A human or agent entitled to propose effects for a character.\\\addlinespace[1.7pt]
\bottomrule\end{tabular}\end{table}
\begin{table}[!htb]\fontsize{9.5}{11.4}\selectfont\centering\setlength{\tabcolsep}{4pt}\renewcommand{\arraystretch}{1.18}\caption*{Glossary C2. Execution and learning.}\vspace{4pt}\begin{tabular}{@{}>{\RaggedRight\arraybackslash}p{\dimexpr 0.3500\linewidth-2.80pt\relax}>{\RaggedRight\arraybackslash}p{\dimexpr 0.6500\linewidth-5.20pt\relax}@{}}\toprule
\bfseries Term & \bfseries Operational meaning\\\midrule
Player Use Plugin & Team adapter from agent tools to the Player API. It confers no actuator access.\\\addlinespace[1.7pt]
Task-attempt loop & Intent, admission, action, evidence, diagnosis and bounded recovery under one task ID.\\\addlinespace[1.7pt]
Governed recursive self-improvement & Propose, independently validate, release in stages, monitor and revert versions.\\\addlinespace[1.7pt]
Player swap & Change the principal with a new epoch and retain unfinished effects.\\\addlinespace[1.7pt]
Rehearsal loop & Repair, branch, evaluate, choose a prefix, compare with execution and repeat.\\\addlinespace[1.7pt]
Robot apprentice & Agent operating through the same interface as its teacher and learning from corrections.\\\addlinespace[1.7pt]
Robot Connect Unit & L2 endpoint of the cloud system, inside the robot and distinct from the body controller.\\\addlinespace[1.7pt]
Single integrator & One designated writer advances each committed physical variable per version and time step.\\\addlinespace[1.7pt]
Synchrony delay & Age of the actual observation at physical onset, including clock uncertainty.\\\addlinespace[1.7pt]
TRI-LOOP & World, client and body feedback loops operating at different rates.\\\addlinespace[1.7pt]
URDF Bond & Timed bidirectional maps on a versioned joint model with explicit discrepancy checks.\\\addlinespace[1.7pt]
\bottomrule\end{tabular}\end{table}
\clearpage\pdfbookmark[1]{Appendix D. Reproducibility}{app0440}\section*{Appendix D. Reproducibility}
\Needspace{5\baselineskip}\par\smallskip\noindent\textbf{D.1 What can be regenerated}\par\nobreak
Tables 13--16 give the previously reported [Sim0] results. The original report did not supply equalization\_mujoco.py, bond\_mujoco.py, plot\_bond.py, ue6\_projection.py or the underlying trajectories. The settings below allow the results of our independent reconstruction [Sim1] to be recalculated.\par
Use CPython 3.12.16, NumPy 2.3.5 and MuJoCo 4.1.0 [\hyperlink{0ref139}{139}]. Copy the ancillary Python files to an empty writable directory. Run paired, bond, checks and timing first. Then run imagine, branch and audit. The optional plots script requires Matplotlib. No graphics, external model files or robot are needed. Each script writes local CSV files. See the manifest for dependencies, dimensions and checksums. Timing samples vary with the host.\par
\Needspace{5\baselineskip}\par\smallskip\noindent\textbf{D.2 Paired models and windows}\par\nobreak
Combine Table 12 with the following conventions. The arm has parallel hinge axes, gravity 9.81 m/s$^{2}$ and capsule radius 20 mm. Joint offsets, amplitudes and phases in radians are $(0.50,-0.55,0.40)$, $(0.38,0.32,0.28)$ and $(0,0.7,-0.4)$. Compute the nominal reference torque by inverse dynamics. Scale stiffness and damping by the initial diagonal inertia times $\omega^2$ and $1.4\omega$. Use matched gains on both sides. Parameter ranges are uniform. Each torque-noise coordinate has stationary standard deviation 0.3 N m and lag-one correlation $\exp(-0.001/0.05)$.\par
Arm trial $i=0,\ldots,19$ uses seed $20261206+i$. Windows start at 400 ms and then every 200 ms through 4400 ms. Streaming measurements add 300 to the seed. Cube drop $i=0,\ldots,99$ adds 200 to the base plus $i$. Normalize four independent standard normals for the initial quaternion. Use horizontal speeds in $[-0.22,0.22]$ m/s per axis and angular speeds in $[-3,3]$ rad/s. Define impact by the first upward vertical-speed increment above 0.01 m/s. Start at offsets $(-5,-2,0,2,5,10)$ ms and at 1150 ms from release. The latter is a late proxy for rest.\par
Record the first strict crossing in each window or right-censor the window if observation ends first. Report the last sampled time with cumulative crossing proportion at most 5\%. Endpoint statistics use NumPy's higher quantile. The file curves.csv separates cumulative from current exceedance. Because the 420 windows overlap, resample full independent trials for inference, keeping matched controllers and windows together. Use a separate set of independent trials to test the selected threshold.\par
\Needspace{5\baselineskip}\par\smallskip\noindent\textbf{D.3 Synchronization and binding}\par\nobreak
For the stream, use the newest delivered observation sampled on the rounded-down 30 Hz clock. Replay to simulated current time. For the bond, fix seed 20261208, local setting 25 rad/s and peer settings 25 or 60. Record 6.6 s, excluding the first second from RMS. Before the first available peer value, hold the initial state. The 26 runs in binding.csv include six directional baselines and twenty combinations of gain, delay and coupling law. Results are a sensitivity study on a single disturbance history. The two-link traces in results.csv and timing.csv isolate timing in a second model.\par
\Needspace{5\baselineskip}\par\smallskip\noindent\textbf{D.4 Branching, reinforcement and reset}\par\nobreak
In the slider experiment, sample $F$ uniformly from 1.45 to 3.35 N and $y$ from 0.18 to 0.34 m. Observe $z=b_gF+\eta$ and $\hat y=y+\nu$ with independent zero-mean Gaussian errors of standard deviations 0.045 N and 2 mm. In context order the gains are $(1.30,1.14,0.89,0.80)$. Reverse them for the shifted test. Each of 16 rounds permutes all 20 context-action cells. The five multipliers are $(0.75,0.875,1,1.125,1.25)$. A training reward is $\mathbf1_{\mathrm{success}}-\min(|x-y|/0.05,1)-\mathbf1_{\mathrm{over}}$. Distance is in metres.\par
MuJoCo integrates 600 steps of 2 ms, driving the first 40. For a continuous unit-mass check with viscous coefficient $b=0.22$, estimated friction $f$, force $u>f$ and pulse duration $t=0.08$, integrate acceleration during drive and then until rest. Velocity at switch and total predicted displacement are\par\nopagebreak[4]
\begin{equation}v=\frac{u-f}{b}(1-e^{-bt}),\qquad s=\frac{(u-f)t-v}{b}+\frac{v}{b}-\frac{f}{b^2}\log(1+bv/f).\end{equation}
Exclude predicted stops beyond 0.390 m. The analytical rule assumes eventual rest, whereas the sampled solver checks speed at 1.2 s. Their equality of choices is empirical. For the simpler inverse, let $b$ tend to zero and solve $y=u(u-f)t^2/(2f)$ at the observed target. Round to the nearest available pulse. The reset fixture uses additional 1 mm endpoint noise. Grid feasibility is inspected only after the policy is frozen.\par
Seeds 73019 to 73022 control training, test scenes, bootstrap and reset noise respectively. The paired interval uses 10,000 resamples of 50 scenes within each of four contexts and the 2.5 and 97.5 percentiles. It omits retraining and model uncertainty. The timing runs include updating the friction parameter, simulating and selecting, with the model already constructed. They were recorded on a shared x86-64 host. The four-worker run uses a persistent worker pool. Absolute timing and speed ratios should be remeasured locally.\par
The paired refresh replay uses seed 73023 to randomly assign 50 copies of each sign pair. Subtract the signed goal change from the measured target and $b_g$ times the signed resistance change from its proxy. The latest pulses match the first attempts in reset.csv. The pre-event readings are synthetic and only initialize a plan. There is no unobserved physical execution before the update.\par
\begin{figure}[!htb]\centering\includegraphics[width=0.965\linewidth]{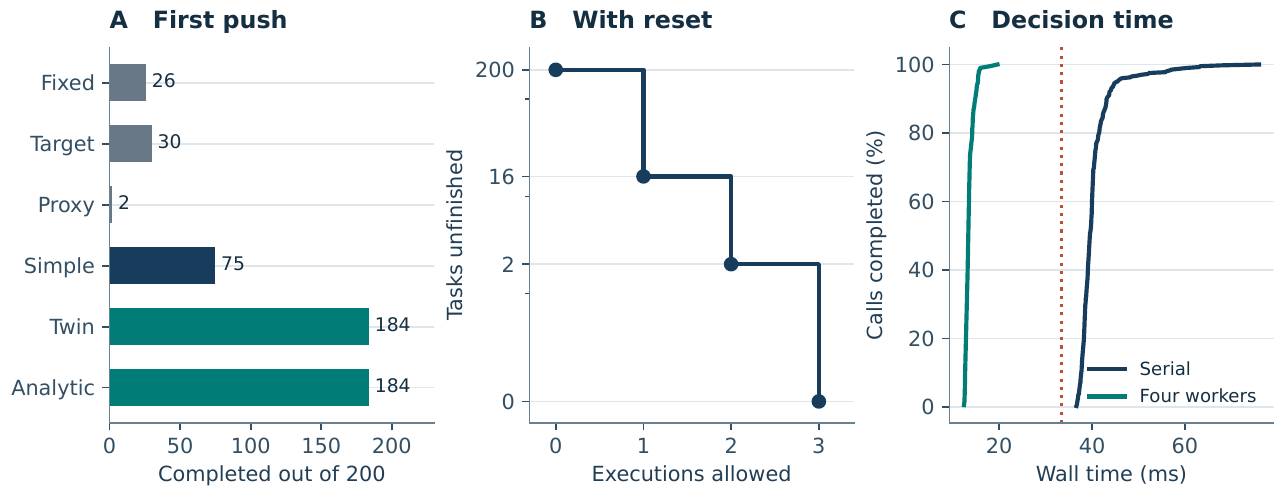}\caption{Digital imagination in the slider study. Nominal controls, unfinished tasks after feedback, and elapsed computation. The two timing series differ in compute layout and test mix.}\end{figure}
\clearpage\pdfbookmark[1]{References}{biblio0}\section*{References}\begingroup\small\raggedright\parskip=4pt\linespread{1.00}\selectfont
\entry{1}{\hypertarget{0ref1}{}R. A. Brooks, "A robust layered control system for a mobile robot," IEEE Journal of Robotics and Automation, vol. 2, no. 1, pp. 14--23, 1986.}
\entry{2}{\hypertarget{0ref2}{}J. S. Albus, "Outline for a theory of intelligence," IEEE Transactions on Systems, Man, and Cybernetics, vol. 21, no. 3, pp. 473--509, 1991.}
\entry{3}{\hypertarget{0ref3}{}E. Gat, "On three-layer architectures," in D. Kortenkamp, R. P. Bonasso and R. Murphy (eds.), Artificial Intelligence and Mobile Robots, AAAI Press, 1998, pp. 195--210.}
\entry{4}{\hypertarget{0ref4}{}J. Tobin, R. Fong, A. Ray, J. Schneider, W. Zaremba and P. Abbeel, "Domain randomization for transferring deep neural networks from simulation to the real world," in Proc. IEEE/RSJ IROS, 2017, pp. 23--30.}
\entry{5}{\hypertarget{0ref5}{}X. B. Peng, M. Andrychowicz, W. Zaremba and P. Abbeel, "Sim-to-real transfer of robotic control with dynamics randomization," in Proc. IEEE ICRA, 2018, pp. 3803--3810.}
\entry{6}{\hypertarget{0ref6}{}\href{https://arxiv.org/abs/1910.07113}{OpenAI, I. Akkaya et al., "Solving Rubik's cube with a robot hand," arXiv:1910.07113, 2019.}}
\entry{7}{\hypertarget{0ref7}{}W. Zhao, J. P. Queralta and T. Westerlund, "Sim-to-real transfer in deep reinforcement learning for robotics: A survey," in Proc. IEEE Symposium Series on Computational Intelligence (SSCI), 2020, pp. 737--744.}
\entry{8}{\hypertarget{0ref8}{}Y. W. Bernier, "Latency compensating methods in client/server in-game protocol design and optimization," in Proc. Game Developers Conference, 2001.}
\entry{9}{\hypertarget{0ref9}{}P. Bettner and M. Terrano, "1500 archers on a 28.8: Network programming in Age of Empires and beyond," in Proc. Game Developers Conference, 2001.}
\entry{10}{\hypertarget{0ref10}{}M. Claypool and K. Claypool, "Latency and player actions in online games," Communications of the ACM, vol. 49, no. 11, pp. 40--45, 2006.}
\entry{11}{\hypertarget{0ref11}{}\href{https://arxiv.org/abs/1706.03762}{A. Vaswani, N. Shazeer, N. Parmar, J. Uszkoreit, L. Jones, A. N. Gomez, L. Kaiser and I. Polosukhin. Attention Is All You Need. Advances in Neural Information Processing Systems 30 (2017). arXiv:1706.03762, first submitted 12 Jun 2017.}}
\entry{12}{\hypertarget{0ref12}{}W. R. Ferrell, "Remote manipulation with transmission delay," IEEE Transactions on Human Factors in Electronics, vol. HFE-6, no. 1, pp. 24--32, 1965.}
\entry{13}{\hypertarget{0ref13}{}T. B. Sheridan, "Space teleoperation through time delay: Review and prognosis," IEEE Transactions on Robotics and Automation, vol. 9, no. 5, pp. 592--606, 1993.}
\entry{14}{\hypertarget{0ref14}{}R. J. Anderson and M. W. Spong, "Bilateral control of teleoperators with time delay," IEEE Transactions on Automatic Control, vol. 34, no. 5, pp. 494--501, 1989.}
\entry{15}{\hypertarget{0ref15}{}\href{https://doi.org/10.1109/JPROC.2006.887288}{J. P. Hespanha, P. Naghshtabrizi and Y. Xu. A survey of recent results in networked control systems. Proceedings of the IEEE 95, 138--162 (2007).}}
\entry{16}{\hypertarget{0ref16}{}China Mobile Research Institute, "C-RAN: The road towards green RAN," white paper, version 2.5, Oct. 2011.}
\entry{17}{\hypertarget{0ref17}{}\href{https://www.mobileworldlive.com/latest-stories/cloud-robots-the-killer-5g-application/}{Mobile World Live, "Cloud robots: the killer 5G application" (partner interview with CloudMinds CEO Bill Huang), 2019.}}
\entry{18}{\hypertarget{0ref18}{}\href{https://www.prnewswire.com/news-releases/cloudminds-technology-launches-its-cloud-based-intelligent-service-robot---xr-1-300804061.html}{CloudMinds Technology. CloudMinds Technology launches its cloud-based intelligent service robot -- XR-1. Company release, PR Newswire, 28 Feb 2019.}}
\entry{19}{\hypertarget{0ref19}{}CloudMinds Technology, "CloudMinds Technology announces XR Robotics Development Kit including a humanoid robot and an innovative cloud brain platform for building a cloud robot ecosystem," press release, Business Wire, 18 Apr. 2019.}
\entry{20}{\hypertarget{0ref20}{}\href{https://doi.org/10.1038/d41586-020-01794-8}{S. O'Meara. Meet the engineer behind China's first robot-run coronavirus ward. Nature 582, S53 (2020). Spotlight interview with Bill Huang.}}
\entry{21}{\hypertarget{0ref21}{}\href{https://www.cnbc.com/2020/03/23/video-hospital-in-china-where-covid-19-patients-treated-by-robots.html}{CNBC Make It, video report on CloudMinds robots at the Wuhan Wuchang Smart Field Hospital, 23 Mar. 2020.}}
\entry{22}{\hypertarget{0ref22}{}\href{https://dataarobotics.com/en/blog/news-9.html}{CloudMinds. Focusing on the ecosystem of intelligent robots, the 2022 HARIX GDC is in full swing. Company conference report, 4 Apr 2022.}}
\entry{23}{\hypertarget{0ref23}{}W. X. Huang, "NannyBot: AGI-powered game-engine-centric digital twin architecture for VLA humanoid robot control," v8.0, internal technical report, Dataa Robotics, Mar. 2026 (unpublished).}
\entry{24}{\hypertarget{0ref24}{}W. X. Huang, "TRI-LOOP: End-to-end reference design for a cloud-brained humanoid with a synchronized digital twin," versions 9.0--16.0, internal design documents, Dataa Robotics, 2026 (unpublished).}
\entry{25}{\hypertarget{0ref25}{}M. Inaba, "Remote-brained robotics: Interfacing AI with real world behaviors," in Robotics Research: The Sixth International Symposium (ISRR), 1993.}
\entry{26}{\hypertarget{0ref26}{}\href{https://doi.org/10.1177/02783640022067878}{M. Inaba et al. A platform for robotics research based on the remote-brained robot approach. International Journal of Robotics Research 19, 933--954 (2000).}}
\entry{27}{\hypertarget{0ref27}{}J. J. Kuffner, "Cloud-enabled robots," invited talk, IEEE-RAS International Conference on Humanoid Robots, Nashville, TN, 2010.}
\entry{28}{\hypertarget{0ref28}{}M. Waibel et al., "RoboEarth," IEEE Robotics \& Automation Magazine, vol. 18, no. 2, pp. 69--82, 2011.}
\entry{29}{\hypertarget{0ref29}{}\href{https://roboearth.ethz.ch/wp-content/uploads/2014/05/ICRA13_0420_FI.pdf}{D. Hunziker, M. Gajamohan, M. Waibel and R. D'Andrea. Rapyuta: The RoboEarth cloud engine. IEEE ICRA, 438--444 (2013).}}
\entry{30}{\hypertarget{0ref30}{}G. Hu, W. P. Tay and Y. Wen, "Cloud robotics: Architecture, challenges and applications," IEEE Network, vol. 26, no. 3, pp. 21--28, 2012.}
\entry{31}{\hypertarget{0ref31}{}\href{https://goldberg.berkeley.edu/pubs/2015-T-ASE-Cloud-Robotics-Survey.pdf}{B. Kehoe, S. Patil, P. Abbeel and K. Goldberg. A survey of research on cloud robotics and automation. IEEE Transactions on Automation Science and Engineering 12, 398--409 (2015).}}
\entry{32}{\hypertarget{0ref32}{}\href{https://arxiv.org/abs/2205.09778}{J. Ichnowski et al. FogROS2: An adaptive platform for cloud and fog robotics using ROS 2. IEEE ICRA (2023). arXiv:2205.09778.}}
\entry{33}{\hypertarget{0ref33}{}\href{https://www.therobotreport.com/cloudminds-demoes-xr-1-humanoid-robot-using-5g-scales-up-for-fleets/}{The Robot Report, "CloudMinds demoes XR-1 humanoid robot using 5G, scales up for fleets," 2019.}}
\entry{34}{\hypertarget{0ref34}{}A. K. Bejczy, W. S. Kim and S. C. Venema, "The phantom robot: Predictive displays for teleoperation with time delay," in Proc. IEEE ICRA, 1990, pp. 546--551.}
\entry{35}{\hypertarget{0ref35}{}\href{https://doi.org/10.1177/0278364907084590}{P. Mitra and G. Niemeyer. Model-mediated telemanipulation. International Journal of Robotics Research 27, 253--262 (2008).}}
\entry{36}{\hypertarget{0ref36}{}O. J. M. Smith, "Closer control of loops with dead time," Chemical Engineering Progress, vol. 53, no. 5, pp. 217--219, 1957.}
\entry{37}{\hypertarget{0ref37}{}M. Grieves and J. Vickers, "Digital twin: Mitigating unpredictable, undesirable emergent behavior in complex systems," in F.-J. Kahlen, S. Flumerfelt and A. Alves (eds.), Transdisciplinary Perspectives on Complex Systems, Springer, 2017, pp. 85--113.}
\entry{38}{\hypertarget{0ref38}{}F. Tao, H. Zhang, A. Liu and A. Y. C. Nee, "Digital twin in industry: State-of-the-art," IEEE Transactions on Industrial Informatics, vol. 15, no. 4, pp. 2405--2415, 2019.}
\entry{39}{\hypertarget{0ref39}{}N. Koenig and A. Howard, "Design and use paradigms for Gazebo, an open-source multi-robot simulator," in Proc. IEEE/RSJ IROS, 2004, pp. 2149--2154.}
\entry{40}{\hypertarget{0ref40}{}\href{https://doi.org/10.1109/IROS.2012.6386109}{E. Todorov, T. Erez and Y. Tassa. MuJoCo: A physics engine for model-based control. IEEE/RSJ IROS, 5026--5033 (2012).}}
\entry{41}{\hypertarget{0ref41}{}V. Makoviychuk et al., "Isaac Gym: High performance GPU-based physics simulation for robot learning," in NeurIPS Datasets and Benchmarks Track, 2021.}
\entry{42}{\hypertarget{0ref42}{}M. Mittal et al., "Orbit: A unified simulation framework for interactive robot learning environments," IEEE Robotics and Automation Letters, vol. 8, no. 6, pp. 3740--3747, 2023.}
\entry{43}{\hypertarget{0ref43}{}\href{https://developer.nvidia.com/newton-physics}{Linux Foundation, "Linux Foundation announces contribution of Newton by Disney Research, Google DeepMind and NVIDIA to accelerate open robot learning," press release, 29 Sep. 2025, and NVIDIA, "Newton Physics," developer page.}}
\entry{44}{\hypertarget{0ref44}{}S. Shah, D. Dey, C. Lovett and A. Kapoor, "AirSim: High-fidelity visual and physical simulation for autonomous vehicles," in Field and Service Robotics, Springer, 2018, pp. 621--635.}
\entry{45}{\hypertarget{0ref45}{}A. Dosovitskiy, G. Ros, F. Codevilla, A. López and V. Koltun, "CARLA: An open urban driving simulator," in Proc. Conference on Robot Learning (CoRL), 2017, pp. 1--16.}
\entry{46}{\hypertarget{0ref46}{}\href{https://arxiv.org/abs/1809.02627}{A. Juliani et al., "Unity: A general platform for intelligent agents," arXiv:1809.02627, 2018.}}
\entry{47}{\hypertarget{0ref47}{}M. Savva et al., "Habitat: A platform for embodied AI research," in Proc. IEEE/CVF ICCV, 2019, pp. 9339--9347.}
\entry{48}{\hypertarget{0ref48}{}\href{https://aousd.org}{Alliance for OpenUSD (AOUSD), "OpenUSD," Linux Foundation / Joint Development Foundation, 2023.}}
\entry{49}{\hypertarget{0ref49}{}B. Kerbl, G. Kopanas, T. Leimkühler and G. Drettakis, "3D Gaussian splatting for real-time radiance field rendering," ACM Transactions on Graphics, vol. 42, no. 4, art. 139, 2023.}
\entry{50}{\hypertarget{0ref50}{}\href{https://arxiv.org/abs/2502.08844}{K. Zakka et al., "MuJoCo Playground," arXiv:2502.08844, 2025.}}
\entry{51}{\hypertarget{0ref51}{}NVIDIA, "Announcing general availability for NVIDIA Isaac Sim 5.0 and NVIDIA Isaac Lab 2.2," NVIDIA Technical Blog, 2025, and "Isaac Sim 5.0 developer preview," NVIDIA Developer Forums, 2025.}
\entry{52}{\hypertarget{0ref52}{}J. Hwangbo, J. Lee, A. Dosovitskiy, D. Bellicoso, V. Tsounis, V. Koltun and M. Hutter, "Learning agile and dynamic motor skills for legged robots," Science Robotics, vol. 4, no. 26, eaau5872, 2019.}
\entry{53}{\hypertarget{0ref53}{}Y. Chebotar, A. Handa, V. Makoviychuk, M. Macklin, J. Issac, N. Ratliff and D. Fox, "Closing the sim-to-real loop: Adapting simulation randomization with real world experience," in Proc. IEEE ICRA, 2019, pp. 8973--8979.}
\entry{54}{\hypertarget{0ref54}{}V. Lim et al., "Real2Sim2Real: Self-supervised learning of physical single-step dynamic actions for planar robot casting," in Proc. IEEE ICRA, 2022.}
\entry{55}{\hypertarget{0ref55}{}M. Torne et al., "Reconciling reality through simulation: A real-to-sim-to-real approach for robust manipulation," in Proc. Robotics: Science and Systems (RSS), 2024.}
\entry{56}{\hypertarget{0ref56}{}T. Dai et al., "Automated creation of digital cousins for robust policy learning," in Proc. Conference on Robot Learning (CoRL), 2024.}
\entry{57}{\hypertarget{0ref57}{}\href{https://arxiv.org/abs/2504.03597v2}{J. Abou-Chakra et al. Real-is-Sim: Bridging the sim-to-real gap with a dynamic digital twin. arXiv:2504.03597v2 (2025).}}
\entry{58}{\hypertarget{0ref58}{}D. Ha and J. Schmidhuber, "Recurrent world models facilitate policy evolution," in Advances in Neural Information Processing Systems (NeurIPS), 2018.}
\entry{59}{\hypertarget{0ref59}{}D. Hafner, T. Lillicrap, J. Ba and M. Norouzi, "Dream to control: Learning behaviors by latent imagination," in Proc. ICLR, 2020.}
\entry{60}{\hypertarget{0ref60}{}D. Hafner, J. Pasukonis, J. Ba and T. Lillicrap, "Mastering diverse control tasks through world models," Nature, vol. 640, pp. 647--653, 2025.}
\entry{61}{\hypertarget{0ref61}{}J. Schrittwieser et al., "Mastering Atari, Go, chess and shogi by planning with a learned model," Nature, vol. 588, pp. 604--609, 2020.}
\entry{62}{\hypertarget{0ref62}{}R. S. Sutton, "Dyna, an integrated architecture for learning, planning, and reacting," ACM SIGART Bulletin, vol. 2, no. 4, pp. 160--163, 1991.}
\entry{63}{\hypertarget{0ref63}{}Y. LeCun, "A path towards autonomous machine intelligence," OpenReview preprint, version 0.9.2, 2022.}
\entry{64}{\hypertarget{0ref64}{}M. Assran, Q. Duval, I. Misra, P. Bojanowski, P. Vincent, M. Rabbat, Y. LeCun and N. Ballas, "Self-supervised learning from images with a joint-embedding predictive architecture," in Proc. IEEE/CVF CVPR, 2023, pp. 15619--15629.}
\entry{65}{\hypertarget{0ref65}{}\href{https://arxiv.org/abs/2404.08471}{A. Bardes, Q. Garrido, J. Ponce, X. Chen, M. Rabbat, Y. LeCun, M. Assran and N. Ballas, "Revisiting feature prediction for learning visual representations from video," arXiv:2404.08471, 2024.}}
\entry{66}{\hypertarget{0ref66}{}\href{https://arxiv.org/abs/2506.09985}{M. Assran et al. V-JEPA 2: Self-supervised video models enable understanding, prediction and planning. arXiv:2506.09985 (2025).}}
\entry{67}{\hypertarget{0ref67}{}J. Bruce et al., "Genie: Generative interactive environments," in Proc. ICML, 2024.}
\entry{68}{\hypertarget{0ref68}{}\href{https://arxiv.org/abs/2501.03575}{NVIDIA, N. Agarwal et al., "Cosmos world foundation model platform for physical AI," arXiv:2501.03575, 2025.}}
\entry{69}{\hypertarget{0ref69}{}A. Brohan et al., "RT-2: Vision-language-action models transfer web knowledge to robotic control," in Proc. Conference on Robot Learning (CoRL), 2023.}
\entry{70}{\hypertarget{0ref70}{}M. J. Kim et al., "OpenVLA: An open-source vision-language-action model," in Proc. Conference on Robot Learning (CoRL), 2024.}
\entry{71}{\hypertarget{0ref71}{}\href{https://arxiv.org/abs/2410.24164}{K. Black et al., "Pi-0: A vision-language-action flow model for general robot control," arXiv:2410.24164, 2024.}}
\entry{72}{\hypertarget{0ref72}{}\href{https://arxiv.org/abs/2503.14734}{NVIDIA et al. GR00T N1: An open foundation model for generalist humanoid robots. arXiv:2503.14734 (2025).}}
\entry{73}{\hypertarget{0ref73}{}\href{https://arxiv.org/abs/2602.11832}{S. Miao, N. Feng, J. Wu, Y. Lin, X. He, D. Li and M. Long, "JEPA-VLA: Video predictive embedding is needed for VLA models," arXiv:2602.11832, 2026.}}
\entry{74}{\hypertarget{0ref74}{}\href{https://arxiv.org/abs/2602.10098}{J. Sun, W. Zhang, Z. Qi, S. Ren, Z. Liu, H. Zhu, G. Sun, X. Jin and Z. Chen, "VLA-JEPA: Enhancing vision-language-action model with latent world model," arXiv:2602.10098, 2026.}}
\entry{75}{\hypertarget{0ref75}{}\href{https://arxiv.org/abs/2607.05238}{Z. Song et al. Branch-JEPA: Finite-Support Predictive Distributions for JEPA World Models. arXiv:2607.05238v3 (2026).}}
\entry{76}{\hypertarget{0ref76}{}\href{https://arxiv.org/abs/2609.24385}{E. Kovtun, M. Konovalov, A. Sakhovskiy and S. Budennyy, "Tactile-JEPA: Topology-aware self-supervised representation learning for distributed tactile sensors," arXiv:2609.24385, 2026.}}
\entry{77}{\hypertarget{0ref77}{}S. Grillner, "Biological pattern generation: The cellular and computational logic of networks in motion," Neuron, vol. 52, no. 5, pp. 751--766, 2006.}
\entry{78}{\hypertarget{0ref78}{}R. C. Miall, D. J. Weir, D. M. Wolpert and J. F. Stein, "Is the cerebellum a Smith predictor?" Journal of Motor Behavior, vol. 25, no. 3, pp. 203--216, 1993.}
\entry{79}{\hypertarget{0ref79}{}D. M. Wolpert, Z. Ghahramani and M. I. Jordan, "An internal model for sensorimotor integration," Science, vol. 269, no. 5232, pp. 1880--1882, 1995.}
\entry{80}{\hypertarget{0ref80}{}D. M. Wolpert and M. Kawato, "Multiple paired forward and inverse models for motor control," Neural Networks, vol. 11, no. 7--8, pp. 1317--1329, 1998.}
\entry{81}{\hypertarget{0ref81}{}M. Kawato, "Internal models for motor control and trajectory planning," Current Opinion in Neurobiology, vol. 9, no. 6, pp. 718--727, 1999.}
\entry{82}{\hypertarget{0ref82}{}E. R. Kandel, J. D. Koester, S. H. Mack and S. A. Siegelbaum (eds.), Principles of Neural Science, 6th ed., McGraw-Hill, 2021.}
\entry{83}{\hypertarget{0ref83}{}NVIDIA, "Introducing NVIDIA Jetson Thor, the ultimate platform for physical AI," NVIDIA Technical Blog, Aug. 2025, and NVIDIA Jetson Thor product specifications.}
\entry{84}{\hypertarget{0ref84}{}\href{https://research.nvidia.com/labs/gear/gr00t-n1_6/}{NVIDIA GEAR, "GR00T N1.6: An improved open foundation model for generalist humanoid robots," research page, 15 Dec. 2025, and model card nvidia/GR00T-N1.6-3B, Hugging Face.}}
\entry{85}{\hypertarget{0ref85}{}NVIDIA, "Enhance robot learning with synthetic trajectory data generated by world foundation models" (Isaac GR00T-Dreams and GR00T-Mimic blueprints), NVIDIA Technical Blog, 2025.}
\entry{86}{\hypertarget{0ref86}{}\href{https://research.nvidia.com/labs/gear/dreamgen}{NVIDIA GEAR, "DreamGen: Unlocking generalization in robot learning through video world models," research page, 20 May 2025.}}
\entry{87}{\hypertarget{0ref87}{}\href{https://arxiv.org/abs/2502.01143v3}{T. He et al. ASAP: Aligning simulation and real-world physics for learning agile humanoid whole-body skills. arXiv:2502.01143v3 (2025).}}
\entry{88}{\hypertarget{0ref88}{}\href{https://dev.epicgames.com/documentation/unreal-engine/networked-physics-overview}{Epic Games. Networked physics overview. Unreal Engine documentation, section on resimulation (accessed 17 Dec 2026).}}
\entry{89}{\hypertarget{0ref89}{}\href{https://www.anthropic.com/news/model-context-protocol}{Anthropic, "Introducing the Model Context Protocol," Nov. 2024.}}
\entry{90}{\hypertarget{0ref90}{}\href{https://www.pearson.com/en-ca/subject-catalog/p/nonlinear-systems/P200000003306/9780130673893}{H. K. Khalil. Nonlinear Systems, 3rd ed. Prentice Hall (2002), ch. 3. ISBN 9780130673893.}}
\entry{91}{\hypertarget{0ref91}{}\href{https://doi.org/10.1016/S0005-1098(98)00019-3}{W. Lohmiller and J.-J. E. Slotine. On contraction analysis for non-linear systems. Automatica 34, 683--696 (1998).}}
\entry{92}{\hypertarget{0ref92}{}V. Vovk, A. Gammerman and G. Shafer, Algorithmic Learning in a Random World, Springer, 2005.}
\entry{93}{\hypertarget{0ref93}{}\href{https://arxiv.org/abs/2107.07511}{A. N. Angelopoulos and S. Bates. A gentle introduction to conformal prediction and distribution-free uncertainty quantification. arXiv:2107.07511 (2021).}}
\entry{94}{\hypertarget{0ref94}{}\href{https://www.3gpp.org/dynareport/38801.htm}{3GPP. Study on new radio access technology: Radio access architecture and interfaces. TR 38.801, Release 14, sec. 11 (2017).}}
\entry{95}{\hypertarget{0ref95}{}H. Head and G. Holmes, "Sensory disturbances from cerebral lesions," Brain, vol. 34, no. 2--3, pp. 102--254, 1911.}
\entry{96}{\hypertarget{0ref96}{}J. K. Hale and S. M. Verduyn Lunel, Introduction to Functional Differential Equations, Springer, 1993.}
\entry{97}{\hypertarget{0ref97}{}\href{https://sontaglab.org/FTPDIR/coprime-factorizations.pdf}{E. D. Sontag. Smooth stabilization implies coprime factorization. IEEE Transactions on Automatic Control 34, 435--443 (1989).}}
\entry{98}{\hypertarget{0ref98}{}D. Kahneman, Thinking, Fast and Slow, Farrar, Straus and Giroux, 2011.}
\entry{99}{\hypertarget{0ref99}{}\href{https://www.unrealengine.com/news/unreal-engine-5-8-is-now-available}{Epic Games, "Unreal Engine 5.8 is now available," Unreal Engine news, June 2026, and "Unreal Engine 5.8 release notes," Unreal Engine documentation.}}
\entry{100}{\hypertarget{0ref100}{}A. D. Ames, X. Xu, J. W. Grizzle and P. Tabuada, "Control barrier function based quadratic programs for safety critical systems," IEEE Transactions on Automatic Control, vol. 62, no. 8, pp. 3861--3876, 2017.}
\entry{101}{\hypertarget{0ref101}{}ISO/TS 15066:2016, Robots and robotic devices — Collaborative robots, International Organization for Standardization, 2016.}
\entry{102}{\hypertarget{0ref102}{}IEC 61508:2010, Functional safety of electrical/electronic/programmable electronic safety-related systems, Parts 1--7, ed. 2.0, International Electrotechnical Commission, 2010.}
\entry{103}{\hypertarget{0ref103}{}IEEE Std 1588-2019, IEEE Standard for a Precision Clock Synchronization Protocol for Networked Measurement and Control Systems, IEEE, 2020.}
\entry{104}{\hypertarget{0ref104}{}ITU-R Report M.2410-0, Minimum requirements related to technical performance for IMT-2020 radio interface(s), International Telecommunication Union, Nov. 2017.}
\entry{105}{\hypertarget{0ref105}{}M. Satyanarayanan, P. Bahl, R. Cáceres and N. Davies, "The case for VM-based cloudlets in mobile computing," IEEE Pervasive Computing, vol. 8, no. 4, pp. 14--23, 2009.}
\entry{106}{\hypertarget{0ref106}{}\href{https://arxiv.org/abs/2307.01928}{A. Z. Ren et al. Robots that ask for help: Uncertainty alignment for large language model planners. arXiv:2307.01928 (2023).}}
\entry{107}{\hypertarget{0ref107}{}\href{https://source.android.com/docs/compatibility}{Android Open Source Project, "Android compatibility: Compatibility Definition Document and Compatibility Test Suite,".}}
\entry{108}{\hypertarget{0ref108}{}M. Quigley et al., "ROS: An open-source Robot Operating System," in ICRA Workshop on Open Source Software, 2009.}
\entry{109}{\hypertarget{0ref109}{}S. Macenski, T. Foote, B. Gerkey, C. Lalancette and W. Woodall, "Robot Operating System 2: Design, architecture, and uses in the wild," Science Robotics, vol. 7, no. 66, eabm6074, 2022.}
\entry{110}{\hypertarget{0ref110}{}\href{https://www.unrealengine.com}{Epic Games, "Unreal Engine 5" and Unreal Engine End User License Agreement.}}
\entry{111}{\hypertarget{0ref111}{}ISO 13482:2014, Robots and robotic devices — Safety requirements for personal care robots, International Organization for Standardization, 2014.}
\entry{112}{\hypertarget{0ref112}{}\href{https://docs.omniverse.nvidia.com/connect/latest/ue4.html}{NVIDIA, "Unreal Engine (Omniverse Unreal Engine Connector)," Omniverse Connect documentation.}}
\entry{113}{\hypertarget{0ref113}{}\href{https://developer.nvidia.com/isaac/gr00t}{NVIDIA, "Isaac GR00T: model information" (model releases and licenses), NVIDIA Developer.}}
\entry{114}{\hypertarget{0ref114}{}\href{https://www.unrealengine.com/news/the-road-to-ue-6}{Epic Games, "The road to Unreal Engine 6," Unreal Engine news, 22 June 2026.}}
\entry{115}{\hypertarget{0ref115}{}P. Pizlo, "Bringing Verse transactional memory semantics to C++," Unreal Engine tech blog, 15 Mar. 2024.}
\entry{116}{\hypertarget{0ref116}{}A. Palumbo, "First Unreal Engine 6 info shared by Epic's Tim Sweeney: preview versions in 2--3 years, goal is to go multithreaded," Wccftech, 2025 (updated 24 May 2026), reporting Sweeney's interview on the Lex Fridman podcast.}
\entry{117}{\hypertarget{0ref117}{}\href{https://www.unrealengine.com/news/an-update-on-blueprints-and-the-path-to-ue6}{Epic Games, "An update on Blueprints and the path to UE6," Unreal Engine news, 20 November 2026.}}
\entry{118}{\hypertarget{0ref118}{}\href{https://autolab.berkeley.edu/assets/publications/media/2025_ICRA_FogROS2_Reliability_v2.pdf}{K. Chen et al. FogROS2-PLR: Probabilistic latency-reliability for cloud robotics. IEEE ICRA (2025).}}
\entry{119}{\hypertarget{0ref119}{}\href{https://arxiv.org/abs/2007.08564}{R. D. Yates et al. Age of information: An introduction and survey. IEEE Journal on Selected Areas in Communications 39, 1183--1210 (2021). arXiv:2007.08564.}}
\entry{120}{\hypertarget{0ref120}{}\href{https://arxiv.org/abs/2402.05587}{L. V. Cakir et al. How to synchronize digital twins? A communication performance analysis. arXiv:2402.05587 (2024).}}
\entry{121}{\hypertarget{0ref121}{}\href{https://arxiv.org/abs/2610.26201}{L. Tian, Z. Yuan, Z. Deng and W. Zhang. K-AoI: A spatio-temporal synchronization metric for digital twin-based teleoperation in dynamic network environments. arXiv:2610.26201 (2026).}}
\entry{122}{\hypertarget{0ref122}{}\href{https://doi.org/10.1145/2181037.2181040}{S. Deterding, D. Dixon, R. Khaled and L. Nacke. From game design elements to gamefulness: Defining ``gamification''. MindTrek, 9--15 (2011).}}
\entry{123}{\hypertarget{0ref123}{}\href{https://www.sec.gov/Archives/edgar/data/1770540/000104746919004155/a2239025zf-1.htm}{CloudMinds Inc. Form F-1. US SEC, accession 0001047469-19-004155, 12 Jul 2019. Corporate History and Structure and Management.}}
\entry{124}{\hypertarget{0ref124}{}\href{https://resourcecenter.ieee.org/conferences/icra-videos/rasicravid0170}{B. Huang. An operational platform of cloud robotics. IEEE ICRA, Singapore, 1 Jun 2017. IEEE Universal Resource Center, RASICRAVID0170.}}
\entry{125}{\hypertarget{0ref125}{}\href{https://patents.google.com/patent/US20200171671A1/en}{W. Xiao-Qing Huang et al. Human augmented cloud-based robotics intelligence framework and associated methods. US 2020/0171671 A1, published 4 Jun 2020, priority 4 Dec 2018. US 11,584,020 B2 (2023).}}
\entry{126}{\hypertarget{0ref126}{}\href{https://www.dataarobotics.com/zh/blog/news-384.html}{CloudMinds. XR4 at the 2023 World Robot Conference. Company report in Chinese, 17 Aug 2023, news item 384.}}
\entry{127}{\hypertarget{0ref127}{}\href{https://www.prnasia.com/story/452684-1.shtml}{CloudMinds. Four developments for WAIC 2024. Company release in Chinese, PR Newswire, 1 Jul 2024, story 452684.}}
\entry{128}{\hypertarget{0ref128}{}\href{https://doi.org/10.1112/jlms/s1-25.3.226}{N. D. Hayes. Roots of the transcendental equation associated with a certain difference-differential equation. Journal of the London Mathematical Society 25, 226--232 (1950).}}
\entry{129}{\hypertarget{0ref129}{}\href{https://www.itl.nist.gov/div898/handbook/prc/section2/prc241.htm}{NIST and SEMATECH. e-Handbook of Statistical Methods. Sec. 7.2.4.1, Confidence intervals for proportions, exact binomial construction.}}
\entry{130}{\hypertarget{0ref130}{}\href{https://www.dataarobotics.com/zh/blog/news-426.html}{CloudMinds. Humanoid robotics working group and Huang's talk on cloud-network-device integration. Company report in Chinese, 10 Jan 2024, news item 426.}}
\entry{131}{\hypertarget{0ref131}{}\href{https://www.leiphone.com/category/robot/gAUEseb1Lvc6y9hZ.html}{Q. Zhao. Huang Xiaoqing on the architecture of cloud intelligent robots. Edited account of the August 2016 CCF-GAIR talk in Shenzhen. Leiphone, 29 Sep 2016 (in Chinese).}}
\entry{132}{\hypertarget{0ref132}{}\href{https://research.google/blog/transformer-a-novel-neural-network-architecture-for-language-understanding/}{J. Uszkoreit. Transformer: A novel neural network architecture for language understanding. Google Research, 31 Aug 2017.}}
\entry{133}{\hypertarget{0ref133}{}\href{https://www.wired.com/story/eight-google-employees-invented-modern-ai-transformers-paper/}{S. Levy. 8 Google Employees Invented Modern AI. Here's the Inside Story. WIRED, 20 Mar 2024. Interviews with the authors.}}
\entry{134}{\hypertarget{0ref134}{}\href{https://cdn.openai.com/research-covers/language-unsupervised/language_understanding_paper.pdf}{A. Radford, K. Narasimhan, T. Salimans and I. Sutskever. Improving Language Understanding by Generative Pre-Training. OpenAI technical report (2018).}}
\entry{135}{\hypertarget{0ref135}{}\href{https://aclanthology.org/N19-1423/}{J. Devlin, M.-W. Chang, K. Lee and K. Toutanova. BERT: Pre-training of Deep Bidirectional Transformers for Language Understanding. NAACL-HLT, 4171--4186 (2019). Preprint arXiv:1810.04805 (2018).}}
\entry{136}{\hypertarget{0ref136}{}\href{https://arxiv.org/abs/2005.14165}{T. B. Brown et al. Language Models are Few-Shot Learners. Advances in Neural Information Processing Systems 33, 1877--1901 (2020).}}
\entry{137}{\hypertarget{0ref137}{}HARIX project. The Future of Humanoid Robots: HARIX OS and the Revolutionary Gamification Paradigm. Internal design note, Jul 2025.}
\entry{138}{\hypertarget{0ref138}{}B. Huang. Advanced Digital Twin Shadow Close-Loop Control with Dual-Layer Vision-Language-Action Models, Gamification, and UE5 Integration. Internal manuscript, Aug 2025.}
\entry{139}{\hypertarget{0ref139}{}\href{https://github.com/google-deepmind/mujoco/releases/tag/4.1.0}{Google DeepMind. MuJoCo 4.1.0 release and changelog, 1 Dec 2026.}}
\entry{140}{\hypertarget{0ref140}{}\href{https://incompleteideas.net/book/the-book-2nd.html}{R. S. Sutton and A. G. Barto. Reinforcement Learning: An Introduction. 2nd ed., MIT Press (2018), ch. 2 and 8.}}
\entry{141}{\hypertarget{0ref141}{}\href{https://doi.org/10.1145/1465482.1465560}{G. M. Amdahl. Validity of the single processor approach to achieving large scale computing capabilities. AFIPS Spring Joint Computer Conference, 483--485 (1967).}}
\entry{142}{\hypertarget{0ref142}{}\href{https://arxiv.org/abs/1805.12114}{K. Chua, R. Calandra, R. McAllister and S. Levine. Deep reinforcement learning in a handful of trials using probabilistic dynamics models. NeurIPS (2018).}}
\entry{143}{\hypertarget{0ref143}{}\href{https://arxiv.org/abs/1708.02596}{A. Nagabandi, G. Kahn, R. S. Fearing and S. Levine. Neural network dynamics for model-based deep reinforcement learning with model-free fine-tuning. ICRA (2018).}}
\entry{144}{\hypertarget{0ref144}{}Purple Mountain Laboratories, Jiangsu Future Networks Group Co., Ltd., Dataa Robotics (Jinan) Co., Ltd., and Shandong Mars Robotics Co., Ltd. \textit{White Paper on Deterministic Network Architecture for Cloud Robots} (in Chinese). Future Network Technology Development White Paper Series, 10th Future Network Development Conference, Nanjing, Oct. 2026.}
\entry{145}{\hypertarget{0ref145}{}Industry-report excerpt on L1--L5 capability levels of embodied AI models (in Chinese), undated. Source figure supplied for this manuscript.}
\entry{146}{\hypertarget{0ref146}{}\href{https://www.federalregister.gov/documents/2022/03/30/2022-05426/occupant-protection-for-vehicles-with-automated-driving-systems\#footnote-52-p18583}{National Highway Traffic Safety Administration. Occupant Protection for Vehicles With Automated Driving Systems. Final rule, 87 FR 18560, March 30, 2022, note 52 at 18583.}}
\entry{147}{\hypertarget{0ref147}{}California Department of Motor Vehicles. California Autonomous Vehicle Regulations, 2026. \href{https://www.dmv.ca.gov/portal/file/order-to-adopt-article-3-7-regulations-pdf/}{Title 13, Article 3.7, \S 227.02}, and \href{https://www.dmv.ca.gov/portal/file/order-to-adopt-article-3-8-regulations-pdf/}{Article 3.8, \S 228.08(b)(1)}.}
\endgroup

\end{document}